\pdfoutput=1
\documentclass[10pt,twocolumn,letterpaper]{article}

\usepackage[pagenumbers]{cvpr} %

\usepackage{xcolor}
\usepackage{algorithmic}
\usepackage{array}
\usepackage{textcomp}
\usepackage{stfloats}
\usepackage{url}
\usepackage{graphicx}
\usepackage{amsmath,amssymb,amsfonts}
\usepackage{multirow,multicol}
\usepackage{todonotes}
\usepackage{microtype}
\usepackage{overpic}
\usepackage{pifont}
\usepackage{colortbl}
\usepackage{balance}

\definecolor{cvprblue}{rgb}{0.21,0.49,0.74}
\usepackage[pagebackref,breaklinks,colorlinks,allcolors=cvprblue]{hyperref}

\title{
\ourbenchmark: Where to look and what to trust in active 6D pose estimation
}

\author{
\vspace{-3mm}
Davide Allegro\textsuperscript{1}\quad
Stefano Ghidoni\textsuperscript{1}\quad
Fabio Poiesi\textsuperscript{2}\quad
Davide Boscaini\textsuperscript{2}\\[0.9em]
\textsuperscript{1}University of Padova \quad
\textsuperscript{2}Fondazione Bruno Kessler\quad
\vspace{-5mm}
}

\begin{document}

\newcommand{\fabio}[1]{\todo[color=blue!20, inline, author=Fabio]{#1}}
\newcommand{\davide}[1]{\todo[color=yellow!20, inline, author=Davide]{#1}}
\newcommand{\allegro}[1]{\todo[color=green!20, inline, author=Allegro]{#1}}
\newcommand{\stefano}[1]{\todo[color=red!20, inline, author=Stefano]{#1}}

\definecolor{tabgreen}{RGB}{0, 128, 0}   %
\definecolor{tabred}{RGB}{192, 0, 0}     %

\newcommand{\cmark}{\textcolor{tabgreen}{\ding{51}}}
\newcommand{\xmark}{\textcolor{tabred}{\ding{55}}}

\definecolor{light_azure}{rgb}{0.8509,0.8980,0.9412}
\definecolor{light_green}{HTML}{DBEAD2}
\definecolor{light_yellow}{HTML}{FFFEC8}
\definecolor{light_red}{HTML}{FFD6D6}
\definecolor{myred}{RGB}{220,90,90}
\definecolor{mygreen}{RGB}{34,139,34}

\newcommand{\ourbenchmark}{BOP-Active\xspace}
\newcommand{\ourmethod}{PROVE\xspace}
\newcommand{\suppmat}{Supp. Mat.\xspace}

\newcommand{\warning}[1]{\textbf{\color{red!90}{#1}}}

\twocolumn[{%
    \renewcommand\twocolumn[1][]{#1}%
    \vspace{-1cm}
    \maketitle
    \thispagestyle{empty}
    \begin{center}
    \begin{overpic}[width=1.0\linewidth,clip,trim={0px 0px 0px 0px}]{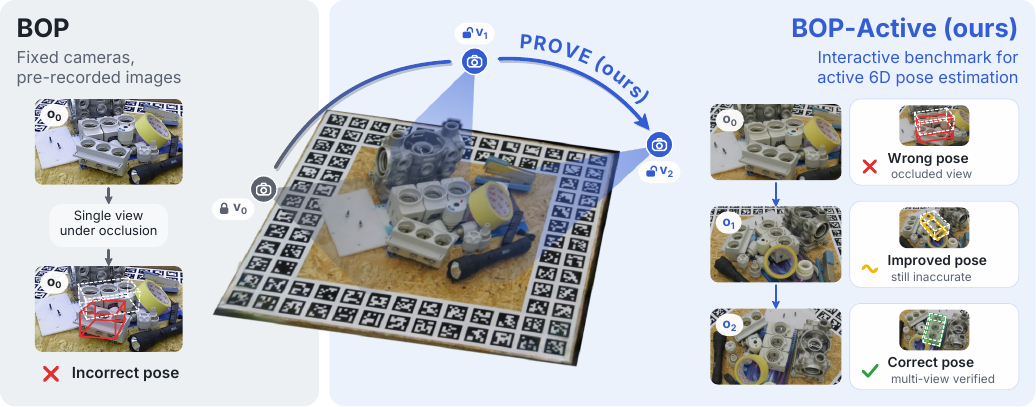}
    \end{overpic}

    \captionof{figure}{
    Object 6D pose estimation benchmarks such as BOP~\cite{hodan2018bop} evaluate estimators on predefined views:
    when the target object is occluded, as in $\mathbf{o}_0$, the estimated pose is often inaccurate (left).
    \ourbenchmark recreates BOP scenes in simulation and in 3D Gaussian Splatting reconstructions, enabling active viewpoint selection (centre).
    \ourmethod verifies the pose hypotheses accumulated across views and uses their reliability to choose where to look next, reducing the occlusion of the target at $\mathbf{o}_1$ and recovering the correct pose at $\mathbf{o}_2$ (right).
    }
    \label{fig:teaser}
\end{center}

}]

\begin{abstract}
Object occlusions are a major source of error in 6D pose estimation, yet pose estimators are typically evaluated on images acquired from predefined viewpoints.
Active methods move the camera to more informative viewpoints, but each uses its own estimator, data, and robot, so it is unclear which selection strategy works best.
We introduce \ourbenchmark, an interactive benchmark of 60 BOP-based scenes where methods can actively control the camera and are compared under the same initial occlusion and camera-travel budgets.
Comparing five pose estimators and seven viewpoint selection strategies on \ourbenchmark, we find that additional views matter more than the choice of estimator, that simple geometric heuristics outperform re-implemented active methods, and that unreliable initial hypotheses mislead pose-guided selection.
To address this, we propose \ourmethod, a training-free, estimator-agnostic method that verifies pose hypotheses against all acquired images and balances confirming well-supported poses with exploring unobserved regions.
\ourmethod outperforms all competitors with every estimator, improving average recall by an average of 9.9 points.
With the same verification for all, its viewpoints remain the best, and its verification slightly outperforms a trained pose scorer with no training.
Benchmark and code are available at \url{https://tev-fbk.github.io/BOP-Active/}.
\end{abstract}

\vspace{-8mm}
\section{Introduction}\label{sec:intro}

Accurate 6D object pose estimation is essential for robotic manipulation~\cite{pan2025omnimanip,deng2020self}.
Despite remarkable advances~\cite{caraffa2024freeze, wang2026wapr, wen2024foundationpose, kuang2026conceptpose}, state-of-the-art estimators still struggle with occlusion, clutter, and visual ambiguity~\cite{nardon2025chip,manhardt2019explaining}, and are typically evaluated on \emph{predefined observations}, i.e.~images acquired from viewpoints that cannot be controlled (Fig.~\ref{fig:teaser}, left).
With a camera mounted on a robot arm, \emph{active pose estimation} lifts this constraint by choosing where to acquire new observations, revealing occluded parts of the target and progressively improving its pose estimate.
Existing strategies select the next viewpoint by reducing the uncertainty of the estimated pose~\cite{doumanoglou2016recovering, jin2025se3poseflow, yang2025active} or by maximising the predicted visibility of the target, optionally with vision-language reasoning~\cite{liu2025activepose}.

However, which strategies work best, and when, remains unclear.
Existing methods are evaluated with different pose estimators, datasets, and camera-motion constraints~\cite{yang2025active}, making direct comparisons difficult.
Established benchmarks such as BOP~\cite{hodan2018bop} provide predefined observations, and real-robot experiments depend on specific hardware and are difficult to reproduce. As a result, it is unknown whether sophisticated strategies outperform simple heuristics, how occlusion, movement budgets, and pose estimators affect performance, and which components matter most.

To address these issues, we introduce a new benchmark, \ourbenchmark, which extends BOP from predefined observations to active 6D pose estimation (Fig.~\ref{fig:teaser}, right).
It comprises 60 scenes, including simulated recreations of annotated BOP scenes and densely cluttered environments, with 17 T-LESS scenes~\cite{hodan2017tless} also reconstructed from real images with 3D Gaussian Splatting (3DGS)~\cite{kerbl20233d}.
\ourbenchmark lets active methods select among 1,512 candidate viewpoints per scene, whose RGB-D observations are revealed only when selected, over 1,848 episodes with shared initial conditions, three levels of initial target visibility, and metric camera-travel budgets.
Using the standard BOP metrics, \ourbenchmark enables controlled comparisons of pose estimators, viewpoint selection strategies, and the way multiple observations are combined into the final pose, independently of robot-specific constraints.
To assess sim-to-real consistency, we evaluate viewpoint selection strategies on synthetic, 3DGS-rendered, and real T-LESS observations, obtaining consistent rankings across all three settings.

Using \ourbenchmark, we systematically compare five representative pose estimators with simple heuristics and re-implementations of prior viewpoint selection strategies~\cite{liu2025activepose, sock2017multi}, whose code is not public.
We find that acquiring additional observations matters more than the choice of estimator: moving the camera, even to random viewpoints, raises the AR of the five estimators from 26--43\% to 64--73\% averaged over budgets, and reduces the gap between the best and worst estimator from 16 to 9 points.
Surprisingly, simple geometric heuristics, such as selecting the farthest viewpoint, outperform more elaborate pose-guided strategies.
A closer look points to unreliable initial hypotheses: under heavy occlusion, the initial estimate is often wrong, sometimes locked onto a nearby object, and pose-guided strategies that trust it struggle to recover. ActivePose, for instance, recovers fewer initially failed estimates than random selection (35.3\% vs.\ 43.6\% on BOP layouts).
Active pose estimation methods must therefore address not only \emph{where to look}, but also \emph{what to trust}.

Motivated by these findings, we propose \ourmethod (\underline{P}ose \underline{R}eliability-\underline{O}riented \underline{V}iewpoint \underline{E}xploration), a training-free, estimator-agnostic method that verifies the pose hypotheses accumulated across viewpoints against all acquired observations with occlusion-aware multi-view verification, and uses their reliability to balance confirming well-supported hypotheses with exploring unobserved regions.
\ourmethod outperforms all competitors with every pose estimator, 
by 9.9 AR on average, and remains the best (+1.8 AR) even when every competitor is given our verification.
Under the tightest budget, it recovers up to 15.5 points more initially failed estimates than the best competitor, and its verification alone raises mean AR from 77.1\% to 84.2\% compared with using the pose estimator score, slightly outperforming a trained pose scorer without any training.

\noindent In summary, our contributions are:
\begin{itemize}
\item We introduce \ourbenchmark, an interactive benchmark for active 6D pose estimation with controlled initial occlusion and camera-travel budgets, including 3DGS reconstructions of real scenes and validation on real T-LESS images.
\item We provide a systematic evaluation revealing that additional observations outweigh pose estimator choice, simple geometric heuristics are surprisingly competitive, and unreliable hypotheses steer viewpoint selection towards uninformative views.
\item We propose \ourmethod, a training-free, estimator-agnostic method coupling occlusion-aware multi-view verification with reliability-aware viewpoint selection.
\end{itemize}

\section{Related work}\label{sec:related}

\noindent\textbf{Methods for 6D pose estimation}
of objects unseen during training differ in the prior information they require, including CAD models~\cite{labbe:hal-03910329,lin2024sam6d,wen2024foundationpose}, reference images or videos~\cite{wen2024foundationpose,sun2022onepose,liu2022gen6d}, or textual descriptions~\cite{corsetti2024oryon,corsetti2025horyon}.
We focus on CAD-based RGB-D pose estimation, following the established BOP setting~\cite{hodan2018bop}: known object geometry enables rendering pose hypotheses to verify them against observations and to predict object visibility from candidate viewpoints.
These methods estimate poses from a single image or a fixed set of views, but do not decide where to move the camera. Our benchmark instead evaluates them within an active acquisition setting, in which any pose estimator can be paired with a viewpoint selection strategy, under different levels of target occlusion.

\noindent\textbf{Multi-view pose estimation and hypothesis verification.}
Multiple observations can resolve ambiguities caused by occlusion, either by fusing per-view predictions or reconstructions~\cite{li2018unified, wada2020morefusion} or by jointly refining hypotheses across views~\cite{labbe2020cosypose, mikevstikova2026alignpose}.
Hypothesis verification ranges from global geometric verification~\cite{aldoma2012global} to learned render-and-compare scorers that rank pose hypotheses~\cite{labbe:hal-03910329,wen2024foundationpose}. All these methods verify hypotheses once on a given set of observations, without deciding which to acquire next. We instead accumulate, for every hypothesis, a support over all visited views and a reliability of that support, and use both to select the final estimate and the next viewpoint.

\begin{figure*}[t!]
    \begin{overpic}[width=1.0\linewidth,clip,trim={0px 0px 0px 0px}]{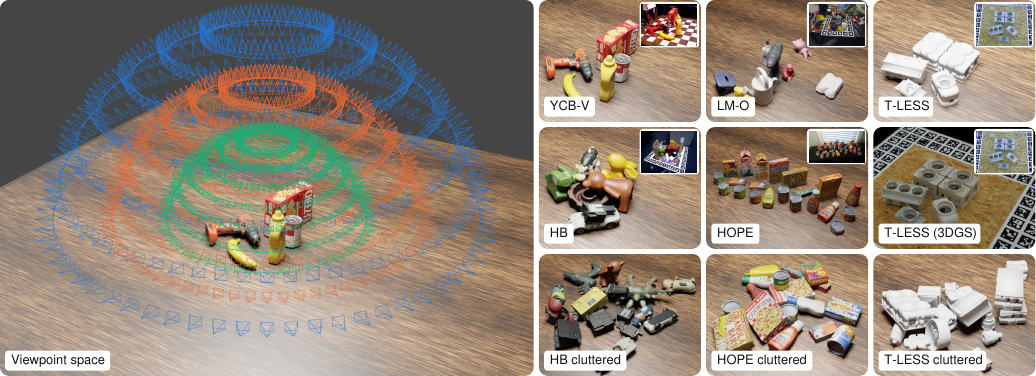}
    \end{overpic}

    \caption{
    \ourbenchmark lets methods interact with BOP scenes by actively moving the camera among a set of candidate viewpoints (left).
    Its synthetic scenes (right) reproduce the object placement of their BOP counterparts (top, original image in the inset) and extend them with distractor objects in the \emph{cluttered} variants (bottom).
    }
    \label{fig:bench}
    \vspace{-0.3cm}
\end{figure*}

\noindent\textbf{Active 6D pose estimation methods} select camera viewpoints to reduce pose ambiguity under occlusion and clutter, using learned uncertainty predictors~\cite{doumanoglou2016recovering}, the entropy of accumulated and verified hypotheses combined with motion cost~\cite{sock2017multi}, non-myopic belief planning~\cite{atanasov2014nonmyopic}, or uncertainty models built on modern estimators~\cite{yang2025active, jin2025se3poseflow}. ActivePose~\cite{liu2025activepose} combines pose entropy from FoundationPose hypotheses with judgements from GPT-4o, a proprietary vision-language model. 
Rather than relying on pose uncertainty or predicted visibility, \ourmethod assesses hypothesis reliability through multi-view visual consistency and balances confirming plausible poses with exploring poorly observed regions, without task-specific training or external language models.

\noindent\textbf{Benchmarks.}
BOP~\cite{hodan2018bop} standardises pose estimation protocols on predefined observations.
ROBI and T-ROBI~\cite{yang2021robi, yang2025active} offer multi-view recordings of bin-picking scenes, but methods cannot acquire observations beyond the recorded viewpoints.
ActiveArena~\cite{li2026activearena} evaluates active perception in robotic manipulation through task success rather than 6D pose accuracy.
BRAVE-6D~\cite{ausserlechner2026brave} is more closely related, with 3DGS scenes in which an agent moves the camera towards small objects.
Instead, \ourbenchmark focuses on the perception problem itself: built on five BOP datasets, it provides standardised episodes with controlled initial occlusion and metric camera-travel budgets, and evaluates interchangeable pose estimators and viewpoint selection strategies on the same episodes, without robot-specific motion planning.

\section{\ourbenchmark}\label{sec:benchmark}

\begin{table}[t!]
\renewcommand{\arraystretch}{.95}
\tabcolsep 7pt
\caption{
Comparison with related benchmarks.
Active: allows active viewpoint selection;
6D eval.: provides GT object 6D poses;
Travel: imposes camera-travel budgets;
Occl.: provides controlled initial occlusion;
Public: publicly available ($\dagger$: upon acceptance).
}
\label{tab:bench_feat}

\resizebox{\columnwidth}{!}{%
    \begin{tabular}{rlccccc}
    \toprule
    \footnotesize \color{gray} \# & Benchmark & Active & 6D eval. & Travel & Occl. & Public \\
    \toprule
    \footnotesize \color{gray} 1 & BOP~\cite{hodan2018bop} &  & \ding{51} &  &  & \ding{51} \\
    \footnotesize \color{gray} 2 & ROBI~\cite{yang2021robi} / T-ROBI~\cite{yang2025active} &  & \ding{51} &  &  & \ding{51} \\
    \footnotesize \color{gray} 3 & ActiveArena~\cite{li2026activearena} & \ding{51} &  &  &  & \ding{51} \\
    \footnotesize \color{gray} 4 & BRAVE-6D~\cite{ausserlechner2026brave} & \ding{51} & \ding{51} &  &  &  \\
    \rowcolor{light_azure} \footnotesize \color{gray} 5 & \ourbenchmark (ours) & \ding{51} & \ding{51} & \ding{51} & \ding{51} & \ding{51}$^\dagger$ \\
    \bottomrule
    \end{tabular}
}
\vspace{-3mm}
\end{table}

\ourbenchmark repurposes BOP~\cite{hodan2018bop} scenes for active 6D pose estimation, allowing methods to select additional RGB-D viewpoints within explorable scenes.
Starting from a partially occluded observation, methods iteratively acquire new views to improve the target's pose estimate.
Unlike prior benchmarks, \ourbenchmark enables controlled comparisons of pose accuracy and viewpoint selection under shared initial occlusion and metric camera-travel budgets (\cref{tab:bench_feat}).

\subsection{Task definition}\label{sec:task}
Each scene provides a finite set of candidate camera poses $\mathcal{V} \subset \mathrm{SE(3)}$, known to the method, and a travel cost $d(\mathbf{v}_i,\mathbf{v}_j)$ between viewpoints $\mathbf{v}_i,\mathbf{v}_j$.
The method is given the CAD model $\mathcal{M}$ of the target and starts from an initial viewpoint $\mathbf{v}_0 \in \mathcal{V}$, from which the target is partially occluded.
At $\mathbf{v}_0$ the method returns an initial estimate $\hat{\mathbf{P}}_0$.
At each step $t=1,\dots,T$, it selects an unvisited viewpoint $\mathbf{v}_t \in \mathcal{V}$ based only on the observations acquired so far, receives the RGB-D observation $\mathbf{o}_t$ and returns an updated estimate $\hat{\mathbf{P}}_t \in \mathrm{SE(3)}$ of the target, expressed in the frame of the initial camera.
The protocol restricts methods to observations from visited viewpoints and predictions derived from them, while ground-truth poses and visibility annotations are used only for evaluation.
How the acquired observations are combined into $\hat{\mathbf{P}}_t$ is part of the method; we additionally evaluate this final-answer step in isolation by fixing the acquired viewpoints (\cref{tab:abl_poseverification}).

\noindent\textbf{Budgeted setting.}
A method makes $T=4$ moves whose cumulative travel must satisfy $\sum_{t=1}^{T} d(\mathbf{v}_{t-1},\mathbf{v}_t)\le B$.
No move may use more than the remaining budget divided by the number of remaining moves, so that every method acquires the same number of observations. 
$T=4$ encourages efficient viewpoint selection, as in robotic settings, while leaving room to recover from a wrong initial estimate; results without a travel budget and with more moves are reported in the \suppmat and lead to the same conclusions.
We evaluate the final estimate $\hat{\mathbf{P}}_T$ and record intermediate ones to analyse recovery along the trajectory.

\noindent\textbf{Target localisation.}
In the \emph{realistic} setting, target candidates are obtained on the acquired observations by the instance segmentation module (ISM) of SAM-6D~\cite{lin2024sam6d} from the CAD model, and the highest-scoring detection is used as the target mask. All pose estimators receive the same masks.
In the \emph{oracle-mask} setting (\suppmat), ground-truth visible masks are provided, isolating pose estimation, viewpoint selection, and the final answer from detection errors.

\begin{table}[t!]
\tabcolsep 8pt
\caption{
\ourbenchmark statistics (number of scenes, unique target objects, episodes, and rendered views) across BOP dataset variants (synthetic, 3DGS, and cluttered).
}
\label{tab:bench_stat}

\resizebox{\columnwidth}{!}{%
\begin{tabular}{r l rrrr}
    \toprule
    \footnotesize \color{gray} \# & Dataset & Scenes & Objects & Episodes & Views \\
    \toprule
    \footnotesize \color{gray} 1 & YCB-V synthetic & 12 & 15 & 288 & 18,100 \\
    \footnotesize \color{gray} 2 & LM-O synthetic & 1  & 3  & 24  & 1,500 \\
    \footnotesize \color{gray} 3 & T-LESS synthetic & 17 & 23 & 408 & 25,700 \\
    \footnotesize \color{gray} 4& T-LESS 3DGS & 17 & 23 & 408 & 25,700 \\
    \footnotesize \color{gray} 5 & T-LESS cluttered & 4 & 4 & 96 & 6,000 \\
    \footnotesize \color{gray} 6 & HB synthetic & 13 & 21 & 312 & 19,500 \\
    \footnotesize \color{gray} 7 & HB cluttered & 4  & 4  & 96  & 6,000 \\
    \footnotesize \color{gray} 8 & HOPE synthetic & 5  & 10 & 120 & 7,400 \\
    \footnotesize \color{gray} 9 & HOPE cluttered & 4 & 4 & 96 & 6,000 \\
    \midrule
    \footnotesize \color{gray} 10 & Total & 77 & 78 & 1,848 & 115,900 \\
    \bottomrule
\end{tabular}
}
\vspace{-3mm}
\end{table}

\subsection{Data construction}\label{sec:dataset_construction}

We construct \ourbenchmark from five BOP datasets providing annotated real test or validation scenes and 3D object models: T-LESS~\cite{hodan2017tless}, YCB-V~\cite{xiang2017posecnn}, LM-O~\cite{brachmann2014learning}, HB~\cite{kaskman2019hb}, and HOPE~\cite{tyree20226}.
It comprises 60 scenes (48 \emph{BOP layouts} and 12 \emph{cluttered} scenes), with 17 T-LESS layouts additionally rendered from 3DGS reconstructions of the real scenes, for a total of 77 scene versions (\cref{tab:bench_stat}).

\noindent\textbf{BOP layouts.}
We recreate the original object arrangements in BlenderProc~\cite{denninger2019blenderproc}, placing 3D models of annotated objects at their ground-truth poses. The supporting table is recovered by fitting a plane with RANSAC to depth measurements outside the object masks, defining a common world frame with the tabletop at $z=0$. Unannotated background clutter is not reproduced. These controlled reconstructions allow us to study pose estimation and viewpoint selection under reproducible geometric configurations. For T-LESS, \ourbenchmark also includes photorealistic 3D Gaussian Splatting (3DGS) reconstructions~\cite{kerbl20233d, kheradmand20243d} of the real scenes, built from high-resolution RGB images with depth-constrained geometry; on held-out views they achieve an average PSNR of 32.0\,dB and SSIM of 0.948 (per-scene results in the \suppmat). Since BOP-layout observations are rendered from the same CAD models used by render-and-compare estimators and verifiers, this domain favours such methods; the 3DGS domain removes this advantage and, together with real T-LESS images, is used to validate our conclusions (\cref{sec:real_validation}).

\noindent\textbf{Cluttered.}
We generate scenes using T-LESS, HB, and HOPE, whose larger object collections support diverse target-distractor configurations.
For each target, distractor objects of comparable sizes are dropped into a confined tabletop region using BlenderProc's physics simulation.
This produces challenging arrangements with frequent mutual occlusions, complementing the original BOP layouts (\cref{fig:bench}).

\noindent\textbf{Viewpoint space.}
Following the hemispherical arrangements commonly used to observe tabletop objects in robotic perception~\cite{pan2024integrating}, the candidate set $\mathcal{V}$ consists of three concentric hemispherical domes with radii of 40, 60, and 80\,cm around the scene centre.
Each dome contains 504 candidate viewpoints, distributed over seven elevation rings ($12.5^\circ$--$75^\circ$) and 72 azimuths at $5^\circ$ intervals, with cameras facing the scene centre with zero roll.
We define $d(\mathbf{v}_i,\mathbf{v}_j)$ as a geometric approximation of camera-travel distance around the scene.
For viewpoints on the same dome, the cost is their geodesic distance along the spherical surface.
For viewpoints on different domes, it is the shortest path combining geodesic motion with radial transitions between adjacent domes.
This model captures the cost of changing viewpoints without imposing robot-specific kinematic constraints.

\noindent\textbf{Observations and annotations.}
RGB-D observations are rendered with BlenderProc for simulated scenes and with a GS rasteriser~\cite{ye2025gsplat} for 3DGS scenes, at the same viewpoints and with the camera intrinsics of the original sensors.
Object masks, visible masks, and visibility fractions are computed from the scene geometry, and all data follow the BOP format, so existing pose estimators run without modification.

\noindent\textbf{Episodes.}
An episode is defined by a scene, a target CAD model, and an initial viewpoint $\mathbf{v}_0$ on the outer dome. We consider only targets appearing once in the scene, so that each target is uniquely identified by its CAD model. Initial viewpoints are selected according to target visibility, defining three difficulty levels: L1 (90\%--70\%), L2 (70\%--30\%), and L3 (30\%--10\%). Each scene contributes 24 episodes: six for L1, twelve for L2, and six for L3, distributed evenly among its targets (up to three per scene), for a total of 1,848 episodes. Initial viewpoints are sampled at evenly spaced visibility quantiles, with the number of episodes proportional to each level's visibility range to ensure balanced coverage.

\subsection{Evaluation protocol}

\noindent\textbf{Pose accuracy.}
We use the BOP metrics VSD, MSSD, and MSPD~\cite{hodan2018bop}.
Average recall (AR) averages recall over the standard thresholds and then over the three metrics, with poses expressed in the frame of the initial camera.
We report AR for budgets of 100, 200, and 300\,cm and their average, which is our main metric, both overall and per occlusion level (L1--L3). VSD is computed with the depth of the initial view and thus only scores the target surface visible there, which is small for occluded targets. Rankings are unchanged when AR is computed from MSSD and MSPD only (see \suppmat).

\noindent\textbf{Failure recovery.}
An estimate is correct if its MSSD error is below 10\% of the object diameter.
Among the episodes whose initial estimate $\hat{\mathbf{P}}_0$ is wrong, we report the fraction whose estimate is correct after four, two, and one acquired observations and remains correct until the end of the path.

\section{\ourmethod}\label{sec:method}

\begin{figure*}
    \centering
    \includegraphics[width=1.0\linewidth]{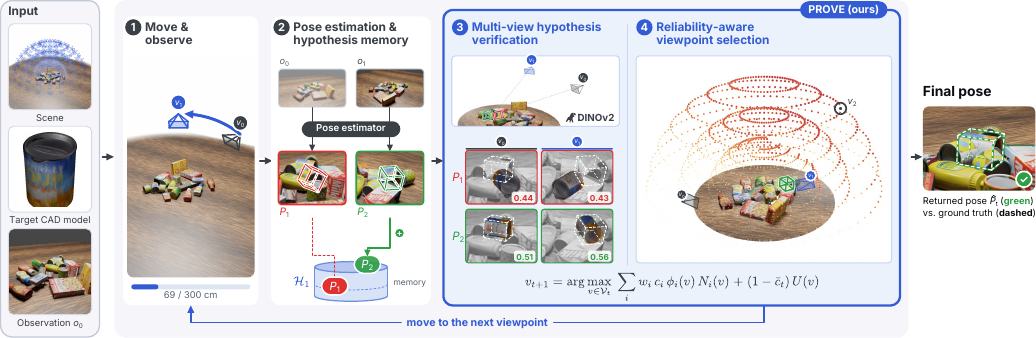}

    \caption{
    Given a scene, a target CAD model, and an occluded initial observation $\mathbf{o}_0$ from view $\mathbf{v}_0$, \ourmethod repeats four steps: it (1) moves the camera within the travel budget, (2) adds the pose from an off-the-shelf estimator to a hypothesis memory, (3) verifies all stored hypotheses against all acquired observations, giving each a belief $w_i$ and a confidence $c_i$, and (4) selects the next view, confirming reliable hypotheses and exploring unobserved regions otherwise.
    After each iteration, the hypothesis with the highest belief is returned.
    }
    \label{fig:diagram}
    \vspace{-0.3cm}
\end{figure*}

As our analysis of \ourbenchmark reveals that unreliable pose hypotheses can mislead viewpoint selection, we introduce \ourmethod, a method that explicitly assesses pose reliability before selecting the next viewpoint (\cref{fig:diagram}).
\ourmethod maintains a \emph{hypothesis memory} containing the pose hypotheses generated along the camera trajectory.
An occlusion-aware \emph{multi-view hypothesis verification} module evaluates these hypotheses against all acquired observations and selects the pose to return.
The resulting scores guide \emph{reliability-aware viewpoint selection}, balancing the confirmation of well-supported hypotheses from complementary viewpoints with the exploration of poorly observed regions.
\ourmethod is training-free and estimator-agnostic, requiring only the target CAD model $\mathcal{M}$, the acquired observations, and the outputs of an off-the-shelf pose estimator.

\subsection{Hypothesis memory}\label{sec:accumulation}
At each viewpoint $\mathbf{v}_{t}$, an off-the-shelf pose estimator predicts the target pose from the observation $\mathbf{o}_{t}$ and the target mask.
The predicted pose is mapped to the world reference frame and added to a memory $\mathcal{H}_t=\{\mathbf{P}_i\}$ which preserves competing pose hypotheses obtained from different viewpoints, so that each can be verified against later observations.

\subsection{Multi-view hypothesis verification}\label{sec:final_answer}
For each hypothesis $\mathbf{P}_{i}\in\mathcal{H}_t$ and each acquired observation $\mathbf{o}_{k}$ with $k=0,\dots,t$, we render $\mathcal{M}$ at $\mathbf{P}_i$ from $\mathbf{v}_{k}$ and keep only the pixels that are not behind the observed depth, i.e.~the part of the object that should be visible given the observed occluders.
The similarity $s_i(k)$ is the mean cosine similarity between frozen DINOv2~\cite{oquab2023dinov2} patch features of the rendered and observed crops over these visible patches.

\noindent\textbf{Belief.}
Let $\mathcal{I}_k$ denote the indices of the hypotheses whose rendering covers at least four feature patches in observation $\mathbf{o}_k$. The support of $\mathbf{P}_i$ accumulates over the acquired observations:
\begin{equation}
b_i = \sum_{\substack{k \le t\\ i \in \mathcal{I}_k}}
\frac{\exp(s_i(k)/\tau)}
{\sum_{j \in \mathcal{I}_k}\exp(s_j(k)/\tau)},
\label{eq:belief}
\end{equation}
where $\tau=0.05$.
The belief is the normalised support $w_i=b_i/\sum_j b_j$, and the returned estimate is $\hat{\mathbf{P}}_{t}=\mathbf{P}_{i^*}$ with $i^{*}=\arg\max_{i} b_{i}$, expressed in the frame of the initial camera.

\noindent\textbf{Confidence.}
Belief is relative: a single hypothesis receives $w_i=1$ regardless of how well it matches the observations.
We therefore define an absolute confidence
\begin{equation}\label{eq:confidence}
c_i = \mathrm{sig}\!\left( (\bar{s}_i-\mu_s) / \sigma_s \right),
\end{equation}
where sig is the sigmoid, and $\bar{s}_i$ is the mean of $s_i(k)$ over observations with $i\in\mathcal{I}_k$.
$\mu_s$ and $\sigma_s$ normalise the similarity before the sigmoid.

\subsection{Reliability-aware viewpoint selection}\label{sec:selection}
To select the next viewpoint, \ourmethod scores each candidate viewpoint $\mathbf{v}\in\mathcal{V}_t$, i.e.~the unvisited viewpoints allowed by the travel constraints at step $t$, by trading off confirming plausible hypotheses, $C(\mathbf{v})$, against exploring unobserved space, $U(\mathbf{v})$, according to the overall reliability $\bar c_t=\sum_i w_i c_i$:
\begin{equation}
\mathbf{v}_{t+1} = \underset{\mathbf{v} \in \mathcal{V}_t}{\arg\max}\; \bar c_t\, C(\mathbf{v}) + (1-\bar c_t)\, U(\mathbf{v})\,.
\label{eq:viewpoint_selection}
\end{equation}
With reliable hypotheses ($\bar c_t\!\to\!1$) \ourmethod confirms them; otherwise ($\bar c_t\!\to\!0$) it explores. This adaptive score avoids tuning a fixed balance (\cref{tab:abl_viewselection}).

\noindent\textbf{Confirmation.}
$\bar{c}_t C(\mathbf{v}) = \sum_i w_i c_i\,\phi_i(\mathbf{v}) N_i(\mathbf{v})$ measures how well $\mathbf{v}$ re-observes the hypotheses, weighted by belief and confidence.
$\phi_i(\mathbf{v})\in[0,1]$ is the fraction of $\mathcal{M}$ at $\mathbf{P}_i$ predicted to be visible from $\mathbf{v}$ given the observed scene.
$N_i(\mathbf{v})=\min\big(1,\min_{k\le t}\angle_i(\mathbf{v},\mathbf{v}_k)/\theta\big)$ penalises viewpoints close to the visited ones without rewarding arbitrarily large moves, where $\angle_i$ is the angle between camera centres seen from the centre of $\mathcal{M}$ at $\mathbf{P}_i$, and $\theta=30^\circ$.

\noindent\textbf{Exploration.}
When no hypothesis is reliable, the correct pose may lie in a region not yet observed.
We sample points uniformly in the workspace, a cylinder enclosing the tabletop, and keep those unobserved in all acquired views. $U(\mathbf{v})\in[0,1]$ is the fraction of the remaining points that would become visible from $\mathbf{v}$. Being independent of the hypotheses, $U$ cannot be misled by them.

\noindent\textbf{Visibility prediction.}
$\phi_i$ and $U$ are predicted using only $\mathcal{M}$, the hypotheses, and the depth of the acquired observations: observed surfaces act as occluders and unobserved regions are assumed empty, an optimistic approximation that requires no future observations or ground-truth geometry.

\noindent\textbf{Hyperparameters.}
\label{sec:hyperparameters}
The temperature $\tau$, the four-patch threshold, $\theta$, the workspace, $\mu_s$, and $\sigma_s$ are set once on additional cluttered scenes disjoint from \ourbenchmark and kept fixed across experiments (details and sensitivity analysis in the \suppmat).

\section{Experiments}\label{sec:results}

We compare \ourmethod with a static-camera baseline, two active 6D pose estimation methods, and three viewpoint selection heuristics.
The active methods are Sock et al.~\cite{sock2017multi} and ActivePose~\cite{liu2025activepose}, which we re-implement following the original papers.
To use ActivePose with every estimator, we keep its object-specific entropy maps, computed offline with FoundationPose~\cite{wen2024foundationpose}, and orient them with the current pose estimate.
We also replace GPT-4o with Qwen~\cite{bai2025qwen25vl} in its VLM-based ambiguity check.
The heuristics are \emph{Random}, which picks a reachable viewpoint uniformly, \emph{Maximum visibility}, which maximises the predicted visibility of the current estimate given the observed occluders, and \emph{Farthest}, which maximises the angular distance from all visited viewpoints~\cite{yang2025active}.
We pair each strategy with five off-the-shelf pose estimators, namely ICP~\cite{besl1992icp}, SAM-6D~\cite{lin2024sam6d}, FreeZe~\cite{caraffa2024freeze}, WAPR~\cite{wang2026wapr}, and FoundationPose.
We report the BOP average recall (AR)~\cite{hodan2018bop}.
More ablations are in the \suppmat

\subsection{Quantitative results}

\begin{table*}[t!]
\setlength{\tabcolsep}{2pt}
\caption{
Pose accuracy (AR) on \ourbenchmark of viewpoint selection strategies (rows) with off-the-shelf pose estimators (columns), by camera-travel budget (top) and initial target visibility (bottom).
Final poses follow each method's design: ActivePose returns the last estimate as in~\cite{liu2025activepose}, Sock et al.\ and \ourmethod use their own verification, the heuristics and \ourmethod (w/o verif.) the highest-scoring estimate. The last column shares our verification across all strategies, isolating the contribution of viewpoint selection.
Colours mark \colorbox{light_green}{\protect\vphantom{hard}\protect\smash{easy}}, \colorbox{light_yellow}{\protect\vphantom{hard}\protect\smash{medium}}, and \colorbox{light_red}{\protect\vphantom{hard}\protect\smash{hard}} settings.
$^\dagger$: our re-implementation or adaptation.
\textbf{Bold}: best per column.
Our results and gains are \colorbox{light_azure}{\protect\vphantom{hard}\protect\smash{highlighted}}.
}
\label{tab:quant}

\resizebox{\textwidth}{!}{%
\begin{tabular}{r l | ccc | ccc | ccc | ccc | ccc | c | c}
    \toprule
    & \multicolumn{1}{l}{} & \multicolumn{15}{c}{Camera-travel budget (cm)} & \multicolumn{1}{l}{} & \multicolumn{1}{l}{} \\
    \multirow{2}{*}{\footnotesize \color{gray} \#} & \multirow{2}{*}{Viewpoint selection} & \multicolumn{3}{c|}{ICP$^\dagger$} & \multicolumn{3}{c|}{SAM-6D~\cite{lin2024sam6d}} & \multicolumn{3}{c|}{FreeZe$^\dagger$~\cite{caraffa2024freeze}} & \multicolumn{3}{c|}{WAPR~\cite{wang2026wapr}} & \multicolumn{3}{c|}{FoundationPose~\cite{wen2024foundationpose}} & \multirow{2}{*}{Avg} & \multirow{2}{*}{\shortstack{Avg w/\\our verif.}} \\
    & & \colorbox{light_green}{300\,cm} & \colorbox{light_yellow}{200\,cm} & \colorbox{light_red}{100\,cm} & \colorbox{light_green}{300\,cm} & \colorbox{light_yellow}{200\,cm} & \colorbox{light_red}{100\,cm} & \colorbox{light_green}{300\,cm} & \colorbox{light_yellow}{200\,cm} & \colorbox{light_red}{100\,cm} & \colorbox{light_green}{300\,cm} & \colorbox{light_yellow}{200\,cm} & \colorbox{light_red}{100\,cm} & \colorbox{light_green}{300\,cm} & \colorbox{light_yellow}{200\,cm} & \colorbox{light_red}{100\,cm} & & \\
    \midrule
    \footnotesize \color{gray} 1 & None (static) & 26.4 & 26.4 & 26.4 & 37.4 & 37.4 & 37.4 & 36.3 & 36.3 & 36.3 & 41.0 & 41.0 & 41.0 & 42.7 & 42.7 & 42.7 & 36.8 & 36.8 \\
    \footnotesize \color{gray} 2 & ActivePose$^\dagger$~\cite{liu2025activepose} & 59.7 & 58.5 & 47.6 & 61.4 & 58.3 & 49.5 & 64.6 & 61.5 & 52.6 & 62.4 & 62.0 & 50.8 & 63.1 & 60.1 & 52.1 & 57.6 & 70.0 \\
    \footnotesize \color{gray} 3 & Sock et al.$^\dagger$~\cite{sock2017multi} & 70.2 & 66.4 & 53.6 & 76.9 & 73.8 & 63.7 & 74.2 & 71.2 & 58.2 & 78.1 & 76.2 & 65.9 & 79.0 & 75.8 & 66.5 & 70.0 & 77.3 \\
    \footnotesize \color{gray} 4 & Random & 71.0 & 67.1 & 53.6 & 77.0 & 73.7 & 62.4 & 75.2 & 71.5 & 58.7 & 78.3 & 74.9 & 64.0 & 79.1 & 75.5 & 65.1 & 69.8 & 77.8 \\
    \footnotesize \color{gray} 5 & Max visibility & 70.8 & 70.5 & 62.0 & 77.4 & 74.8 & 70.2 & 78.9 & 75.3 & 67.2 & 78.4 & 76.9 & 70.4 & 79.2 & 78.2 & 71.2 & 73.4 & 79.0 \\
    \footnotesize \color{gray} 6 & Farthest & 78.2 & 73.9 & 62.7 & 77.6 & 75.8 & 68.0 & 79.4 & 76.7 & 67.2 & 79.1 & 76.9 & 70.4 & 79.7 & 77.7 & 71.0 & 74.3 & 82.4 \\
    \rowcolor{light_azure} \footnotesize \color{gray} 7 & \ourmethod{} (w/o verif.)\hspace{1mm} & 79.1 & 77.1 & 67.5 & 80.4 & 78.4 & 71.2 & 81.5 & 78.9 & 71.2 & 81.6 & 79.7 & 72.9 & 82.3 & 80.4 & 74.7 & 77.1 & \textbf{84.2} \\
    \rowcolor{light_azure} \footnotesize \color{gray} 8 & \ourmethod{} (ours) & \textbf{86.5} & \textbf{85.0} & \textbf{74.7} & \textbf{87.0} & \textbf{85.7} & \textbf{77.0} & \textbf{88.3} & \textbf{86.7} & \textbf{78.6} & \textbf{89.3} & \textbf{87.7} & \textbf{79.0} & \textbf{89.7} & \textbf{87.9} & \textbf{80.2} & \textbf{84.2} & \textbf{84.2} \\
    \rowcolor{light_azure} \footnotesize \color{gray} 9 & $\Delta$ best competitor & \textcolor{mygreen}{+8.3} & \textcolor{mygreen}{+11.1} & \textcolor{mygreen}{+12.0} & \textcolor{mygreen}{+9.4} & \textcolor{mygreen}{+9.9} & \textcolor{mygreen}{+6.8} & \textcolor{mygreen}{+8.9} & \textcolor{mygreen}{+10.0} & \textcolor{mygreen}{+11.4} & \textcolor{mygreen}{+10.2} & \textcolor{mygreen}{+10.8} & \textcolor{mygreen}{+8.6} & \textcolor{mygreen}{+10.0} & \textcolor{mygreen}{+9.7} & \textcolor{mygreen}{+9.0} & \textcolor{mygreen}{+9.9} & \textcolor{mygreen}{+1.8} \\
    \midrule

    & \multicolumn{1}{l}{} & \multicolumn{15}{c}{Visibility fraction (\%)} &  \multicolumn{1}{l}{} &  \multicolumn{1}{l}{} \\
    \multirow{2}{*}{\footnotesize \color{gray} \#} & \multirow{2}{*}{Viewpoint selection} & \multicolumn{3}{c|}{ICP$^\dagger$} & \multicolumn{3}{c|}{SAM-6D~\cite{lin2024sam6d}} & \multicolumn{3}{c|}{FreeZe$^\dagger$~\cite{caraffa2024freeze}} & \multicolumn{3}{c|}{WAPR~\cite{wang2026wapr}} & \multicolumn{3}{c|}{FoundationPose~\cite{wen2024foundationpose}} & \multirow{2}{*}{Avg} & \multirow{2}{*}{\shortstack{Avg w/\\our verif.}} \\
    & & \colorbox{light_green}{90--70\%} & \colorbox{light_yellow}{70--30\%} & \colorbox{light_red}{30--10\%} & \colorbox{light_green}{90--70\%} & \colorbox{light_yellow}{70--30\%} & \colorbox{light_red}{30--10\%} & \colorbox{light_green}{90--70\%} & \colorbox{light_yellow}{70--30\%} & \colorbox{light_red}{30--10\%} & \colorbox{light_green}{90--70\%} & \colorbox{light_yellow}{70--30\%} & \colorbox{light_red}{30--10\%} & \colorbox{light_green}{90--70\%} & \colorbox{light_yellow}{70--30\%} & \colorbox{light_red}{30--10\%} & & \\
    \midrule
    \footnotesize \color{gray} 10 & None (static) & 52.0 & 24.1 & 5.3 & 62.8 & 37.4 & 12.0 & 62.7 & 36.1 & 10.5 & 65.0 & 41.9 & 15.1 & 66.5 & 43.7 & 16.8 & 36.8 & 36.8 \\
    \footnotesize \color{gray} 11 & ActivePose$^\dagger$~\cite{liu2025activepose} & 68.5 & 54.0 & 44.7 & 62.4 & 55.8 & 51.5 & 71.5 & 58.7 & 49.3 & 66.0 & 56.8 & 54.0 & 63.5 & 59.2 & 51.8 & 57.6 & 70.0 \\
    \footnotesize \color{gray} 12 & Sock et al.$^\dagger$~\cite{sock2017multi} & 72.3 & 62.8 & 55.7 & 76.3 & 71.8 & 66.0 & 74.9 & 67.8 & 60.9 & 78.5 & 73.9 & 67.2 & 78.5 & 74.2 & 68.1 & 70.0 & 77.3 \\
    \footnotesize \color{gray} 13 & Random & 71.8 & 63.5 & 56.7 & 76.6 & 71.0 & 65.5 & 76.1 & 68.2 & 61.4 & 77.9 & 72.6 & 66.6 & 79.0 & 73.3 & 67.4 & 69.8 & 77.8 \\
    \footnotesize \color{gray} 14 & Max visibility & 74.1 & 67.8 & 61.3 & 78.1 & 74.6 & 69.2 & 80.9 & 73.7 & 67.0 & 79.6 & 75.6 & 70.2 & 80.1 & 76.7 & 71.3 & 73.4 & 79.0 \\
    \footnotesize \color{gray} 15 & Farthest & 75.4 & 71.0 & 69.0 & 76.8 & 73.6 & 71.5 & 79.3 & 73.8 & 70.9 & 78.7 & 75.0 & 73.0 & 79.9 & 75.4 & 73.8 & 74.3 & 82.4 \\
    \rowcolor{light_azure} \footnotesize \color{gray} 16 & \ourmethod{} (w/o verif.)\hspace{1mm} & 77.3 & 73.7 & 73.8 & 78.8 & 76.6 & 74.7 & 79.7 & 77.1 & 75.1 & 80.6 & 77.9 & 75.8 & 82.0 & 78.7 & 77.0 & 77.1 & \textbf{84.2} \\
    \rowcolor{light_azure} \footnotesize \color{gray} 17 & \ourmethod{} (ours) & \textbf{85.9} & \textbf{81.2} & \textbf{80.1} & \textbf{86.5} & \textbf{83.1} & \textbf{80.3} & \textbf{87.6} & \textbf{84.4} & \textbf{81.8} & \textbf{89.3} & \textbf{85.0} & \textbf{82.1} & \textbf{89.6} & \textbf{85.9} & \textbf{82.3} & \textbf{84.2} & \textbf{84.2} \\
    \rowcolor{light_azure} \footnotesize \color{gray} 18 & $\Delta$ best competitor & \textcolor{mygreen}{+10.5} & \textcolor{mygreen}{+10.2} & \textcolor{mygreen}{+11.1} & \textcolor{mygreen}{+8.4} & \textcolor{mygreen}{+8.5} & \textcolor{mygreen}{+8.8} & \textcolor{mygreen}{+6.7} & \textcolor{mygreen}{+10.6} & \textcolor{mygreen}{+10.9} & \textcolor{mygreen}{+9.7} & \textcolor{mygreen}{+9.4} & \textcolor{mygreen}{+9.1} & \textcolor{mygreen}{+9.5} & \textcolor{mygreen}{+9.2} & \textcolor{mygreen}{+8.5} & \textcolor{mygreen}{+9.9} & \textcolor{mygreen}{+1.8} \\
    \bottomrule
\end{tabular}
}
\vspace{-0.3cm}

\end{table*}

\cref{tab:quant} reports the AR on \ourbenchmark across camera-travel budgets (top) and initial visibility levels (bottom).

\noindent\textbf{Camera-travel budget.}
Rows 1--9 cover budgets of 300, 200, and 100\,cm, from the most permissive to the strictest.
The static camera (row~1) scores the same AR for all budgets, as it only observes the initial viewpoint $\mathbf{v}_0$.
Acquiring additional viewpoints improves all estimators: ActivePose and Sock et al.\ (rows~2--3) gain 20.8 and 33.2 Avg AR over row~1.
However, random selection (row~4) outperforms ActivePose by 12.2 Avg AR and matches Sock et al., while maximum visibility and farthest viewpoint (rows~5--6) exceed Sock et al.\ by 3.4 and 4.3.
In a fair comparison, simple heuristics thus match or outperform more elaborate methods.
\ourmethod (row~8) outperforms the best competitor in every cell and by 9.9 Avg AR.
Its viewpoints are better on their own: with the same estimator-score answer as the heuristics (row 7), they still exceed farthest by 2.8 Avg AR, and \ourmethod remains the best even when every competitor is given our verification module (last column, +1.8), with the largest gain under the tightest budget (+2.9\,AR at 100\,cm, \suppmat).
\ourmethod also reduces the spread across estimators from 16.3\,AR with a static camera to 3.8\,AR, confirming that active viewpoint acquisition matters more than the choice of estimator.

\noindent\textbf{Initial visibility.}
Rows 10--18 split the same episodes by the initial visibility of the target: 90--70\%, 70--30\%, and 30--10\%, hence Avg is unchanged.
With a static camera (row 10), the average AR across estimators drops from 61.8 to 36.6 and 11.9 as visibility decreases, an overall gap of 49.9\,AR.
\ourmethod shrinks this gap to 6.5\,AR, with its largest margin over the best competitor on the hardest level: +9.7\,AR below 30\% visibility.
At 90--70\%, ActivePose can even fall below the static camera, as its final answer is the last estimate, which can be worse than the initial one: what to trust matters.

\begin{table}[t]
\setlength{\tabcolsep}{6pt}
\caption{
Failure recovery (\%) with a 100\,cm budget, averaged over all estimators.
Fraction of episodes with a wrong initial estimate that are recovered after \colorbox{light_green}{\protect\vphantom{hard}\protect\smash{4}}, \colorbox{light_yellow}{\protect\vphantom{hard}\protect\smash{2}}, and \colorbox{light_red}{\protect\vphantom{hard}\protect\smash{1}} active observations. 
}
\label{tab:quant_recovery}

\resizebox{\columnwidth}{!}{%
\begin{tabular}{r l | ccc | ccc}
    \toprule
    \footnotesize \color{gray} \multirow{2}{*}{\#} & \multirow{2}{*}{Viewpoint selection} & \multicolumn{3}{c|}{BOP layouts} & \multicolumn{3}{c}{Cluttered} \\
    & & \colorbox{light_green}{4} & \colorbox{light_yellow}{2} & \colorbox{light_red}{1} & \colorbox{light_green}{4} & \colorbox{light_yellow}{2} & \colorbox{light_red}{1} \\
    \toprule
    \footnotesize \color{gray} 1 & ActivePose$^\dagger$~\cite{liu2025activepose} & 35.3 & 15.3 & 8.5 & 24.7 & 9.3 & 4.9 \\
    \footnotesize \color{gray} 2 & Sock et al.$^\dagger$~\cite{sock2017multi} & 44.2 & 25.1 & 14.6 & 37.7 & 18.5 & 10.5 \\
    \footnotesize \color{gray} 3 & Random & 43.6 & 25.0 & 14.1 & 35.3 & 18.6 & 10.3 \\
    \footnotesize \color{gray} 4 & Max visibility & 55.6 & 34.0 & 19.5 & 39.9 & 20.9 & 12.2 \\
    \footnotesize \color{gray} 5 & Farthest & 54.3 & 31.0 & 17.6 & 51.6 & 22.8 & 10.8 \\
    \rowcolor{light_azure} \footnotesize \color{gray} 6 & \ourmethod{} (w/o verif.) & 61.3 & 41.8 & 24.3 & 45.8 & 24.7 & 13.9 \\
    \rowcolor{light_azure} \footnotesize \color{gray} 7 & \ourmethod{} (ours) & \textbf{69.6} & \textbf{49.5} & \textbf{29.0} & \textbf{54.2} & \textbf{31.9} & \textbf{17.9} \\
    \rowcolor{light_azure} \footnotesize \color{gray} 8 & $\Delta$ best competitor & \textcolor{mygreen}{$+$14.0} & \textcolor{mygreen}{$+$15.5} & \textcolor{mygreen}{$+$9.5} & \textcolor{mygreen}{$+$2.6} & \textcolor{mygreen}{$+$9.1} & \textcolor{mygreen}{$+$5.7} \\
    \bottomrule
\end{tabular}
}
\end{table}
\begin{table}[t!]
\renewcommand{\arraystretch}{.9}
\tabcolsep 12pt
\caption{
AR across synthetic reproductions, 3DGS reconstructions, and real PrimeSense captures of T-LESS~\cite{hodan2017tless}, averaged over budgets and estimators.
All strategies use our verification. %
}
\label{tab:sim2real}

\resizebox{\linewidth}{!}{
\begin{tabular}{r l ccc}
    \toprule
    \footnotesize \color{gray} \# & Viewpoint selection & Synthetic & 3DGS & Real \\
    \midrule
    \footnotesize \color{gray} 1 & None (static)                                  & 29.9 & 30.4 & 25.6 \\
    \footnotesize \color{gray} 2 & ActivePose$^\dagger$~\cite{liu2025activepose}  & 68.8 & 60.5 & 53.6 \\
    \footnotesize \color{gray} 3 & Sock et al.$^\dagger$~\cite{sock2017multi}     & 77.6 & 68.5 & 60.8 \\
    \footnotesize \color{gray} 4 & Random                                    & 79.0 & 69.0 & 61.9 \\
    \footnotesize \color{gray} 5 & Max visibility                                 & 81.5 & 69.1 & 66.3 \\
    \footnotesize \color{gray} 6 & Farthest                                  & 83.5 & 74.9 & 68.0 \\
    \rowcolor{light_azure} \footnotesize \color{gray} 7 & PROVE (ours)            & \textbf{86.7} & \textbf{75.5} & \textbf{69.4} \\
    \bottomrule
\end{tabular}
}
\vspace{-3mm}
\end{table}

\noindent\textbf{Recovery from incorrect initial poses.}
\cref{tab:quant_recovery} reports the fraction of initially wrong poses that become and stay correct after four, two, or one additional observation(s) under a 100\,cm budget. 
ActivePose recovers fewer failures than random selection (35.3\% vs.\ 43.6\% on BOP layouts), as it uses a pose-guided strategy that trusts the current, often wrong, estimate.
On BOP layouts, \ourmethod outperforms the best competitor by 14.0, 15.5, and 9.5 points, and its views alone (row 6) beat every competitor.
In cluttered scenes, \ourmethod also recovers the most after four, two, and one observations (+2.6, +9.1, and +5.7 points); after four observations farthest comes closest (51.6 vs.\ 54.2\%), as its wide exploration remains competitive in dense clutter.
\ourmethod thus recovers inaccurate pose estimates with fewer observations, which matters most when movement is limited.

\subsection{Real-world validation}\label{sec:real_validation}

To validate our conclusions on real images, we restrict T-LESS to the 504 real BOP observations acquired with a PrimeSense sensor~\cite{hodan2017tless}, and replay the same 384 episodes (16 scenes; scene 12 yields no valid episode on real images), with identical starting views and targets, on synthetic, 3DGS, and real RGB-D images (\cref{tab:sim2real}).
AR decreases from synthetic to real images (from 86.7 to 69.4 for \ourmethod), mostly between synthetic and 3DGS renderings, showing that photorealistic reconstructions narrow the domain gap.
Crucially, viewpoint selection remains highly beneficial on real images, where \ourmethod improves over the static setting by 43.8 AR, the ranking of viewpoint selection strategies is identical across the three domains (Kendall $\tau=1.0$ for every pair), and \ourmethod remains the best in all of them.

\subsection{Qualitative results}

\begin{figure*}[t!]
    \centering
    \includegraphics[width=1.0\linewidth]{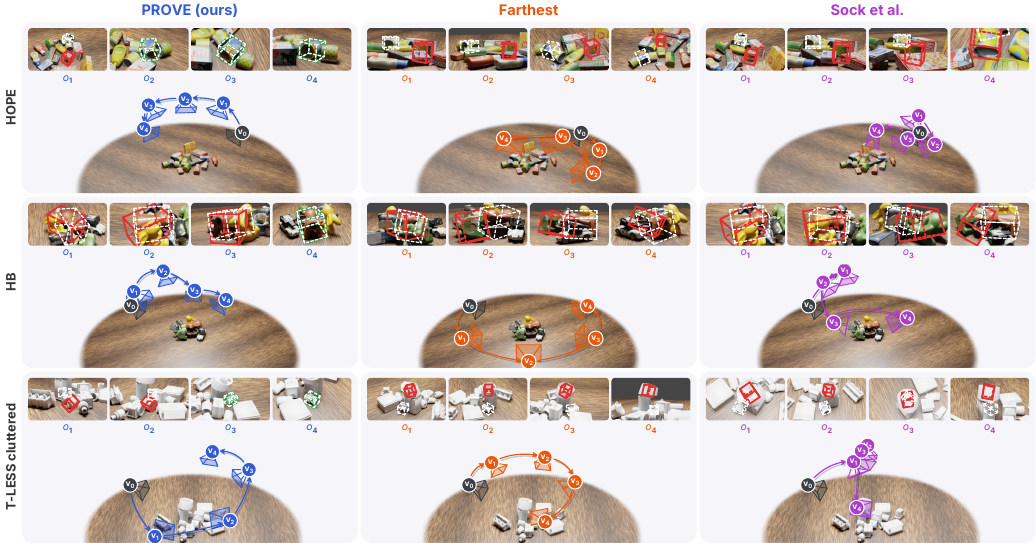}

    \caption{   
    Qualitative comparison of viewpoint selection strategies on \ourbenchmark.
    Each row shows a scene and each column a strategy, namely \ourmethod (blue), farthest view (orange), and Sock et al.~\cite{sock2017multi} (purple), all starting from the same view $\mathbf{v}_0$ (grey).
    For each scene, we show the selected viewpoints $\mathbf{v}_1$--$\mathbf{v}_4$ (bottom), and the corresponding observations $\mathbf{o}_1$--$\mathbf{o}_4$ (top), overlaid with the FoundationPose~\cite{wen2024foundationpose} estimates (green if correct, red if wrong; ground truth in dashed white).
    }
    \label{fig:qualitative}
    \vspace{-0.3cm}
\end{figure*}

\cref{fig:qualitative} compares \ourmethod with farthest and Sock et al.\ on three scenes where the initial estimate is wrong.
Farthest spreads viewpoints around the scene regardless of the current hypotheses, while Sock et al.\ remains close to the starting viewpoint with short back-and-forth moves.
Neither recovers an accurate pose.
\ourmethod instead moves along a coherent arc that progressively reveals the target, and its verification switches to the correct hypothesis as soon as the acquired views support it.

\subsection{Ablation study}
We ablate the two components of \ourmethod separately, reporting the average AR over the three budgets on all episodes.

\noindent\textbf{Multi-view hypothesis verification.}
\cref{tab:abl_poseverification} compares our verification with other ways to obtain the final pose from identical inputs: the views acquired by \ourmethod and the same per-view hypotheses of each estimator.
Besides the last estimate and the highest estimator score, Sock et al.~\cite{sock2017multi} cluster hypotheses in 3D and verify them against depth, CosyPose~\cite{labbe2020cosypose} returns the pose supported by most views, AlignPose~\cite{mikevstikova2026alignpose} refines candidates with multi-view DINOv2 features, and the FoundationPose scorer~\cite{wen2024foundationpose} ranks them with a trained network.
Our verification is the best training-free module with every estimator (+3.5 AR over AlignPose) and slightly outperforms the trained FoundationPose scorer (84.2 vs.\ 83.7) without any training.

\begin{table}[t!]
\setlength{\tabcolsep}{4pt}
\caption{
Final-answer module: AR averaged over budgets, with \ourmethod viewpoints and per-view hypotheses for all modules.
Input: information used beyond the hypotheses.
$^\dagger$: our re-implementation or adaptation.
\textbf{Bold}: best training-free.
}
\label{tab:abl_poseverification}

\resizebox{\columnwidth}{!}{%
\begin{tabular}{l c | ccccc | c}
    \toprule
    Final-answer & Input & ICP & SAM-6D & FreeZe & WAPR & FoundationPose & Avg \\
    \midrule
    \multicolumn{8}{l}{\color{gray}\emph{Training-free}} \\
    Last estimate                                      & --       & 65.5 & 73.9 & 73.2 & 76.7 & 77.0 & 73.3 \\
    Estimator score                                    & Scores   & 74.6 & 76.7 & 77.2 & 78.1 & 79.1 & 77.1 \\
    Sock et al.$^\dagger$~\cite{sock2017multi}         & D        & 74.3 & 77.5 & 77.5 & 79.0 & 79.9 & 77.6 \\
    CosyPose$^\dagger$~\cite{labbe2020cosypose}        & 6D poses & 72.1 & 75.9 & 77.0 & 78.5 & 78.8 & 76.5 \\
    AlignPose$^\dagger$~\cite{mikevstikova2026alignpose} & RGB    & 75.4 & 80.7 & 81.4 & 82.5 & 83.4 & 80.7 \\
    \rowcolor{light_azure}
    \ourmethod{} (ours)                                & RGB-D    & \textbf{82.1} & \textbf{83.3} & \textbf{84.5} & \textbf{85.3} & \textbf{85.9} & \textbf{84.2} \\
    \midrule
    \multicolumn{8}{l}{\color{gray}\emph{Training-based}} \\
    FP scorer$^\dagger$~\cite{wen2024foundationpose}   & RGB-D    & 81.6 & 82.9 & 83.8 & 84.8 & 85.5 & 83.7 \\
    \bottomrule
\end{tabular}%
}
\vspace{-0.3cm}
\end{table}

\begin{table}[t!]
\setlength{\tabcolsep}{3pt}
\caption{
Viewpoint selection ablations with FoundationPose: AR averaged over the budgets, grouped by initial visibility.
Worst drop: largest gap to the best row across columns (lower is more robust).
}
\label{tab:abl_viewselection}

\resizebox{\columnwidth}{!}{%
\begin{tabular}{l ccc | ccc | c | c}
\toprule
& \multicolumn{3}{c|}{BOP layouts}
& \multicolumn{3}{c|}{Cluttered}
& & Worst \\
Variant
& \colorbox{light_green}{90--70\%}
& \colorbox{light_yellow}{70--30\%}
& \colorbox{light_red}{30--10\%}
& \colorbox{light_green}{90--70\%}
& \colorbox{light_yellow}{70--30\%}
& \colorbox{light_red}{30--10\%}
& Avg & drop $\downarrow$ \\
\midrule

\multicolumn{9}{l}{\color{gray}\emph{Reliability coefficient}} \\

$\bar c_t=0$ (explore only)
& 90.3 & 87.1 & \textbf{84.5}
& 79.7 & 73.5 & 74.0
& 85.3 & 4.6 \\

$\bar c_t=1$ (confirm only)
& 89.8 & 86.6 & 82.2
& 82.0 & 75.8 & 61.1
& 84.3 & 13.7 \\

\midrule
\multicolumn{9}{l}{\color{gray}\emph{Score components}} \\

$\phi_i=1$
& 89.5 & 86.1 & 83.7
& 79.4 & 73.5 & 74.5
& 84.6 & 4.9 \\

$N_i=1$
& 89.6 & 86.1 & 82.7
& 80.7 & \textbf{77.6} & 72.8
& 84.7 & 3.6 \\

$w_i=1/|\mathcal{H}|$
& 89.4 & 86.6 & 82.9
& 83.8 & 75.0 & 73.6
& 84.9 & 2.6 \\

\midrule
\rowcolor{light_azure}
\ourmethod (ours)
& \textbf{90.5} & \textbf{87.5} & 83.7
& \textbf{84.3} & \textbf{77.6} & \textbf{74.8}
& \textbf{85.9} & \textbf{0.8} \\

\bottomrule
\end{tabular}
}
\vspace{-5mm}
\end{table}

\noindent\textbf{Viewpoint selection.}
\cref{tab:abl_viewselection} ablates the reliability coefficient and the terms of the confirmation score, using FoundationPose and our verification.
Fixing the trade-off is harmful at both extremes: pure confirmation ($\bar c_t=1$) collapses on occluded targets in cluttered scenes (61.1 vs.\ 74.8 AR), where the initial hypotheses are often wrong, while pure exploration ($\bar c_t=0$) loses accuracy when the target is visible (79.7 vs.\ 84.3 AR on cluttered scenes), where confirming a good hypothesis is more informative.
Among the score components, the predicted visibility $\phi_i$ matters most (up to 4.9 AR), followed by the novelty term $N_i$ (up to 3.6 AR), which prevents redundant observations; weighting hypotheses by their belief brings a smaller but consistent gain (up to 2.6 AR).
\ourmethod is the best variant (85.9 Avg AR), best in five of six settings and within 0.8 AR in the sixth.

\section{Conclusion}\label{sec:conclusion}

We identified the lack of public benchmarks and common evaluation protocols as an obstacle to progress in active 6D pose estimation.
To fill this gap, we presented \ourbenchmark, a benchmark that repurposes BOP~\cite{hodan2018bop} scenes for active camera control.
It provides 1,848 episodes across five datasets with identical camera-travel budgets, initial visibility levels, and evaluation metrics.
Comparing seven viewpoint selection strategies with five off-the-shelf pose estimators, we found that additional views matter more than the choice of estimator, that simple heuristics outperform our re-implementations of published methods~\cite{liu2025activepose, sock2017multi}, and that pose-guided strategies fail when they trust unreliable hypotheses.
To address this, we introduced \ourmethod, a training-free, estimator-agnostic method that verifies pose hypotheses across views and uses their reliability to balance confirmation and exploration. 
On \ourbenchmark, \ourmethod outperforms all competitors, with viewpoint-selection gains that grow under strict camera-travel budgets and low initial visibility, and it recovers from wrong initial estimates with fewer observations.

\noindent\textbf{Limitations.}
Most scenes are simulated without real sensor noise, clutter is the only augmentation, and the camera moves on a discrete set of viewpoints without kinematic constraints.
Future work will add bins, drawers, and shelves for more realistic environments, and validate \ourmethod on a real robot.

\clearpage
\section*{LLM Usage Statement}
Anthropic Claude Code (Opus~5.5) was used to assist with language editing, writing code, creating initial diagram prototypes, and formatting equations. 
No LLMs were used for research ideation. 
The authors take full responsibility for the manuscript, code, and experimental results.
{
    \small
    \bibliographystyle{ieeenat_fullname}
    \bibliography{main}

\begin{thebibliography}{44}
\providecommand{\natexlab}[1]{#1}
\providecommand{\url}[1]{\texttt{#1}}
\expandafter\ifx\csname urlstyle\endcsname\relax
  \providecommand{\doi}[1]{doi: #1}\else
  \providecommand{\doi}{doi: \begingroup \urlstyle{rm}\Url}\fi

\bibitem[Aldoma et~al.(2012)Aldoma, Tombari, Di~Stefano, and
  Vincze]{aldoma2012global}
Aitor Aldoma, Federico Tombari, Luigi Di~Stefano, and Markus Vincze.
\newblock {A global hypotheses verification method for 3D object recognition}.
\newblock In \emph{ECCV}, 2012.

\bibitem[Atanasov et~al.(2014)Atanasov, Sankaran, Le~Ny, Pappas, and
  Daniilidis]{atanasov2014nonmyopic}
Nikolay Atanasov, Bharath Sankaran, Jerome Le~Ny, George~J Pappas, and Kostas
  Daniilidis.
\newblock {Nonmyopic view planning for active object classification and pose
  estimation}.
\newblock \emph{TRO}, 30\penalty0 (5):\penalty0 1078--1090, 2014.

\bibitem[Ausserlechner et~al.(2026)Ausserlechner, Neuberger, Scherl, Schebek,
  Thalhammer, and Vincze]{ausserlechner2026brave}
Philipp Ausserlechner, Bernhard Neuberger, Alessandro Scherl, Michael Schebek,
  Stefan Thalhammer, and Markus Vincze.
\newblock {BRAVE-6D: Benchmark for Robotic Active Vision in 6DOF Pose
  Estimation}.
\newblock \emph{arXiv}, 2026.

\bibitem[Bai et~al.(2025)Bai, Chen, Liu, Wang, Ge, Song, Dang, Wang, Wang,
  Tang, et~al.]{bai2025qwen25vl}
Shuai Bai, Keqin Chen, Xuejing Liu, Jialin Wang, Wenbin Ge, Sibo Song, Kai
  Dang, Peng Wang, Shijie Wang, Jun Tang, et~al.
\newblock Qwen2.5-{VL} technical report.
\newblock \emph{arXiv}, 2025.

\bibitem[Besl and McKay(1992)]{besl1992icp}
Paul~J. Besl and Neil~D. McKay.
\newblock {A Method for Registration of 3-D Shapes}.
\newblock \emph{IEEE TPAMI}, 14\penalty0 (2):\penalty0 239--256, 1992.

\bibitem[Brachmann et~al.(2014)Brachmann, Krull, Michel, Gumhold, Shotton, and
  Rother]{brachmann2014learning}
Eric Brachmann, Alexander Krull, Frank Michel, Stefan Gumhold, Jamie Shotton,
  and Carsten Rother.
\newblock {Learning 6D object pose estimation using 3D object coordinates}.
\newblock In \emph{ECCV}, 2014.

\bibitem[Caraffa et~al.(2024)Caraffa, Boscaini, Hamza, and
  Poiesi]{caraffa2024freeze}
Andrea Caraffa, Davide Boscaini, Amir Hamza, and Fabio Poiesi.
\newblock {FreeZe: Training-free zero-shot 6D pose estimation with geometric
  and vision foundation models}.
\newblock In \emph{ECCV}, 2024.

\bibitem[Corsetti et~al.(2024)Corsetti, Boscaini, Oh, Cavallaro, and
  Poiesi]{corsetti2024oryon}
Jaime Corsetti, Davide Boscaini, Changjae Oh, Andrea Cavallaro, and Fabio
  Poiesi.
\newblock {Open-vocabulary object 6D pose estimation}.
\newblock In \emph{CVPR}, 2024.

\bibitem[Corsetti et~al.(2026)Corsetti, Boscaini, Giuliari, Oh, Cavallaro, and
  Poiesi]{corsetti2025horyon}
Jaime Corsetti, Davide Boscaini, Francesco Giuliari, Changjae Oh, Andrea
  Cavallaro, and Fabio Poiesi.
\newblock {High-resolution open-vocabulary object 6D pose estimation}.
\newblock \emph{IEEE TPAMI}, 2026.

\bibitem[Deng et~al.(2020)Deng, Xiang, Mousavian, Eppner, Bretl, and
  Fox]{deng2020self}
Xinke Deng, Yu Xiang, Arsalan Mousavian, Clemens Eppner, Timothy Bretl, and
  Dieter Fox.
\newblock {Self-supervised 6D object pose estimation for robot manipulation}.
\newblock In \emph{ICRA}, 2020.

\bibitem[Denninger et~al.(2019)Denninger, Sundermeyer, Winkelbauer, Zidan,
  Olefir, Elbadrawy, Lodhi, and Katam]{denninger2019blenderproc}
Maximilian Denninger, Martin Sundermeyer, Dominik Winkelbauer, Youssef Zidan,
  Dmitry Olefir, Mohamad Elbadrawy, Ahsan Lodhi, and Harinandan Katam.
\newblock {BlenderProc}.
\newblock \emph{arXiv}, 2019.

\bibitem[Doumanoglou et~al.(2016)Doumanoglou, Kouskouridas, Malassiotis, and
  Kim]{doumanoglou2016recovering}
Andreas Doumanoglou, Rigas Kouskouridas, Sotiris Malassiotis, and Tae-Kyun Kim.
\newblock {Recovering 6D object pose and predicting next-best-view in the
  crowd}.
\newblock In \emph{CVPR}, 2016.

\bibitem[Hamza et~al.(2025)Hamza, Caraffa, Boscaini, and
  Poiesi]{hamza2025distilling}
Amir Hamza, Andrea Caraffa, Davide Boscaini, and Fabio Poiesi.
\newblock Distilling 3d distinctive local descriptors for 6d pose estimation.
\newblock In \emph{IROS}, 2025.

\bibitem[Hodan et~al.(2017)Hodan, Haluza, Obdr{\v{z}}{\'a}lek, Matas, Lourakis,
  and Zabulis]{hodan2017tless}
Tom{\'a}{\v{s}} Hodan, Pavel Haluza, {\v{S}}tep{\'a}n Obdr{\v{z}}{\'a}lek, Jiri
  Matas, Manolis Lourakis, and Xenophon Zabulis.
\newblock {T-LESS: An RGB-D dataset for 6D pose estimation of texture-less
  objects}.
\newblock In \emph{WACV}, 2017.

\bibitem[Hodan et~al.(2018)Hodan, Michel, Brachmann, Kehl, Glent~Buch, Kraft,
  Drost, Vidal, Ihrke, Zabulis, et~al.]{hodan2018bop}
Tomas Hodan, Frank Michel, Eric Brachmann, Wadim Kehl, Anders Glent~Buch, Dirk
  Kraft, Bertram Drost, Joel Vidal, Stephan Ihrke, Xenophon Zabulis, et~al.
\newblock {BOP: Benchmark for 6D object pose estimation}.
\newblock In \emph{ECCV}, 2018.

\bibitem[Jin et~al.(2025)Jin, Funk, Prasad, Li, Franzius, Peters, and
  Chalvatzaki]{jin2025se3poseflow}
Yufeng Jin, Niklas Funk, Vignesh Prasad, Zechu Li, Mathias Franzius, Jan
  Peters, and Georgia Chalvatzaki.
\newblock {SE(3)-PoseFlow: Estimating 6D pose distributions for
  uncertainty-aware robotic manipulation}.
\newblock \emph{arXiv}, 2025.

\bibitem[Kaskman et~al.(2019)Kaskman, Zakharov, Shugurov, and
  Ilic]{kaskman2019hb}
Roman Kaskman, Sergey Zakharov, Ivan Shugurov, and Slobodan Ilic.
\newblock {HomebrewedDB: RGB-D dataset for 6D pose estimation of 3D objects}.
\newblock In \emph{ICCVW}, 2019.

\bibitem[Kerbl et~al.(2023)Kerbl, Kopanas, Leimk{\"u}hler, and
  Drettakis]{kerbl20233d}
Bernhard Kerbl, Georgios Kopanas, Thomas Leimk{\"u}hler, and George Drettakis.
\newblock {3D {G}aussian splatting for real-time radiance field rendering}.
\newblock \emph{ACM TOG}, 2023.

\bibitem[Kheradmand et~al.(2024)Kheradmand, Rebain, Sharma, Sun, Tseng, Isack,
  Kar, Tagliasacchi, and Yi]{kheradmand20243d}
Shakiba Kheradmand, Daniel Rebain, Gopal Sharma, Weiwei Sun, Yang-Che Tseng,
  Hossam Isack, Abhishek Kar, Andrea Tagliasacchi, and Kwang~Moo Yi.
\newblock {3D Gaussian Splatting as Markov Chain Monte Carlo}.
\newblock In \emph{NeurIPS}, 2024.

\bibitem[Kuang et~al.(2026)Kuang, Velikova, Saleh, Zaech, Paudel, and
  Busam]{kuang2026conceptpose}
Liming Kuang, Yordanka Velikova, Mahdi Saleh, Jan-Nico Zaech, Danda~Pani
  Paudel, and Benjamin Busam.
\newblock {ConceptPose: Training-free zero-shot object pose estimation using
  concept vectors}.
\newblock In \emph{CVPR}, 2026.

\bibitem[Labb{\'e} et~al.(2020)Labb{\'e}, Carpentier, Aubry, and
  Sivic]{labbe2020cosypose}
Yann Labb{\'e}, Justin Carpentier, Mathieu Aubry, and Josef Sivic.
\newblock {CosyPose: Consistent multi-view multi-object 6D pose estimation}.
\newblock In \emph{ECCV}, 2020.

\bibitem[Labb{\'e} et~al.(2022)Labb{\'e}, Manuelli, Mousavian, Tyree,
  Birchfield, Tremblay, Carpentier, Aubry, Fox, and Sivic]{labbe:hal-03910329}
Yann Labb{\'e}, Lucas Manuelli, Arsalan Mousavian, Stephen Tyree, Stan
  Birchfield, Jonathan Tremblay, Justin Carpentier, Mathieu Aubry, Dieter Fox,
  and Josef Sivic.
\newblock {MegaPose: 6D Pose Estimation of Novel Objects via Render \&
  Compare}.
\newblock In \emph{CoRL}, 2022.

\bibitem[Li et~al.(2018)Li, Bai, and Hager]{li2018unified}
Chi Li, Jin Bai, and Gregory~D Hager.
\newblock {A unified framework for multi-view multi-class object pose
  estimation}.
\newblock In \emph{ECCV}, 2018.

\bibitem[Li et~al.(2026)Li, Zhou, Chen, Ding, Liu, Han, Zhan, Wang, Zhang, and
  Sheng]{li2026activearena}
Yibo Li, Enshen Zhou, Rui Chen, Yanjun Ding, Mengzhen Liu, Yi Han, Jiabo Zhan,
  Lipeng Wang, Shanghang Zhang, and Lu Sheng.
\newblock {ActiveArena: Benchmarking and Understanding Active Perception in
  Robotic Manipulation}.
\newblock \emph{arXiv}, 2026.

\bibitem[Lin et~al.(2024)Lin, Liu, Lu, and Jia]{lin2024sam6d}
Jiehong Lin, Lihua Liu, Dekun Lu, and Kui Jia.
\newblock {SAM-6D: Segment anything model meets zero-shot 6D object pose
  estimation}.
\newblock In \emph{CVPR}, 2024.

\bibitem[Liu et~al.(2025)Liu, Li, Wang, Sun, Zhang, Chen, Qin, Ajoudani, and
  Wang]{liu2025activepose}
Sheng Liu, Zhe Li, Weiheng Wang, Han Sun, Heng Zhang, Hongpeng Chen, Yusen Qin,
  Arash Ajoudani, and Yizhao Wang.
\newblock {ActivePose: Active 6D object pose estimation and tracking for
  robotic manipulation}.
\newblock \emph{arXiv}, 2025.

\bibitem[Liu et~al.(2022)Liu, Wen, Peng, Lin, Long, Komura, and
  Wang]{liu2022gen6d}
Yuan Liu, Yilin Wen, Sida Peng, Cheng Lin, Xiaoxiao Long, Taku Komura, and
  Wenping Wang.
\newblock {Gen6D: Generalizable model-free 6-DoF object pose estimation from
  RGB images}.
\newblock In \emph{ECCV}, 2022.

\bibitem[Manhardt et~al.(2019)Manhardt, Arroyo, Rupprecht, Busam, Birdal,
  Navab, and Tombari]{manhardt2019explaining}
Fabian Manhardt, Diego~Martin Arroyo, Christian Rupprecht, Benjamin Busam,
  Tolga Birdal, Nassir Navab, and Federico Tombari.
\newblock {Explaining the ambiguity of object detection and 6D pose from visual
  data}.
\newblock In \emph{ICCV}, 2019.

\bibitem[Mike{\v{s}}t{\'\i}kov{\'a} et~al.(2026)Mike{\v{s}}t{\'\i}kov{\'a},
  Fourmy, C{\'\i}fka, Sivic, and Petrik]{mikevstikova2026alignpose}
Anna~{\v{S}}{\'a}rov{\'a} Mike{\v{s}}t{\'\i}kov{\'a}, M{\'e}d{\'e}ric Fourmy,
  Martin C{\'\i}fka, Josef Sivic, and Vladimir Petrik.
\newblock {AlignPose: Generalizable 6D pose estimation via multi-view
  feature-metric alignment}.
\newblock In \emph{CVPR}, 2026.

\bibitem[Nardon et~al.(2025)Nardon, Agirre, Tom{\'e}, Algarabel, Collell, Caro,
  Caraffa, Poiesi, Chippendale, and Boscaini]{nardon2025chip}
Mattia Nardon, Mikel~Mujika Agirre, Ander~Gonz{\'a}lez Tom{\'e}, Daniel~Sedano
  Algarabel, Josep~Rueda Collell, Ana~Paola Caro, Andrea Caraffa, Fabio Poiesi,
  Paul~Ian Chippendale, and Davide Boscaini.
\newblock {CHIP: A multi-sensor dataset for 6D pose estimation of chairs in
  industrial settings}.
\newblock In \emph{BMVC}, 2025.

\bibitem[Oquab et~al.(2023)Oquab, Darcet, Moutakanni, Vo, Szafraniec, Khalidov,
  Fernandez, Haziza, Massa, El-Nouby, et~al.]{oquab2023dinov2}
Maxime Oquab, Timoth{\'e}e Darcet, Th{\'e}o Moutakanni, Huy Vo, Marc
  Szafraniec, Vasil Khalidov, Pierre Fernandez, Daniel Haziza, Francisco Massa,
  Alaaeldin El-Nouby, et~al.
\newblock {DINOv2: Learning robust visual features without supervision}.
\newblock \emph{arXiv}, 2023.

\bibitem[Pan et~al.(2025)Pan, Zhang, Wu, Zhao, Gao, and Dong]{pan2025omnimanip}
Mingjie Pan, Jiyao Zhang, Tianshu Wu, Yinghao Zhao, Wenlong Gao, and Hao Dong.
\newblock {OmniManip: Towards general robotic manipulation via object-centric
  interaction primitives as spatial constraints}.
\newblock In \emph{CVPR}, 2025.

\bibitem[Pan et~al.(2024)Pan, Hu, Wei, Dengler, Zaenker, Dawood, and
  Bennewitz]{pan2024integrating}
Sicong Pan, Hao Hu, Hui Wei, Nils Dengler, Tobias Zaenker, Murad Dawood, and
  Maren Bennewitz.
\newblock {Integrating one-shot view planning with a single next-best view via
  long-tail multiview sampling}.
\newblock \emph{TRO}, 41:\penalty0 394--414, 2024.

\bibitem[Poiesi and Boscaini(2022)]{poiesi2022learning}
Fabio Poiesi and Davide Boscaini.
\newblock Learning general and distinctive 3d local deep descriptors for point
  cloud registration.
\newblock \emph{IEEE TPAMI}, 2022.

\bibitem[Sock et~al.(2017)Sock, Kasaei, Lopes, and Kim]{sock2017multi}
Juil Sock, S~Hamidreza Kasaei, Luis~Seabra Lopes, and Tae-Kyun Kim.
\newblock {Multi-view 6D object pose estimation and camera motion planning
  using RGBD images}.
\newblock In \emph{ICCVW}, 2017.

\bibitem[Sun et~al.(2022)Sun, Wang, Zhang, He, Zhao, Zhang, and
  Zhou]{sun2022onepose}
Jiaming Sun, Zihao Wang, Siyu Zhang, Xingyi He, Hongcheng Zhao, Guofeng Zhang,
  and Xiaowei Zhou.
\newblock {OnePose: One-shot object pose estimation without CAD models}.
\newblock In \emph{CVPR}, 2022.

\bibitem[Tyree et~al.(2022)Tyree, Tremblay, To, Cheng, Mosier, Smith, and
  Birchfield]{tyree20226}
Stephen Tyree, Jonathan Tremblay, Thang To, Jia Cheng, Terry Mosier, Jeffrey
  Smith, and Stan Birchfield.
\newblock {6-DoF pose estimation of household objects for robotic manipulation:
  An accessible dataset and benchmark}.
\newblock In \emph{IROS}, 2022.

\bibitem[Wada et~al.(2020)Wada, Sucar, James, Lenton, and
  Davison]{wada2020morefusion}
Kentaro Wada, Edgar Sucar, Stephen James, Daniel Lenton, and Andrew~J Davison.
\newblock {MoreFusion: Multi-object reasoning for 6D pose estimation from
  volumetric fusion}.
\newblock In \emph{CVPR}, 2020.

\bibitem[Wang et~al.(2026)Wang, Hu, Li, Zhou, and Luo]{wang2026wapr}
Yulin Wang, Mengting Hu, Hongli Li, Jianghao Zhou, and Chen Luo.
\newblock {WAPR: A Foundation Model for Wide-Angle Refinement in Unseen Object
  Pose Estimation}.
\newblock In \emph{ECCV}, 2026.

\bibitem[Wen et~al.(2024)Wen, Yang, Kautz, and
  Birchfield]{wen2024foundationpose}
Bowen Wen, Wei Yang, Jan Kautz, and Stan Birchfield.
\newblock {FoundationPose: Unified 6D pose estimation and tracking of novel
  objects}.
\newblock In \emph{CVPR}, 2024.

\bibitem[Xiang et~al.(2017)Xiang, Schmidt, Narayanan, and
  Fox]{xiang2017posecnn}
Yu Xiang, Tanner Schmidt, Venkatraman Narayanan, and Dieter Fox.
\newblock {PoseCNN: A convolutional neural network for 6D object pose
  estimation in cluttered scenes}.
\newblock \emph{arXiv}, 2017.

\bibitem[Yang et~al.(2021)Yang, Gao, Li, and Waslander]{yang2021robi}
Jun Yang, Yizhou Gao, Dong Li, and Steven~L Waslander.
\newblock {ROBI: A multi-view dataset for reflective objects in robotic
  bin-picking}.
\newblock In \emph{IROS}, 2021.

\bibitem[Yang et~al.(2025)Yang, Xue, Ghavidel, and Waslander]{yang2025active}
Jun Yang, Wenjie Xue, Sahar Ghavidel, and Steven~L Waslander.
\newblock {Active 6D pose estimation for textureless objects using multi-view
  RGB frames}.
\newblock \emph{IJRR}, 2025.

\bibitem[Ye et~al.(2025)Ye, Li, Kerr, Turkulainen, Yi, Pan, Seiskari, Ye, Hu,
  Tancik, et~al.]{ye2025gsplat}
Vickie Ye, Ruilong Li, Justin Kerr, Matias Turkulainen, Brent Yi, Zhuoyang Pan,
  Otto Seiskari, Jianbo Ye, Jeffrey Hu, Matthew Tancik, et~al.
\newblock {gsplat: An open-source library for Gaussian splatting}.
\newblock \emph{JMLR}, 2025.

\end{thebibliography}
}

\clearpage
\setcounter{page}{11}
\maketitlesupplementary
\appendix

In this supplementary material, we first present the implementation details of \ourmethod and of the compared methods (\cref{sec:supp_impl}), and provide a further analysis of \ourbenchmark (\cref{sec:supp_bench}).
We then report additional quantitative results, including the contribution of viewpoint selection alone, the oracle-mask setting, the real-world validation, and the robustness to simulated sensor noise (\cref{sec:supp_quant}).
Finally, we show qualitative successes and failures (\cref{sec:supp_qual}), present extended ablations on the sensitivity to the parameters of \ourmethod (\cref{sec:supp_abl}), and compare the runtime of all active methods on the same hardware (\cref{sec:supp_runtime}).

\section{Implementation details}\label{sec:supp_impl}
This section describes the implementation details of \ourmethod that are not reported in \cref{sec:method}, and how we implemented or adapted the compared methods to \ourbenchmark.

\subsection{\ourmethod}\label{sec:supp_prove_params}
\cref{tab:supp_prove_params} lists the parameters of \ourmethod, which are kept fixed for all datasets, estimators, and budgets.

\noindent\textbf{Verification.}
For each hypothesis and acquired observation, we render the object model at the hypothesised pose and encode both the rendering and the observed image with frozen DINOv2~\cite{oquab2023dinov2}. The similarity $s_i(k)$ is the mean cosine similarity between the two feature maps over the patches covered by the rendered object, and a hypothesis enters $\mathcal{I}_k$ only if it covers at least four patches of $\mathbf{o}_k$.
Two hypotheses are considered duplicates when their positions are closer than 30\% of the object diameter. We then keep only the one with the higher estimator score, so that repeated estimates of the same pose do not split the support of an observation in \cref{eq:belief}.
We set the temperature in \cref{eq:belief} to $\tau=0.05$: with such a low value, each observation gives most of its support to its best-matching hypothesis, even when the similarities differ only slightly.
The confidence $c_i$ in \cref{eq:confidence} normalises the mean similarity with $\mu_s=0.49$ and $\sigma_s=0.063$.
We obtain these values by a logistic fit to the correctness of the hypotheses (MSSD below 10\% of the diameter) on 264 episodes from 11 additional scenes, generated as in \cref{sec:dataset_construction} but with different objects and seeds, and therefore disjoint from \ourbenchmark.
The same values are used for all datasets and estimators, and the results are robust to their choice (\cref{sec:supp_abl}).

\noindent\textbf{Confirmation and exploration.}
The candidates $\mathcal{V}_t$ are the \emph{reachable} viewpoints, \ie the unvisited viewpoints within a distance equal to the remaining budget divided by the number of remaining moves.
$N_i$ saturates at $\theta=30^\circ$, so that a candidate farther than $30^\circ$ from every visited viewpoint, as seen from the hypothesised object, is considered fully novel.
For exploration, the workspace is a cylinder of radius 30\,cm centred on the scene, from 0.5 to 25\,cm above the table, from which we sample 3,000 points once, with a fixed seed.
A point is unobserved if, in every acquired view, it lies outside the field of view or behind the measured depth.
When several viewpoint candidates obtain the same score in \cref{eq:viewpoint_selection}, we select the one closest to the current viewpoint, to minimise camera travel.

\begin{table}[t]
\setlength{\tabcolsep}{6pt}
\caption{
Parameters of \ourmethod.
All values are fixed for every dataset, estimator, and budget.
}
\label{tab:supp_prove_params}

\resizebox{\columnwidth}{!}{%
\begin{tabular}{l l l}
    \toprule
    Component & Parameter & Value \\
    \toprule
    \multirow{4}{*}{Verification}
    & Features & frozen DINOv2 patches \\
    & Min.\ visible patches per view & 4 \\
    & Softmax temperature $\tau$ & 0.05 \\
    & Confidence $(\mu_s, \sigma_s)$ & $(0.49,\ 0.063)$ \\
    \midrule
    \multirow{2}{*}{Confirmation}
    & Novelty saturation angle $\theta$ & $30^\circ$ \\
    & Equal scores & closest candidate \\
    \midrule
    \multirow{3}{*}{Exploration}
    & Workspace & cylinder, radius 30\,cm \\
    & Workspace height & 0.5--25\,cm above the table \\
    & Workspace samples & 3,000 (fixed seed) \\
    \bottomrule
\end{tabular}
}
\end{table}

\subsection{Compared methods}\label{sec:supp_competitors}

\ourbenchmark evaluates active 6D pose estimation methods under the same protocol.
We compare \ourmethod with existing viewpoint-selection strategies (ActivePose~\cite{liu2025activepose} and Sock et al.~\cite{sock2017multi}) and with heuristic baselines (Random, Max visibility, and Farthest), each combined with five pose estimators (FoundationPose~\cite{wen2024foundationpose}, SAM-6D~\cite{lin2024sam6d}, WAPR~\cite{wang2026wapr}, ICP~\cite{besl1992icp}, and FreeZe~\cite{caraffa2024freeze}).
We also compare our multi-view verification strategy with existing multi-view methods that select the pose to return from the estimates of the acquired observations (CosyPose~\cite{labbe2020cosypose} and AlignPose~\cite{mikevstikova2026alignpose}).
Since some of these methods have no public implementation or were designed for a different setting, we describe below how we implemented or adapted each of them, staying as close as possible to the original papers.
We set the parameters that are not specified in the original papers once, according to the physical scale of our scenes and sensor, and keep them fixed for all experiments.

\noindent\textbf{Viewpoint-selection strategies.}
All strategies choose among the same reachable viewpoints as \ourmethod (\cref{sec:supp_prove_params}).
Random and Farthest do not depend on the object pose, whereas ActivePose, Sock et al.\ and Max visibility rely on the \emph{current hypotheses}, \ie the poses that the estimator has produced from the observations acquired up to that step.
\begin{itemize}
\item \emph{ActivePose} moves to the viewpoint from which the current pose estimate is expected to be least ambiguous.
Offline, for each object we render the model alone from 96 directions and store two values per direction.
The first is the entropy of the softmax-normalised scores that FoundationPose returns on the rendering, which is low when the scores clearly favour one hypothesis. We use FoundationPose because it is the estimator on which the original method is built.
The second is the probability that the rendered view is ambiguous, given by Qwen2.5-VL-32B-Instruct~\cite{bai2025qwen25vl}. We use this open model, run locally, in place of GPT-4o used in the original method, so that the results are reproducible.
Both values depend only on the object model and are used with every estimator. Since they are computed once offline and stored, ActivePose is deterministic.
Online, each candidate viewpoint is mapped to the viewpoint from which it would observe the object if the current estimate were correct, and scored as 0.6 times the entropy plus 0.4 times the ambiguity probability of that viewpoint. 
Among the 12 closest reachable candidate viewpoints, the one with the lowest score is selected.
The weights 0.6 and 0.4, and the restriction to the 12 closest candidates are those of the original method.
The current estimate, which is also the returned pose, is the estimate from the most recent acquired observation.
As in the original method, which was evaluated on isolated objects, these views do not include the rest of the scene, so occlusions by other objects are not taken into account.

\item \emph{Sock et al.} moves to the viewpoint that is expected to show the most shape information.
For each candidate viewpoint, we predict the depth image the camera would see, using the observed scene together with the object models at the current hypotheses.
We split this image into regions separated by depth jumps above 2\,cm or normal changes above $30^\circ$, and score the candidate by the entropy of the region areas.
The entropy is high when the image contains many regions and none of them dominates, \ie when the view shows many distinct surfaces.
Longer moves are penalised by a Gaussian weight ($\sigma=50$\,cm), and the next viewpoint is drawn at random with probability proportional to the score. We report the mean over three random seeds.
To return a pose, Sock et al.\ run the estimator on up to five ISM detections with the highest scores in each acquired view, and accumulate the resulting hypotheses over all acquired views.
Hypotheses whose positions lie within half the object diameter are grouped, and the highest-scoring hypothesis of each group is checked against the acquired depth maps: it is accepted if at least as many of its model points lie on the observed surfaces (within 1\,cm) as lie in space observed to be empty.
The highest-scoring accepted hypothesis is returned.

\item \emph{Random} selects a reachable viewpoint uniformly at random; we report the mean over three seeds.

\item \emph{Max visibility} selects the reachable viewpoint from which the largest fraction of the object at the current estimate, defined as for ActivePose, is predicted to be visible, using the same visibility prediction as \ourmethod.

\item \emph{Farthest} selects the reachable viewpoint whose angular distance to the closest visited viewpoint, as seen from the scene centre, is largest.
\end{itemize}

\noindent\textbf{Pose estimators.}
We adapted \emph{ICP} to our task of pose estimation for active perception.
The depth inside the best ISM detection of each acquired observation is used to create a point cloud that is expressed in the frame of the initial camera, and the points of detections that lie within half a diameter of each other are merged into a single cloud.
Since ICP needs an initial pose, the model is aligned to the merged cloud from 300 initial rotations. The 30 best alignments are then refined further.
Each alignment is scored by its agreement with all acquired views: it is rewarded when the visible model surface lies on the observed depth and covers the detected points, and penalised when it lies in space observed to be empty.
The best alignments are finally re-ranked by also checking their agreement with the image edges and colours, and the best one is returned.
To re-implement \emph{FreeZe}, we follow the original pipeline on the accumulated point cloud, but use a distilled version of GeDi as geometric descriptor for speed~\cite{poiesi2022learning,hamza2025distilling}.

The returned pose is the registration with the most RANSAC inliers.

\noindent\textbf{Multi-view answer modules.}
\cref{tab:abl_poseverification} also compares our verification with two multi-view methods that only select the returned pose, applied to the same acquired observations:
\begin{itemize}
\item \emph{CosyPose}: the best estimate of each view is scored by the number of estimates from the other viewpoints that agree with it (MSSD below 10\% of the diameter, accounting for symmetries), and the most supported one is returned.
Unlike the original, we do not estimate the cameras or run the joint bundle adjustment of cameras and objects, since the camera poses are known in our setting.
\item \emph{AlignPose}: we use the official code with its T-LESS configuration for all datasets (its released YCB-V configuration uses identical parameters).
The best estimate of each view is expressed in the initial camera frame, duplicates are removed by 3D non-maximum suppression, the remaining candidates are refined by multi-view feature-metric alignment with the known cameras, and the candidate with the highest AlignPose score is returned.
We only replace the input poses with those of our estimators and add the object models of the datasets not covered by the original code.
\end{itemize}
\section{Extended benchmark analysis}\label{sec:supp_bench}
This section compares the viewpoints of \ourbenchmark with those of the original BOP datasets, details how scenes were selected, and evaluates the quality of the T-LESS 3DGS reconstructions.

\begin{figure*}
    \includegraphics[width=1.0\linewidth]{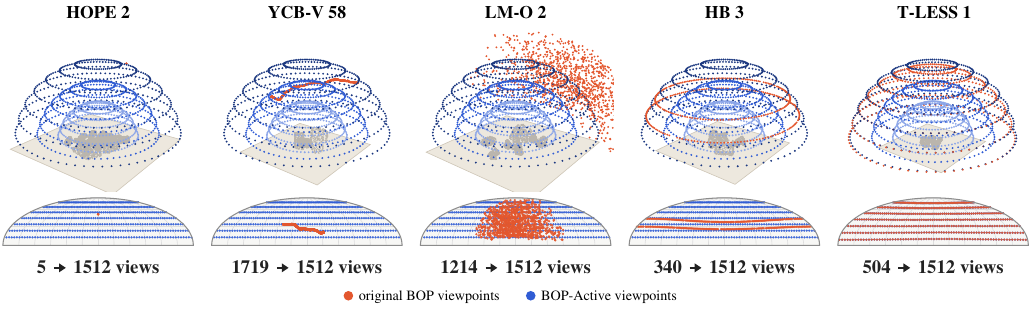}

    \vspace{-4mm}
    \caption{Original BOP (orange) vs. \ourbenchmark (blue) viewpoints: one representative scene per dataset (HOPE 2, YCB-V 58, LM-O 2, HB 3, T-LESS 1). Top: Camera viewpoints around the recreated scene, expressed in the table coordinate frame.
    Orange dots indicate the camera viewpoints of all annotated BOP images, blue dots represent the 1,512 \ourbenchmark viewpoints, distributed across three domes at radii of 40, 60, and 80\,cm (7 elevation rings $\times$ 72 azimuths per dome).
    Bottom: Half-Mollweide projection of the corresponding viewpoints with respect to the dome centre.
    }
    \label{fig:mollweide}
\end{figure*}

\noindent\textbf{Viewpoint coverage.}
\cref{fig:mollweide} compares, for one scene per dataset, the original BOP viewpoints (orange) with the viewpoints of \ourbenchmark (blue), both in 3D around the recreated scene (top) and as half-Mollweide projections of the viewing directions (bottom).
The original BOP viewpoints cover only a small part of the hemisphere: they follow the short trajectory of a video (YCB-V), form a dense cluster on one side of the scene (LM-O), or reduce to a single pose (the five HOPE images differ only in lighting).
Even where they surround the scene, they lie at a single distance and on a few elevation rings (HB and T-LESS). For T-LESS, the 504 BOP viewpoints coincide with the outer dome of \ourbenchmark.
With the original images, an active method could only move to the few viewpoints that were recorded, which in most scenes leaves large parts of the hemisphere, such as the opposite side of the scene or closer distances, unreachable.
\ourbenchmark instead covers the entire upper hemisphere at three distances in every scene, so that any viewpoint-selection strategy can be evaluated, in every direction it chooses to move.
The number of annotated BOP images per scene is 5 for HOPE, 340 for HB, 504 for T-LESS, 1,214 for the single LM-O scene, and between 836 and 2,401 for YCB-V, against 1,512 viewpoints in every scene of \ourbenchmark.
For HB we show the 340 validation images per scene with public annotations. BOP also releases 1000 test images per scene whose poses are not public.

\subsection{Scene selection}
\label{sec:supp_scene_selection}

\begin{figure*}
    \centering
    \includegraphics[width=1.0\linewidth]{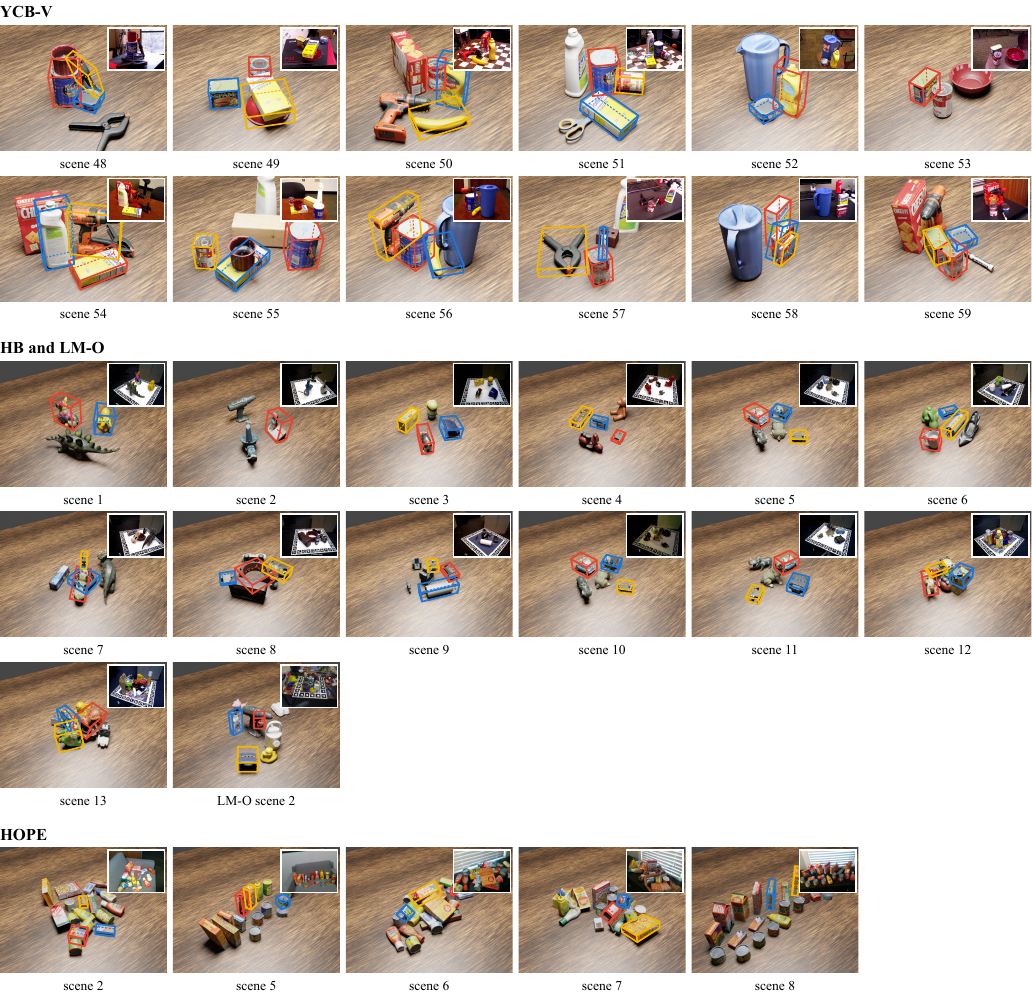}

    \caption{Scenes of \ourbenchmark. Synthetic recreations of the YCB-V, LM-O, HB and HOPE scenes, with the original BOP image in the inset. 3D bounding boxes mark the episode targets, one colour per target. Hidden edges are dashed. Numbers are the original BOP scene IDs; excluded scenes are discussed in \cref{sec:supp_scene_selection}.}
    \label{fig:gallery1}
\end{figure*}

\begin{figure*}
    \centering
    \includegraphics[width=1.0\linewidth]{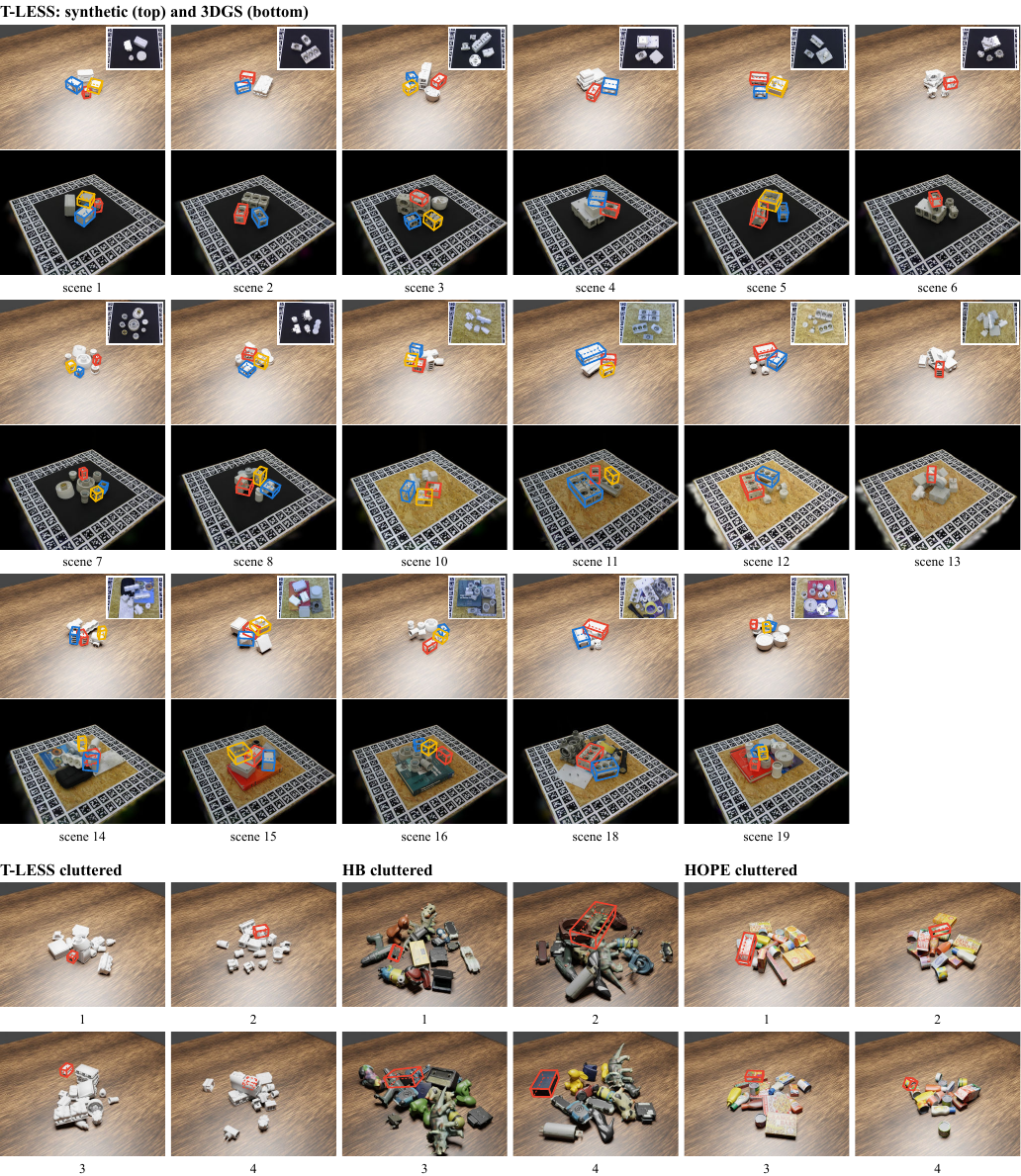}
    \caption{Scenes of \ourbenchmark (continued). T-LESS scenes as synthetic recreations (top, with the original BOP image in the inset) and 3DGS reconstructions (bottom), and the cluttered scenes that we lay out from BOP objects. 3D bounding boxes as in \cref{fig:gallery1}.}
    \label{fig:gallery2}
\end{figure*}

\ourbenchmark builds on the scenes of five BOP datasets.
We use the test split when its 6D pose annotations are public (T-LESS \texttt{test\_primesense}, YCB-V and LM-O \texttt{test}), and the validation split otherwise (HB \texttt{val\_primesense}, HOPE \texttt{val}), since the test annotations of HB and HOPE are withheld for the online BOP evaluation.
We do not use the training splits, which are meant for training pose estimators and may therefore have been seen by the estimators we evaluate.
Every scene is recreated synthetically and, for T-LESS, also reconstructed with 3DGS. \cref{fig:gallery1,fig:gallery2} show every scene of the benchmark next to the corresponding original BOP image.
A BOP scene enters the benchmark only if (i) its objects rest on a single supporting plane and (ii) it allows unambiguous and balanced episodes. Both conditions are required by the protocol and checked before any method is run. \cref{tab:supp_scene_selection} lists the scenes that are used and those that are excluded.

\noindent\textbf{Single supporting plane.}
Each scene is rebuilt from its BOP annotations, and the dome of reachable viewpoints is defined above the plane on which the objects rest.
This requires all objects to rest on that plane or on other modelled objects.
We flag an object as \emph{suspended} when its lowest point lies more than 1\,cm above the plane and it is more than 1\,cm away from every other modelled object.
In five HOPE scenes many objects are suspended, and the original images explain why: the objects lie in a bag on an armchair (scene 1), on a backrest and a seat (3), inside a cardboard box (4, 10), or on a shelf and in a drawer at different heights (9).
Recreating these scenes would require supporting surfaces that are not part of the annotations, so the synthetic objects would either float or need hand-made geometry that no longer matches the real layout.
We therefore keep only the HOPE scenes in which the objects rest on a single surface (2, 5, 6, 7, 8).

\noindent\textbf{Unambiguous, balanced episodes.}
An episode asks for the pose of one target, identified only by its CAD model.
If the scene contains several identical instances of that object, the target is not uniquely defined, and neither the method nor the evaluation can tell which instance is meant. Targets are therefore restricted to objects with a single instance in the scene. Other objects may appear several times and act as distractors.
A scene with no single-instance object cannot provide any episode.
In addition, every scene contributes the same number of episodes (24), equally split across the three levels of initial visibility, the hardest of which starts from a view where only 10--30\% of the target is visible.
This keeps scenes and difficulty levels equally weighted in every average.
T-LESS scenes 9 and 20 contain no single-instance object.
In T-LESS scene 17, no single-instance object has enough starting views at the most occluded levels.
These scenes are excluded. The exclusions do not favour any method: they are decided from the scene geometry and the annotations alone, before any method is run, and the same scenes are used for every viewpoint-selection strategy and every pose estimator.
The retained set still covers all five BOP datasets and both texture-less (T-LESS) and textured (LM-O, YCB-V, HB, HOPE) objects.

\noindent\textbf{Cluttered scenes.}
We add 12 cluttered scenes, four each for T-LESS, HB and HOPE, generated with the BlenderProc physics simulation from the BOP objects (\cref{sec:dataset_construction}).
They satisfy both conditions by construction: the objects are dropped onto the table, and each scene has a single designated target.

\begin{table}[t]
\centering
\footnotesize
\setlength{\tabcolsep}{3.5pt}
\caption{BOP scenes with public ground truth and scenes used in BOP-Active (T-LESS and HB: \texttt{primesense} split). Exclusion reasons: (i) objects do not rest on a single supporting plane; (ii) no single-instance target, or not enough starting views at every visibility level. Scene numbers are the original BOP scene IDs. With 24 episodes per scene, the 77 scenes give 1,848 episodes (1,440 synthetic, 408 3DGS).}
\label{tab:supp_scene_selection}
\begin{tabular*}{\columnwidth}{@{}l@{\extracolsep{\fill}}lccl@{}}
\toprule
Dataset & Split & Scenes & Used & Excluded \\
\midrule
T-LESS (3DGS)   & test & 20 & 17 & 9, 17, 20 (ii) \\
T-LESS          & test & 20 & 17 & 9, 17, 20 (ii) \\
YCB-V           & test & 12 & 12 & -- \\
LM-O            & test &  1 &  1 & -- \\
HB              & val  & 13 & 13 & -- \\
HOPE            & val  & 10 &  5 & 1, 3, 4, 9, 10 (i) \\
\midrule
T-LESS cluttered & ours &  4 &  4 & -- \\
HB cluttered     & ours &  4 &  4 & -- \\
HOPE cluttered   & ours &  4 &  4 & -- \\
\midrule
Total            &      & 88 & 77 & \\
\bottomrule
\end{tabular*}

\end{table}

\subsection{Quality of the T-LESS 3DGS reconstructions}
\label{sec:supp_gs}

Besides the synthetic recreation, the 17 T-LESS scenes of \ourbenchmark are reconstructed with 3D Gaussian Splatting from the high-resolution Canon images of T-LESS, with the Primesense depth as additional supervision, and rendered at the same 1,512 viewpoints.
To measure the quality of the reconstructions on viewpoints not used for training, we train, for each scene, a second model with the same settings on seven out of every eight Canon images, and compare its renderings with the held-out real images.
The reconstructions used in the benchmark are then trained on all images at full resolution.
\cref{tab:supp_gs_quality} reports PSNR and SSIM per scene: on average 32.0\,dB and 0.948, with little variation across scenes (30.4 to 32.9\,dB). The held-out viewpoints lie on the capture hemisphere, \ie on the outer dome; no real image exists for the inner domes, so the rendering quality there cannot be measured in the same way.

\begin{table*}[t]
\centering
\footnotesize
\setlength{\tabcolsep}{2pt}
\caption{
PSNR and SSIM of each T-LESS scene on held-out Canon views (one view in eight, $1280{\times}960$, median over the held-out views). Scene numbers on the columns are the original BOP scene IDs.
}
\label{tab:supp_gs_quality}
\begin{tabular*}{\textwidth}{@{}l@{\extracolsep{\fill}}ccccccccccccccccc@{\hspace{10pt}}c@{}}
\toprule
 & 1 & 2 & 3 & 4 & 5 & 6 & 7 & 8 & 10 & 11 & 12 & 13 & 14 & 15 & 16 & 18 & 19 & Avg \\
\midrule
PSNR (dB) & 32.9 & 32.8 & 32.6 & 31.7 & 32.4 & 32.6 & 31.1 & 32.8 & 31.7 & 32.2 & 30.4 & 31.4 & 32.5 & 32.5 & 31.3 & 31.2 & 31.3 & 32.0 \\
SSIM & 0.959 & 0.959 & 0.957 & 0.958 & 0.958 & 0.958 & 0.957 & 0.962 & 0.950 & 0.940 & 0.930 & 0.929 & 0.937 & 0.945 & 0.928 & 0.943 & 0.948 & 0.948 \\
\bottomrule
\end{tabular*}
\end{table*}
\section{Additional quantitative results}\label{sec:supp_quant}

This section complements the main results.
\cref{sec:supp_datasets} breaks down \cref{tab:quant} by dataset, and \cref{sec:supp_ourverif} isolates the contribution of viewpoint selection by sharing our verification across all strategies.
\cref{sec:supp_free} removes the camera-travel budget to measure how quickly each strategy recovers from a wrong initial estimate, \cref{sec:supp_gtmask} replaces ISM detections with ground-truth masks, and \cref{sec:supp_novsd} recomputes AR without VSD.
Finally, \cref{sec:supp_real} details the real-world validation and \cref{sec:supp_noise} evaluates robustness to depth noise.
Unless stated otherwise, all experiments use the same episodes as \cref{tab:quant} (synthetic and 3DGS scenes), and every method returns its own final answer.
As in \cref{tab:quant}, ActivePose returns its last estimate, Sock et al.\ and \ourmethod use their own verification, and the heuristics and \ourmethod (w/o verif.) return the highest-scoring estimate.

\subsection{Results by dataset}
\label{sec:supp_datasets}

T-LESS accounts for 17 of the 60 synthetic scenes (and all 17 3DGS scenes), while LM-O contributes a single scene.
To assess whether our conclusions depend on a particular dataset, \cref{tab:supp_datasets} breaks down the average AR of \cref{tab:quant} by dataset, reporting the mean and standard deviation across scenes.
\ourmethod is the best strategy on every dataset, across BOP layouts and cluttered scenes, including both synthetic and 3DGS T-LESS.
Its margin over the best competitor is largest on HOPE ($+18.6$), T-LESS  ($+13.5$), and T-LESS 3DGS ($+12.9$), and smallest on HB ($+1.0$) and YCB-V ($+3.2$), where competing strategies also perform well.
No single competitor consistently ranks second: Max visibility is the strongest competitor in four datasets, and Farthest in the other two and in the cluttered scenes. Thus, competitor rankings vary across datasets and representations, whereas \ourmethod consistently ranks first.
The standard deviations reflect differences in difficulty between scenes.

\begin{table*}[t]
\centering
\caption{AR of each viewpoint selection strategy on each dataset, averaged over the five pose estimators and the three camera-travel budgets of \cref{tab:quant}. Mean $\pm$ standard deviation over the scenes of each dataset (number of scenes in brackets); LM-O has a single scene. \emph{All} corresponds to the average of \cref{tab:quant}. \textbf{Bold}: best per column; \underline{underlined}: second best.}
\label{tab:supp_datasets}
\resizebox{\textwidth}{!}{%
\begin{tabular}{r l | cccccc | cc | c}
    \toprule
    \multirow{2}{*}{\footnotesize \color{gray} \#} & \multirow{2}{*}{Viewpoint selection} & T-LESS & T-LESS (3DGS) & YCB-V & LM-O & HB & HOPE & BOP layouts & Cluttered & All \\
    & & (17) & (17) & (12) & (1) & (13) & (5) & (65) & (12) & (77) \\
    \midrule
    \footnotesize \color{gray} 1 & None (static) & 25.0{\scriptsize$\pm$12.5} & 26.9{\scriptsize$\pm$13.0} & 69.3{\scriptsize$\pm$14.8} & 64.5 & 55.1{\scriptsize$\pm$18.8} & 17.7{\scriptsize$\pm$11.6} & 39.7{\scriptsize$\pm$23.5} & 20.6{\scriptsize$\pm$19.1} & 36.8{\scriptsize$\pm$23.8} \\
    \footnotesize \color{gray} 2 & ActivePose$^\dagger$~\cite{liu2025activepose} & 51.8{\scriptsize$\pm$16.2} & 47.2{\scriptsize$\pm$18.1} & 78.9{\scriptsize$\pm$16.6} & 76.2 & 83.6{\scriptsize$\pm$14.9} & 30.4{\scriptsize$\pm$12.0} & 60.7{\scriptsize$\pm$23.6} & 41.1{\scriptsize$\pm$23.0} & 57.6{\scriptsize$\pm$24.5} \\
    \footnotesize \color{gray} 3 & Sock et al.$^\dagger$~\cite{sock2017multi} & 67.2{\scriptsize$\pm$21.0} & 58.2{\scriptsize$\pm$19.6} & 86.7{\scriptsize$\pm$15.0} & 88.9 & 92.7{\scriptsize$\pm$12.5} & 45.0{\scriptsize$\pm$10.7} & 72.2{\scriptsize$\pm$23.0} & 58.1{\scriptsize$\pm$25.0} & 70.0{\scriptsize$\pm$23.7} \\
    \footnotesize \color{gray} 4 & Random & 67.0{\scriptsize$\pm$20.0} & 56.8{\scriptsize$\pm$20.2} & 86.9{\scriptsize$\pm$14.0} & 89.1 & 93.1{\scriptsize$\pm$13.2} & 47.3{\scriptsize$\pm$12.3} & 72.0{\scriptsize$\pm$23.0} & 57.7{\scriptsize$\pm$24.6} & 69.8{\scriptsize$\pm$23.7} \\
    \footnotesize \color{gray} 5 & Max visibility & 72.5{\scriptsize$\pm$23.9} & 62.9{\scriptsize$\pm$20.5} & 91.4{\scriptsize$\pm$12.7} & 93.0 & \underline{93.7}{\scriptsize$\pm$12.1} & 48.0{\scriptsize$\pm$16.5} & 76.2{\scriptsize$\pm$23.3} & 58.6{\scriptsize$\pm$27.3} & 73.4{\scriptsize$\pm$24.6} \\
    \footnotesize \color{gray} 6 & Farthest & 71.7{\scriptsize$\pm$22.7} & 63.1{\scriptsize$\pm$20.0} & 90.2{\scriptsize$\pm$12.1} & 94.3 & 93.3{\scriptsize$\pm$11.6} & 47.2{\scriptsize$\pm$15.8} & 75.6{\scriptsize$\pm$22.7} & 67.0{\scriptsize$\pm$28.7} & 74.3{\scriptsize$\pm$23.7} \\
    \rowcolor{light_azure} \footnotesize \color{gray} 7 & \ourmethod{} (w/o verif.) & \underline{77.3}{\scriptsize$\pm$22.6} & \underline{67.0}{\scriptsize$\pm$20.1} & \underline{91.9}{\scriptsize$\pm$12.7} & \underline{97.0} & 93.5{\scriptsize$\pm$12.5} & \underline{52.9}{\scriptsize$\pm$16.0} & \underline{79.0}{\scriptsize$\pm$21.8} & \underline{67.2}{\scriptsize$\pm$25.4} & \underline{77.1}{\scriptsize$\pm$22.6} \\
    \rowcolor{light_azure} \footnotesize \color{gray} 8 & \ourmethod{} (ours) & \textbf{86.0}{\scriptsize$\pm$15.9} & \textbf{76.0}{\scriptsize$\pm$19.2} & \textbf{94.6}{\scriptsize$\pm$10.2} & \textbf{99.7} & \textbf{94.7}{\scriptsize$\pm$11.4} & \textbf{66.6}{\scriptsize$\pm$22.6} & \textbf{85.4}{\scriptsize$\pm$17.8} & \textbf{77.7}{\scriptsize$\pm$19.4} & \textbf{84.2}{\scriptsize$\pm$18.2} \\
    \rowcolor{light_azure} \footnotesize \color{gray} 9 & $\Delta$ best competitor & \textcolor{mygreen}{$+$13.5} & \textcolor{mygreen}{$+$12.9} & \textcolor{mygreen}{$+$3.2} & \textcolor{mygreen}{$+$5.4} & \textcolor{mygreen}{$+$1.0} & \textcolor{mygreen}{$+$18.6} & \textcolor{mygreen}{$+$9.2} & \textcolor{mygreen}{$+$10.7} & \textcolor{mygreen}{$+$9.9} \\
    \bottomrule
\end{tabular}
}
\end{table*}

\subsection{Contribution of viewpoint selection}
\label{sec:supp_ourverif}

In \cref{tab:quant} each strategy returns its own final answer, so the gains of \ourmethod combine viewpoint selection and verification.
To isolate viewpoint selection, \cref{tab:quant_ourverif} gives every strategy the same final answer, the pose selected by our verification on the viewpoints it visited. Episodes, detections and trajectories are unchanged.
\ourmethod remains the best strategy on average ($84.2$ vs. $82.4$ for Farthest), and its advantage concentrates where the choice of viewpoint matters most: with a 100\,cm budget it gains between $+2.2$ and $+4.0$ points with every estimator ($+3.0$ on average), and with 10--30\% initial visibility between $+1.7$ and $+4.3$.
With a 300\,cm budget the margin shrinks to between $+0.3$ and $+1.2$ points, since a generous budget lets Farthest reach viewpoints that are almost as informative.
Verification therefore accounts for most of the gain in \cref{tab:quant}, while viewpoint selection makes the difference when observations are few or heavily occluded.

\noindent\textbf{Statistical significance.} We compute paired bootstrap 95\% confidence intervals of the AR difference, resampling scenes (2,000 resamples). The gain over Farthest is $+2.9$ [$+0.4$, $+5.3$] with a 100\,cm budget, $+1.9$ [$+0.2$, $+3.7$] with 200\,cm and $+2.7$ [$+0.6$, $+4.8$] with 10--30\% initial visibility, whereas with a 300\,cm budget the two are statistically indistinguishable ($+0.7$ [$-1.0$, $+2.5$]); averaged over all settings it is $+1.8$ [$+0.5$, $+3.2$]. Against every other strategy the gain is also significant on average (\eg $+5.3$ [$+3.1$, $+7.6$] over Max visibility). With our verification, the viewpoints of \ourmethod are therefore significantly better than those of the best heuristic on average, and indistinguishable only with the most generous budget.

\begin{table*}[t!]
\setlength{\tabcolsep}{2pt}
\caption{
Pose accuracy (AR) on \ourbenchmark{} when every viewpoint selection strategy returns the pose chosen by our verification, for off-the-shelf pose estimators (columns), by camera-travel budget (top) and initial target visibility (bottom). Episodes, detections and visited viewpoints are those of \cref{tab:quant}; only the final answer changes, so the differences between rows isolate the contribution of viewpoint selection. With this answer, \ourmethod{} and \ourmethod{} (w/o verif.) coincide.
Colours mark \colorbox{light_green}{\protect\vphantom{hard}\protect\smash{easy}}, \colorbox{light_yellow}{\protect\vphantom{hard}\protect\smash{medium}}, and \colorbox{light_red}{\protect\vphantom{hard}\protect\smash{hard}} settings.
$^\dagger$: our re-implementation or adaptation.
\textbf{Bold}: best per column; \underline{underlined}: second best.
}
\label{tab:quant_ourverif}

\resizebox{\textwidth}{!}{%
\begin{tabular}{r l | ccc | ccc | ccc | ccc | ccc | c}
    \toprule
    & \multicolumn{1}{l}{} & \multicolumn{15}{c}{Camera-travel budget (cm)} & \multicolumn{1}{l}{} \\
    \multirow{2}{*}{\footnotesize \color{gray} \#} & \multirow{2}{*}{Viewpoint selection} & \multicolumn{3}{c|}{ICP$^\dagger$} & \multicolumn{3}{c|}{SAM-6D~\cite{lin2024sam6d}} & \multicolumn{3}{c|}{FreeZe$^\dagger$~\cite{caraffa2024freeze}} & \multicolumn{3}{c|}{WAPR~\cite{wang2026wapr}} & \multicolumn{3}{c|}{FoundationPose~\cite{wen2024foundationpose}} & \multirow{2}{*}{Avg} \\
    & & \colorbox{light_green}{300\,cm} & \colorbox{light_yellow}{200\,cm} & \colorbox{light_red}{100\,cm} & \colorbox{light_green}{300\,cm} & \colorbox{light_yellow}{200\,cm} & \colorbox{light_red}{100\,cm} & \colorbox{light_green}{300\,cm} & \colorbox{light_yellow}{200\,cm} & \colorbox{light_red}{100\,cm} & \colorbox{light_green}{300\,cm} & \colorbox{light_yellow}{200\,cm} & \colorbox{light_red}{100\,cm} & \colorbox{light_green}{300\,cm} & \colorbox{light_yellow}{200\,cm} & \colorbox{light_red}{100\,cm} & \\
    \midrule
    \footnotesize \color{gray} 1 & None (static) & 28.9 & 28.9 & 28.9 & 37.4 & 37.4 & 37.4 & 37.5 & 37.5 & 37.5 & 41.0 & 41.0 & 41.0 & 42.7 & 42.7 & 42.7 & 37.5 \\
    \footnotesize \color{gray} 2 & ActivePose$^\dagger$~\cite{liu2025activepose} & 69.3 & 67.0 & 56.7 & 76.0 & 72.1 & 63.1 & 74.0 & 70.3 & 62.9 & 78.2 & 74.8 & 65.5 & 78.9 & 73.8 & 67.3 & 70.0 \\
    \footnotesize \color{gray} 3 & Sock et al.$^\dagger$~\cite{sock2017multi} & 80.4 & 76.5 & 62.0 & 82.8 & 79.6 & 68.5 & 83.9 & 81.0 & 69.2 & 84.5 & 81.4 & 70.7 & 85.5 & 81.8 & 71.5 & 77.3 \\
    \footnotesize \color{gray} 4 & Random & 81.8 & 76.7 & 62.0 & 83.9 & 79.6 & 69.2 & 84.9 & 81.3 & 69.4 & 85.3 & 81.4 & 70.9 & 86.1 & 82.1 & 71.8 & 77.8 \\
    \footnotesize \color{gray} 5 & Max visibility & 80.5 & 79.1 & 68.8 & 82.2 & 80.4 & 73.4 & 83.2 & 80.4 & 71.7 & 84.0 & 82.5 & 74.6 & 85.7 & 82.8 & 75.3 & 79.0 \\
    \footnotesize \color{gray} 6 & Farthest & \underline{85.5} & \underline{82.3} & \underline{70.2} & \underline{85.8} & \underline{84.1} & \underline{74.7} & \underline{88.0} & \underline{85.2} & \underline{75.4} & \underline{88.9} & \underline{85.7} & \underline{76.8} & \underline{89.2} & \underline{86.4} & \underline{77.7} & \underline{82.4} \\
    \rowcolor{light_azure} \footnotesize \color{gray} 7 & \ourmethod{} (ours) & \textbf{86.5} & \textbf{85.0} & \textbf{74.7} & \textbf{87.0} & \textbf{85.7} & \textbf{77.0} & \textbf{88.3} & \textbf{86.7} & \textbf{78.6} & \textbf{89.3} & \textbf{87.7} & \textbf{79.0} & \textbf{89.7} & \textbf{87.9} & \textbf{80.2} & \textbf{84.2} \\
    \rowcolor{light_azure} \footnotesize \color{gray} 8 & $\Delta$ best competitor & \textcolor{mygreen}{+1.0} & \textcolor{mygreen}{+2.7} & \textcolor{mygreen}{+4.5} & \textcolor{mygreen}{+1.2} & \textcolor{mygreen}{+1.6} & \textcolor{mygreen}{+2.3} & \textcolor{mygreen}{+0.3} & \textcolor{mygreen}{+1.5} & \textcolor{mygreen}{+3.2} & \textcolor{mygreen}{+0.4} & \textcolor{mygreen}{+2.0} & \textcolor{mygreen}{+2.2} & \textcolor{mygreen}{+0.5} & \textcolor{mygreen}{+1.5} & \textcolor{mygreen}{+2.5} & \textcolor{mygreen}{+1.8} \\
    \midrule

    & \multicolumn{1}{l}{} & \multicolumn{15}{c}{Visibility fraction (\%)} & \multicolumn{1}{l}{} \\
    \multirow{2}{*}{\footnotesize \color{gray} \#} & \multirow{2}{*}{Viewpoint selection} & \multicolumn{3}{c|}{ICP$^\dagger$} & \multicolumn{3}{c|}{SAM-6D~\cite{lin2024sam6d}} & \multicolumn{3}{c|}{FreeZe$^\dagger$~\cite{caraffa2024freeze}} & \multicolumn{3}{c|}{WAPR~\cite{wang2026wapr}} & \multicolumn{3}{c|}{FoundationPose~\cite{wen2024foundationpose}} & \multirow{2}{*}{Avg} \\
    & & \colorbox{light_green}{90--70\%} & \colorbox{light_yellow}{70--30\%} & \colorbox{light_red}{30--10\%} & \colorbox{light_green}{90--70\%} & \colorbox{light_yellow}{70--30\%} & \colorbox{light_red}{30--10\%} & \colorbox{light_green}{90--70\%} & \colorbox{light_yellow}{70--30\%} & \colorbox{light_red}{30--10\%} & \colorbox{light_green}{90--70\%} & \colorbox{light_yellow}{70--30\%} & \colorbox{light_red}{30--10\%} & \colorbox{light_green}{90--70\%} & \colorbox{light_yellow}{70--30\%} & \colorbox{light_red}{30--10\%} & \\
    \midrule
    \footnotesize \color{gray} 9 & None (static) & 56.2 & 26.7 & 6.1 & 62.8 & 37.4 & 12.0 & 63.8 & 37.1 & 11.8 & 65.0 & 41.9 & 15.1 & 66.5 & 43.7 & 16.8 & 37.5 \\
    \footnotesize \color{gray} 10 & ActivePose$^\dagger$~\cite{liu2025activepose} & 77.5 & 63.4 & 53.0 & 80.7 & 70.4 & 60.2 & 80.0 & 68.4 & 59.5 & 83.1 & 73.2 & 61.9 & 82.1 & 74.8 & 61.6 & 70.0 \\
    \footnotesize \color{gray} 11 & Sock et al.$^\dagger$~\cite{sock2017multi} & 81.8 & 72.8 & 64.6 & 83.3 & 77.5 & 69.5 & 85.7 & 78.2 & 70.0 & 85.6 & 79.6 & 70.5 & 85.8 & 80.3 & 71.9 & 77.3 \\
    \footnotesize \color{gray} 12 & Random & 82.6 & 72.8 & 65.7 & \underline{85.9} & 77.3 & 69.8 & 87.1 & 78.1 & 70.8 & 87.1 & 79.2 & 71.3 & 88.0 & 80.0 & 72.1 & 77.8 \\
    \footnotesize \color{gray} 13 & Max visibility & 83.2 & 76.1 & 69.2 & 84.6 & 79.5 & 71.0 & 85.3 & 78.2 & 72.2 & 85.1 & 81.1 & 74.2 & 86.7 & 81.7 & 75.0 & 79.0 \\
    \footnotesize \color{gray} 14 & Farthest & \underline{84.7} & \underline{78.5} & \underline{75.8} & \underline{85.9} & \underline{81.2} & \underline{77.8} & \textbf{87.7} & \underline{82.3} & \underline{79.1} & \underline{88.6} & \underline{83.4} & \underline{79.8} & \underline{89.3} & \underline{83.9} & \underline{80.6} & \underline{82.4} \\
    \rowcolor{light_azure} \footnotesize \color{gray} 15 & \ourmethod{} (ours) & \textbf{85.9} & \textbf{81.2} & \textbf{80.1} & \textbf{86.5} & \textbf{83.1} & \textbf{80.3} & \underline{87.6} & \textbf{84.4} & \textbf{81.8} & \textbf{89.3} & \textbf{85.0} & \textbf{82.1} & \textbf{89.6} & \textbf{85.9} & \textbf{82.3} & \textbf{84.2} \\
    \rowcolor{light_azure} \footnotesize \color{gray} 16 & $\Delta$ best competitor & \textcolor{mygreen}{+1.2} & \textcolor{mygreen}{+2.7} & \textcolor{mygreen}{+4.3} & \textcolor{mygreen}{+0.6} & \textcolor{mygreen}{+1.9} & \textcolor{mygreen}{+2.5} & \textcolor{red}{$-$0.1} & \textcolor{mygreen}{+2.1} & \textcolor{mygreen}{+2.7} & \textcolor{mygreen}{+0.7} & \textcolor{mygreen}{+1.6} & \textcolor{mygreen}{+2.3} & \textcolor{mygreen}{+0.3} & \textcolor{mygreen}{+2.0} & \textcolor{mygreen}{+1.7} & \textcolor{mygreen}{+1.8} \\
    \bottomrule
\end{tabular}
}
\vspace{-0.3cm}

\end{table*}

\subsection{Free setting without travel budget}
\label{sec:supp_free}
\begin{figure*}[t]
    \centering
    \includegraphics[width=1.0\linewidth]{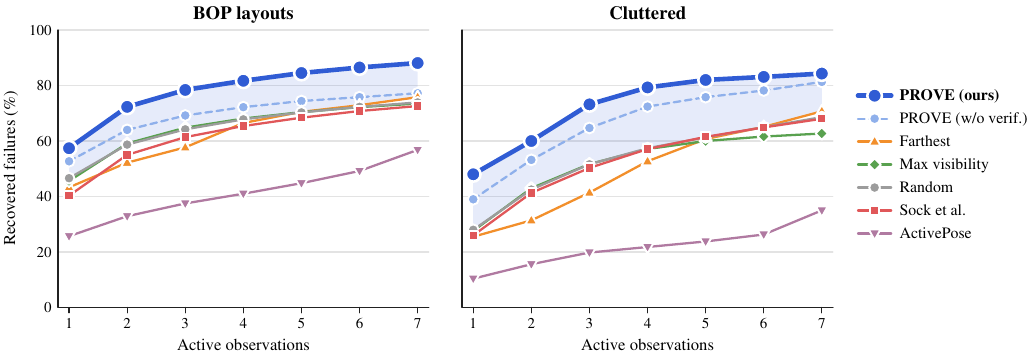}

    \caption{Failure recovery without travel budget, averaged over the five pose estimators, on BOP layouts (left) and cluttered scenes (right). The shaded area marks the margin of \ourmethod over the best competitor at each step.}
    \label{fig:recovery_free}
\end{figure*}

The budgeted protocol of the main paper ties the number of moves to the distance travelled.
To isolate how quickly each strategy recovers from a failure, we also run every strategy without a travel budget for $T=7$ moves, on the same synthetic and 3DGS episodes, with every method returning its own final answer as in \cref{tab:quant}.
We consider only the episodes whose initial view yields a wrong pose (MSSD $\geq$ 10\% of the object diameter) and report the fraction that becomes correct after $k$ active observations and remains correct until the last move, averaged over the five pose estimators.
\cref{tab:recovery_free} reports $k=7,3,1$ and \cref{fig:recovery_free} every step.

\ourmethod recovers the largest fraction of failures at every step and in both scene types.
After seven moves it recovers 88.1\% of the failures on BOP layouts and 84.3\% in cluttered scenes, 12.3 and 13.6 points more than the best competitor.
The advantage is already present after a single observation (57.4\% vs.\ 46.6\% on BOP layouts, 48.0\% vs.\ 28.0\% in cluttered scenes), and it is largest in cluttered scenes during the first moves ($+20.0$ and $+21.5$ points after one and three observations), where distractors make wrong estimates more frequent and harder to resolve.
The competitors converge more slowly, and no single competitor is consistently second: Farthest is the strongest after seven moves, Max visibility after three, and Random after one.
Sock et al.\ behaves like the simple heuristics, and ActivePose, which keeps the last estimate, recovers the fewest failures (56.8\% and 35.0\% after seven moves).

Without its verification, \ourmethod outperforms all competitors in every column, which shows that its viewpoint selection alone already recovers more failures than the competitors.
Verification adds a further 4.7 to 10.9 points on BOP layouts and 3.0 to 9.0 points in cluttered scenes, by recognising which of the accumulated hypotheses is correct rather than returning the highest-scoring one.

\begin{table}[t]
\centering
\caption{Failure recovery (\%) with no travel budget and $T=7$ moves, averaged over all estimators. Fraction of episodes with a wrong initial estimate that are recovered after \colorbox{light_green}{7}, \colorbox{light_yellow}{3} and \colorbox{light_red}{1} active observations and remain correct until the last move. Final poses as in \cref{tab:quant}. \textbf{Bold}: best; \underline{underlined}: second best.}
\label{tab:recovery_free}
\resizebox{\columnwidth}{!}{%
\begin{tabular}{r l | ccc | ccc}
    \toprule
    \footnotesize \color{gray} \multirow{2}{*}{\#} & \multirow{2}{*}{Viewpoint selection} & \multicolumn{3}{c|}{BOP layouts} & \multicolumn{3}{c}{Cluttered} \\
    & & \colorbox{light_green}{7} & \colorbox{light_yellow}{3} & \colorbox{light_red}{1} & \colorbox{light_green}{7} & \colorbox{light_yellow}{3} & \colorbox{light_red}{1} \\
    \toprule
    \footnotesize \color{gray} 1 & ActivePose$^\dagger$~\cite{liu2025activepose} & 56.8 & 37.5 & 25.7 & 35.0 & 19.8 & 10.4 \\
    \footnotesize \color{gray} 2 & Sock et al.$^\dagger$~\cite{sock2017multi} & 72.6 & 61.4 & 40.3 & 68.0 & 50.3 & 26.0 \\
    \footnotesize \color{gray} 3 & Random & 73.9 & 64.2 & 46.6 & 68.6 & 51.6 & 28.0 \\
    \footnotesize \color{gray} 4 & Max visibility & 73.5 & 64.8 & 45.6 & 62.7 & 51.7 & 27.6 \\
    \footnotesize \color{gray} 5 & Farthest & 75.8 & 57.7 & 43.3 & 70.7 & 41.4 & 25.5 \\
    \rowcolor{light_azure} \footnotesize \color{gray} 6 & \ourmethod{} (w/o verif.) & \underline{77.2} & \underline{69.2} & \underline{52.7} & \underline{81.3} & \underline{64.7} & \underline{39.0} \\
    \rowcolor{light_azure} \footnotesize \color{gray} 7 & \ourmethod{} (ours) & \textbf{88.1} & \textbf{78.4} & \textbf{57.4} & \textbf{84.3} & \textbf{73.2} & \textbf{48.0} \\
    \rowcolor{light_azure} \footnotesize \color{gray} 8 & $\Delta$ best competitor & \textcolor{mygreen}{$+$12.3} & \textcolor{mygreen}{$+$13.6} & \textcolor{mygreen}{$+$10.8} & \textcolor{mygreen}{$+$13.6} & \textcolor{mygreen}{$+$21.5} & \textcolor{mygreen}{$+$20.0} \\
    \bottomrule
\end{tabular}
}
\end{table}

\subsection{Oracle-mask setting}
\label{sec:supp_gtmask}
\cref{tab:quant_gtmask} repeats the experiment of \cref{tab:quant} with ground-truth masks in place of ISM detections, keeping everything else unchanged.
With a perfect mask, the pose estimators only have to deal with occlusion and viewpoint, so all results rise sharply: even without moving, the average AR goes from 36.8 to 82.7, and every active strategy exceeds 91.
This confirms that, in the standard setting, most failures stem from the detection rather than from the pose estimator itself.

\noindent\textbf{Camera-travel budget.}
With ground-truth masks the budget matters much less.
Once the target is seen well enough, the estimate is almost always correct, so a long trajectory brings little benefit: averaged over the five estimators, \ourmethod drops by only 0.8 points from 300 to 100\,cm (98.6 to 97.7), against 10.3 points with ISM detections.
Max visibility behaves in the same way (0.8 points), whereas the remaining strategies still lose between 2.4 (Farthest) and 4.7 points (Random) when the budget shrinks.
\ourmethod remains the best method on average (98.3), but the margin over the best competitor is small (+0.6), and it is clear only with ICP (+3.4 to +4.0), the weakest estimator, for which the choice of the next view still makes a difference.
With the other four estimators all the strongest strategies lie within one point of each other.

The ranking among the competitors changes.
With ISM detections, Farthest is the strongest competitor and Max visibility is slightly behind (74.3 vs.\ 73.4); with ground-truth masks, Max visibility becomes clearly the best competitor (97.7 vs.\ 95.0) and the strongest strategy in most columns.
Max visibility moves towards the views where the current estimate predicts the target to be least occluded.
When the mask is correct, the estimate is reliable from the start, so this prediction points to views where the object is genuinely more visible, and the strategy reaches them with few moves.
With ISM detections, the same prediction is often built on a wrong estimate that may belong to the wrong object, which explains why the strategy loses its advantage in \cref{tab:quant}.

Sharing our verification still improves every strategy, but only slightly, because the estimates are already almost always correct: the gain ranges from 0.8 (Max visibility) to 2.3 points (Random), against 5.6 to 12.4 points with ISM detections.
With our verification, Max visibility reaches 98.5, slightly above \ourmethod (98.3).
Overall, with perfect masks all strategies are close and none has a decisive advantage.
This idealised setting, however, hides the errors that dominate in practice: with ISM detections the starting view yields a wrong pose in 61\% of the episodes on BOP layouts and in 80\% on cluttered scenes, against about 20\% with ground-truth masks.
The advantage of \ourmethod therefore emerges in the realistic and more complex conditions of \cref{tab:quant}, where wrong estimates are frequent and \ourmethod resolves them by verifying candidate poses and choosing the views that disambiguate them.

\noindent\textbf{Initial visibility.}
The bottom part of \cref{tab:quant_gtmask} shows that a heavily occluded starting view remains the hardest case even with a perfect mask: without moving, the AR falls, on average, from 94.4 when 70--90\% of the target is visible to 63.6 when only 10--30\% is visible.
Moving closes most of this gap.
For \ourmethod, Max visibility and Farthest, the difference between easy and hard starts shrinks to about two points (2.3, 1.5 and 1.9), compared with 6.5 points for \ourmethod with ISM detections, while ActivePose, Random and Sock et al.\ still lose 5 to 8 points.
Again, \ourmethod is clearly ahead only with ICP, where it leads by 3.0 to 5.0 points at every visibility level.

\begin{table*}[t!]
\setlength{\tabcolsep}{2pt}
\caption{
Pose accuracy (AR) on \ourbenchmark with ground-truth masks in place of ISM detections, for viewpoint selection strategies (rows) with off-the-shelf pose estimators (columns), by camera-travel budget (top) and initial target visibility (bottom); synthetic and 3DGS scenes as in \cref{tab:quant}.
Final poses follow each method's design, as in \cref{tab:quant}: ActivePose returns the last estimate, Sock et al.\ and \ourmethod use their own verification, and the heuristics and \ourmethod (w/o verif.) the highest-scoring estimate; with ground-truth masks all detection scores are equal, so ties go to the last estimate. The last column shares our verification across all strategies.
Colours mark \colorbox{light_green}{\protect\vphantom{hard}\protect\smash{easy}}, \colorbox{light_yellow}{\protect\vphantom{hard}\protect\smash{medium}}, and \colorbox{light_red}{\protect\vphantom{hard}\protect\smash{hard}} settings.
$^\dagger$: our re-implementation or adaptation.
\textbf{Bold}: best per column; \underline{underlined}: second best.
Our results and gains are \colorbox{light_azure}{\protect\vphantom{hard}\protect\smash{highlighted}}.
}
\label{tab:quant_gtmask}

\resizebox{\textwidth}{!}{%
\begin{tabular}{r l | ccc | ccc | ccc | ccc | ccc | c | c}
    \toprule
    & \multicolumn{1}{l}{} & \multicolumn{15}{c}{Camera-travel budget (cm)} & \multicolumn{1}{l}{} & \multicolumn{1}{l}{} \\
    \multirow{2}{*}{\footnotesize \color{gray} \#} & \multirow{2}{*}{Viewpoint selection} & \multicolumn{3}{c|}{ICP$^\dagger$} & \multicolumn{3}{c|}{SAM-6D~\cite{lin2024sam6d}} & \multicolumn{3}{c|}{FreeZe$^\dagger$~\cite{caraffa2024freeze}} & \multicolumn{3}{c|}{WAPR~\cite{wang2026wapr}} & \multicolumn{3}{c|}{FoundationPose~\cite{wen2024foundationpose}} & \multirow{2}{*}{Avg} & \multirow{2}{*}{\shortstack{Avg w/\\our verif.}} \\
    & & \colorbox{light_green}{300\,cm} & \colorbox{light_yellow}{200\,cm} & \colorbox{light_red}{100\,cm} & \colorbox{light_green}{300\,cm} & \colorbox{light_yellow}{200\,cm} & \colorbox{light_red}{100\,cm} & \colorbox{light_green}{300\,cm} & \colorbox{light_yellow}{200\,cm} & \colorbox{light_red}{100\,cm} & \colorbox{light_green}{300\,cm} & \colorbox{light_yellow}{200\,cm} & \colorbox{light_red}{100\,cm} & \colorbox{light_green}{300\,cm} & \colorbox{light_yellow}{200\,cm} & \colorbox{light_red}{100\,cm} & & \\
    \midrule
    \footnotesize \color{gray} 1 & None (static) & 58.6 & 58.6 & 58.6 & 88.2 & 88.2 & 88.2 & 78.0 & 78.0 & 78.0 & 94.5 & 94.5 & 94.5 & 94.0 & 94.0 & 94.0 & 82.7 & 82.7 \\
    \footnotesize \color{gray} 2 & ActivePose$^\dagger$~\cite{liu2025activepose} & 86.3 & 85.1 & 78.7 & 93.1 & 90.8 & 89.5 & 95.7 & 94.6 & 91.2 & 95.5 & 94.4 & 93.8 & 95.6 & 94.3 & 93.2 & 91.5 & 93.7 \\
    \footnotesize \color{gray} 3 & Sock et al.$^\dagger$~\cite{sock2017multi} & 91.6 & 89.8 & 81.8 & 95.1 & \underline{95.2} & 92.1 & 97.5 & 96.8 & 93.0 & 95.5 & 95.4 & 94.1 & 95.0 & 94.5 & 93.5 & 93.4 & 95.1 \\
    \footnotesize \color{gray} 4 & Random & 91.9 & 90.2 & 81.8 & 93.9 & 93.1 & 89.9 & 97.8 & 97.0 & 92.7 & 95.6 & 95.0 & 93.3 & 94.6 & 94.2 & 92.5 & 92.9 & 95.2 \\
    \footnotesize \color{gray} 5 & Max visibility & 95.4 & \underline{95.0} & \underline{92.2} & \textbf{97.9} & \textbf{98.2} & \textbf{98.7} & \underline{98.7} & \textbf{98.7} & \underline{97.4} & \textbf{99.0} & \textbf{98.9} & \textbf{99.0} & \textbf{98.8} & \textbf{98.8} & \textbf{98.6} & \underline{97.7} & \textbf{98.5} \\
    \footnotesize \color{gray} 6 & Farthest & 94.0 & 92.6 & 86.7 & 94.6 & 94.6 & 93.9 & 98.3 & 97.8 & 95.4 & 96.6 & 96.8 & 96.1 & 96.2 & 96.3 & 95.4 & 95.0 & 96.6 \\
    \rowcolor{light_azure} \footnotesize \color{gray} 7 & \ourmethod{} (w/o verif.)\hspace{1mm} & \underline{95.6} & 94.7 & 91.7 & 97.7 & \textbf{98.2} & 98.0 & 98.6 & 98.4 & 97.2 & 98.7 & \underline{98.8} & \underline{98.5} & \underline{98.6} & \underline{98.4} & 98.1 & 97.4 & \underline{98.3} \\
    \rowcolor{light_azure} \footnotesize \color{gray} 8 & \ourmethod{} (ours) & \textbf{98.8} & \textbf{98.4} & \textbf{96.2} & \underline{97.8} & \textbf{98.2} & \underline{98.2} & \textbf{98.8} & \underline{98.6} & \textbf{97.5} & \underline{98.8} & \textbf{98.9} & \underline{98.5} & \underline{98.6} & \underline{98.4} & \underline{98.2} & \textbf{98.3} & \underline{98.3} \\
    \rowcolor{light_azure} \footnotesize \color{gray} 9 & $\Delta$ best competitor & \textcolor{mygreen}{+3.4} & \textcolor{mygreen}{+3.4} & \textcolor{mygreen}{+4.0} & \textcolor{red}{$-$0.1} & 0.0 & \textcolor{red}{$-$0.5} & \textcolor{mygreen}{+0.1} & \textcolor{red}{$-$0.1} & \textcolor{mygreen}{+0.1} & \textcolor{red}{$-$0.2} & 0.0 & \textcolor{red}{$-$0.5} & \textcolor{red}{$-$0.2} & \textcolor{red}{$-$0.4} & \textcolor{red}{$-$0.4} & \textcolor{mygreen}{+0.6} & \textcolor{red}{$-$0.2} \\
    \midrule

    & \multicolumn{1}{l}{} & \multicolumn{15}{c}{Visibility fraction (\%)} & \multicolumn{1}{l}{} & \multicolumn{1}{l}{} \\
    \multirow{2}{*}{\footnotesize \color{gray} \#} & \multirow{2}{*}{Viewpoint selection} & \multicolumn{3}{c|}{ICP$^\dagger$} & \multicolumn{3}{c|}{SAM-6D~\cite{lin2024sam6d}} & \multicolumn{3}{c|}{FreeZe$^\dagger$~\cite{caraffa2024freeze}} & \multicolumn{3}{c|}{WAPR~\cite{wang2026wapr}} & \multicolumn{3}{c|}{FoundationPose~\cite{wen2024foundationpose}} & \multirow{2}{*}{Avg} & \multirow{2}{*}{\shortstack{Avg w/\\our verif.}} \\
    & & \colorbox{light_green}{90--70\%} & \colorbox{light_yellow}{70--30\%} & \colorbox{light_red}{30--10\%} & \colorbox{light_green}{90--70\%} & \colorbox{light_yellow}{70--30\%} & \colorbox{light_red}{30--10\%} & \colorbox{light_green}{90--70\%} & \colorbox{light_yellow}{70--30\%} & \colorbox{light_red}{30--10\%} & \colorbox{light_green}{90--70\%} & \colorbox{light_yellow}{70--30\%} & \colorbox{light_red}{30--10\%} & \colorbox{light_green}{90--70\%} & \colorbox{light_yellow}{70--30\%} & \colorbox{light_red}{30--10\%} & & \\
    \midrule
    \footnotesize \color{gray} 10 & None (static) & 81.6 & 60.6 & 31.9 & 97.9 & 92.0 & 70.8 & 94.4 & 84.3 & 48.8 & \underline{98.7} & 97.8 & 84.0 & \underline{99.2} & 97.3 & 82.3 & 82.7 & 82.7 \\
    \footnotesize \color{gray} 11 & ActivePose$^\dagger$~\cite{liu2025activepose} & 89.8 & 83.2 & 77.3 & 94.6 & 91.0 & 87.9 & 98.3 & 94.6 & 88.0 & 96.8 & 94.9 & 91.7 & 97.1 & 94.8 & 90.8 & 91.5 & 93.7 \\
    \footnotesize \color{gray} 12 & Sock et al.$^\dagger$~\cite{sock2017multi} & 91.3 & 88.3 & 83.2 & 95.7 & 94.6 & 91.5 & 98.1 & 96.5 & 92.1 & 96.6 & 95.5 & 92.6 & 96.0 & 94.8 & 91.8 & 93.4 & 95.1 \\
    \footnotesize \color{gray} 13 & Random & 90.9 & 88.5 & 83.8 & 94.0 & 92.6 & 90.0 & 98.0 & 96.6 & 92.2 & 96.3 & 95.0 & 92.4 & 95.6 & 94.3 & 91.0 & 92.9 & 95.2 \\
    \footnotesize \color{gray} 14 & Max visibility & 94.0 & \underline{94.8} & \underline{93.2} & \textbf{98.8} & \textbf{98.5} & \textbf{97.4} & 98.9 & \textbf{98.6} & \textbf{97.0} & \textbf{99.4} & \textbf{99.3} & \textbf{97.8} & \textbf{99.4} & \textbf{99.0} & \textbf{97.5} & \underline{97.7} & \textbf{98.5} \\
    \footnotesize \color{gray} 15 & Farthest & 92.5 & 91.2 & 89.6 & 94.7 & 94.5 & 93.6 & 98.3 & 97.6 & 95.3 & 96.7 & 96.7 & 96.0 & 96.4 & 96.4 & 94.7 & 95.0 & 96.6 \\
    \rowcolor{light_azure} \footnotesize \color{gray} 16 & \ourmethod{} (w/o verif.)\hspace{1mm} & \underline{94.9} & 94.5 & 92.1 & 98.4 & 98.2 & 96.9 & \underline{99.1} & \underline{98.3} & 96.6 & \textbf{99.4} & \underline{99.0} & 97.3 & \underline{99.2} & \underline{98.8} & \underline{96.8} & 97.4 & \underline{98.3} \\
    \rowcolor{light_azure} \footnotesize \color{gray} 17 & \ourmethod{} (ours) & \textbf{99.0} & \textbf{97.9} & \textbf{96.2} & \underline{98.7} & \underline{98.3} & \underline{97.1} & \textbf{99.2} & \textbf{98.6} & \underline{96.7} & \textbf{99.4} & \underline{99.0} & \underline{97.4} & \underline{99.2} & \underline{98.8} & 96.7 & \textbf{98.3} & \underline{98.3} \\
    \rowcolor{light_azure} \footnotesize \color{gray} 18 & $\Delta$ best competitor & \textcolor{mygreen}{+5.0} & \textcolor{mygreen}{+3.1} & \textcolor{mygreen}{+3.0} & \textcolor{red}{$-$0.1} & \textcolor{red}{$-$0.2} & \textcolor{red}{$-$0.3} & \textcolor{mygreen}{+0.3} & 0.0 & \textcolor{red}{$-$0.3} & 0.0 & \textcolor{red}{$-$0.3} & \textcolor{red}{$-$0.4} & \textcolor{red}{$-$0.2} & \textcolor{red}{$-$0.2} & \textcolor{red}{$-$0.8} & \textcolor{mygreen}{+0.6} & \textcolor{red}{$-$0.2} \\
    \bottomrule
\end{tabular}
}
\vspace{-0.3cm}

\end{table*}

\subsection{AR without VSD}
\label{sec:supp_novsd}

The AR of \cref{tab:quant} averages MSSD, MSPD and VSD, as in BOP.
VSD compares depth maps rendered in the initial camera and therefore scores only the part of the object surface visible from the initial view, which in our protocol is often heavily occluded by design.
To check that this choice does not favour any strategy, we recompute AR from MSSD and MSPD only, which measure the error over the whole object model, keeping episodes, detections and final answers unchanged.
\cref{tab:quant_novsd} compares the two definitions.
The ranking is identical: \ourmethod remains the best strategy, its average margin over the best competitor slightly increases from $+9.9$ to $+10.5$, and it leads in every estimator, budget and visibility level, with gains between $+6.8$ and $+14.1$.
With our verification shared across all strategies, \ourmethod still leads ($85.0$ vs.\ $83.0$).
Our conclusions therefore do not depend on the inclusion of VSD in the metric.

\begin{table}[t]
\centering
\caption{Average AR over estimators, budgets and visibility levels of \cref{tab:quant}, with the standard BOP definition (MSSD, MSPD and VSD) and with MSSD and MSPD only. Same episodes, detections and final answers. \textbf{Bold}: best; \underline{underlined}: second best.}
\label{tab:quant_novsd}
\resizebox{\columnwidth}{!}{%
\begin{tabular}{r l | cc | cc}
    \toprule
    \footnotesize \color{gray} \multirow{2}{*}{\#} & \multirow{2}{*}{Viewpoint selection} & \multicolumn{2}{c|}{AR (MSSD, MSPD, VSD)} & \multicolumn{2}{c}{AR (MSSD, MSPD)} \\
    & & Avg & w/ our verif. & Avg & w/ our verif. \\
    \toprule
    \footnotesize \color{gray} 1 & None (static) & 36.8 & 36.8 & 36.1 & 36.1 \\
    \footnotesize \color{gray} 2 & ActivePose$^\dagger$~\cite{liu2025activepose} & 57.6 & 70.0 & 57.7 & 70.4 \\
    \footnotesize \color{gray} 3 & Sock et al.$^\dagger$~\cite{sock2017multi} & 70.0 & 77.3 & 70.1 & 77.8 \\
    \footnotesize \color{gray} 4 & Random & 69.8 & 77.8 & 69.9 & 78.3 \\
    \footnotesize \color{gray} 5 & Max visibility & 73.4 & 79.0 & 73.7 & 79.6 \\
    \footnotesize \color{gray} 6 & Farthest & 74.3 & \underline{82.4} & 74.5 & \underline{83.0} \\
    \rowcolor{light_azure} \footnotesize \color{gray} 7 & \ourmethod{} (w/o verif.) & \underline{77.1} & \textbf{84.2} & \underline{77.5} & \textbf{85.0} \\
    \rowcolor{light_azure} \footnotesize \color{gray} 8 & \ourmethod{} (ours) & \textbf{84.2} & \textbf{84.2} & \textbf{85.0} & \textbf{85.0} \\
    \rowcolor{light_azure} \footnotesize \color{gray} 9 & $\Delta$ best competitor & \textcolor{mygreen}{$+$9.9} & \textcolor{mygreen}{$+$1.8} & \textcolor{mygreen}{$+$10.5} & \textcolor{mygreen}{$+$2.0} \\
    \bottomrule
\end{tabular}
}
\end{table}

\subsection{Real-world validation}
\label{sec:supp_real}

\noindent\textbf{Viewpoints.}
Each T-LESS \texttt{test\_primesense} scene provides 504 real RGB-D images acquired with a PrimeSense sensor on a hemisphere around the scene.
The outer dome of \ourbenchmark has exactly the same viewing directions (seven elevation rings, 72 azimuths), so each of its viewpoints corresponds to one real image.
For this experiment, the candidate set is restricted to these 504 viewpoints in all three domains (synthetic, 3DGS and real), and camera paths can only move along the outer dome; travel cost and budgets are otherwise defined as in the main benchmark.

\noindent\textbf{Domains.}
The same viewpoints are observed in three ways: real PrimeSense RGB-D images, renderings of the 3DGS reconstruction of the scene, with its rendered depth, and synthetic BlenderProc renderings of the recreated scene.
All three use the camera intrinsics of the real images, and detection, pose estimation and evaluation are identical across domains.

\noindent\textbf{Episodes.}
Episodes are generated with the same rules as in \ourbenchmark on the real images, and the same 384 episodes (16 scenes), with identical targets and starting views, are replayed in the other two domains.
Scene 12 yields no valid episode on real images: neither of its two single-instance objects has enough real starting views at every visibility level, whereas in \ourbenchmark the inner domes provide them.

\noindent\textbf{Results.}
\cref{tab:supp_sim2real} reports AR for every estimator and strategy in the three domains.
With shared verification, as in \cref{tab:sim2real}, the ranking of the strategies is identical in every pair of domains (Kendall $\tau=1.0$).
When every strategy returns the answer of the estimator itself, \ourmethod remains the best in every domain and with every estimator. The only change in the ranking is between Sock et al.\ and Random, which differ by less than one point.

\begin{table*}[t]
\setlength{\tabcolsep}{3pt}
\caption{
Real-world validation, full results. AR (\%) on the 384 T-LESS episodes replayed with identical targets and starting views on synthetic, 3DGS and real PrimeSense images, averaged over the three camera-travel budgets.
Top: every strategy returns the pose selected by our verification, as in \cref{tab:sim2real}; the ranking of the mean AR of the strategies is identical in every pair of domains (Kendall $\tau=1.0$).
Bottom: every strategy returns the answer of the estimator itself (estimate of the last view for FoundationPose, SAM-6D and WAPR, native answer for ICP and FreeZe).
}
\label{tab:supp_sim2real}

\resizebox{\textwidth}{!}{%
\begin{tabular}{l | cccccc | cccccc | cccccc}
    \toprule
    & \multicolumn{6}{c|}{Synthetic} & \multicolumn{6}{c|}{3DGS} & \multicolumn{6}{c}{Real} \\
    Viewpoint selection & FP & SAM-6D & WAPR & ICP & FreeZe & Avg & FP & SAM-6D & WAPR & ICP & FreeZe & Avg & FP & SAM-6D & WAPR & ICP & FreeZe & Avg \\
    \midrule
    \multicolumn{19}{l}{\color{gray}\textit{Shared verification}} \\
    None (i.e. static) & 33.5 & 30.0 & 32.1 & 24.8 & 29.1 & 29.9 & 35.4 & 31.6 & 34.4 & 21.4 & 29.6 & 30.4 & 33.1 & 24.2 & 30.3 & 17.6 & 22.7 & 25.6 \\
    ActivePose$^\dagger$~\cite{liu2025activepose} & 71.5 & 69.3 & 71.7 & 64.7 & 66.8 & 68.8 & 63.8 & 62.6 & 64.5 & 54.2 & 57.6 & 60.5 & 61.2 & 55.6 & 60.0 & 43.2 & 48.1 & 53.6 \\
    Sock et al.$^\dagger$~\cite{sock2017multi} & 79.0 & 77.4 & 78.3 & 74.8 & 78.5 & 77.6 & 72.3 & 68.7 & 72.0 & 62.3 & 67.2 & 68.5 & 67.4 & 60.8 & 65.9 & 51.2 & 58.7 & 60.8 \\
    Random & 80.8 & 79.5 & 79.8 & 75.6 & 79.1 & 79.0 & 72.6 & 69.2 & 72.0 & 63.1 & 68.4 & 69.0 & 68.3 & 61.5 & 66.6 & 53.3 & 59.9 & 61.9 \\
    Max visibility & 84.1 & 82.3 & 82.5 & 78.6 & 80.2 & 81.5 & 72.8 & 68.4 & 73.4 & 65.1 & 66.0 & 69.1 & 72.7 & 65.1 & 71.6 & 58.9 & 63.3 & 66.3 \\
    Farthest & 84.6 & 83.6 & 84.4 & 82.0 & 83.1 & 83.5 & 77.6 & 74.3 & 77.9 & 71.0 & 73.7 & 74.9 & 74.1 & 67.3 & 72.3 & 60.0 & 66.5 & 68.0 \\
    \rowcolor{light_azure} \ourmethod{} (ours) & \textbf{88.1} & \textbf{86.5} & \textbf{88.1} & \textbf{84.9} & \textbf{86.0} & \textbf{86.7} & \textbf{77.9} & \textbf{74.1} & \textbf{78.2} & \textbf{73.0} & \textbf{74.2} & \textbf{75.5} & \textbf{75.3} & \textbf{68.2} & \textbf{73.2} & \textbf{63.3} & \textbf{67.1} & \textbf{69.4} \\
    \midrule
    \multicolumn{19}{l}{\color{gray}\textit{Answer of each method}} \\
    None (i.e. static) & 33.5 & 30.0 & 32.1 & 23.4 & 29.2 & 29.6 & 35.4 & 31.6 & 34.4 & 18.8 & 28.1 & 29.6 & 33.1 & 24.2 & 30.3 & 14.5 & 22.2 & 24.9 \\
    ActivePose$^\dagger$~\cite{liu2025activepose} & 55.9 & 51.0 & 56.2 & 57.5 & 54.6 & 55.0 & 53.4 & 50.9 & 53.0 & 42.5 & 48.3 & 49.6 & 51.8 & 40.5 & 47.9 & 31.9 & 39.4 & 42.3 \\
    Sock et al.$^\dagger$~\cite{sock2017multi} & 62.6 & 60.3 & 61.3 & 68.1 & 68.6 & 64.2 & 56.9 & 53.2 & 56.5 & 52.3 & 57.3 & 55.3 & 53.9 & 45.7 & 51.1 & 40.4 & 48.5 & 47.9 \\
    Random & 62.1 & 59.3 & 61.2 & 67.8 & 68.0 & 63.7 & 56.4 & 52.6 & 55.5 & 53.7 & 58.9 & 55.4 & 53.2 & 46.2 & 50.4 & 41.4 & 48.9 & 48.0 \\
    Max visibility & 71.2 & 70.2 & 72.6 & 73.0 & 75.2 & 72.4 & 63.5 & 59.5 & 63.6 & 60.2 & 61.7 & 61.7 & 63.5 & 56.9 & 60.7 & 50.9 & 57.1 & 57.8 \\
    Farthest & 67.8 & 65.5 & 67.3 & 74.2 & 74.1 & 69.8 & 61.2 & 57.5 & 60.4 & 60.4 & 64.5 & 60.8 & 57.8 & 51.2 & 55.8 & 48.6 & 55.7 & 53.8 \\
    \rowcolor{light_azure} \ourmethod{} (ours) & \textbf{88.1} & \textbf{86.5} & \textbf{88.1} & \textbf{84.9} & \textbf{86.0} & \textbf{86.7} & \textbf{77.9} & \textbf{74.1} & \textbf{78.2} & \textbf{73.0} & \textbf{74.2} & \textbf{75.5} & \textbf{75.3} & \textbf{68.2} & \textbf{73.2} & \textbf{63.3} & \textbf{67.1} & \textbf{69.4} \\
    \bottomrule
\end{tabular}
}
\end{table*}

\subsection{Robustness to depth noise}
\label{sec:supp_noise}
\begin{figure*}[t]
\centering
\includegraphics[width=\textwidth]{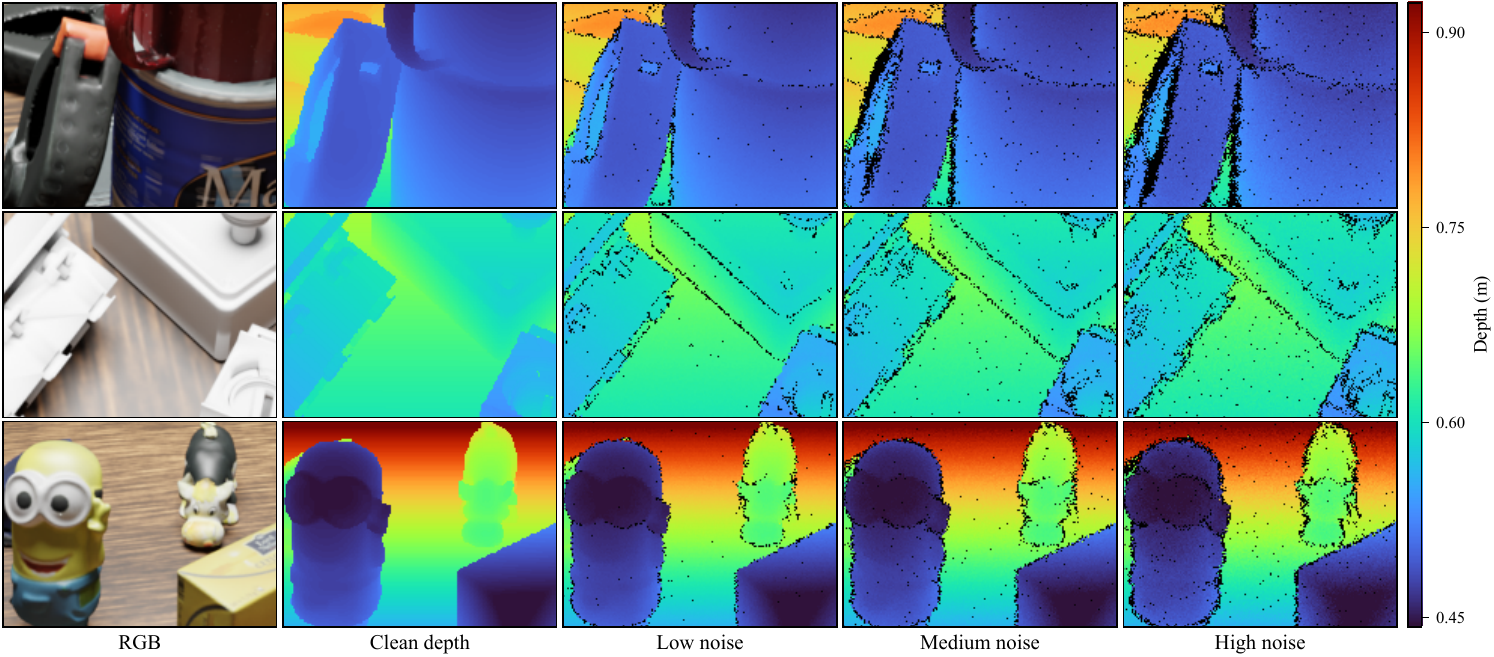}
\caption{
Simulated structured-light depth noise. Each row shows a crop of one view from YCB-V, T-LESS and HB: RGB image, clean depth and depth with low, medium and high noise (missing measurements in black). Noise removes measurements along depth discontinuities and makes object boundaries ragged. 
}
\label{fig:supp_noise}
\end{figure*}

The depth images of \ourbenchmark are rendered without sensor artefacts.
To test whether our conclusions depend on this, we corrupt every depth image acquired during an episode with a noise model of the structured-light sensors (Primesense/Kinect) used to capture several BOP datasets, including T-LESS and HB.
The model combines four effects:
(i) axial noise that grows quadratically with distance, $\sigma_z = 1.2 + 1.9\,(z-0.4)^2$\,mm with $z$ in metres, (ii) lateral noise that shifts each measurement by a few pixels and grows at grazing angles, making object boundaries ragged, (iii)
quantisation of the disparity, with a step of about 3\,mm at 1\,m, and (iv) missing measurements near depth discontinuities, on steeply inclined surfaces and at isolated random pixels.
We use three levels, obtained by scaling the parameters of the model; for reference, we report the resulting axial noise at 1\,m and the fraction of missing pixels near depth discontinuities.
\emph{Low} halves the axial noise of the sensor ($\sigma_z\times0.5$, \ie 0.9\,mm at 1\,m) and removes 15\% of the pixels near discontinuities.
\emph{Medium} uses the nominal parameters of the sensor ($\sigma_z$ as above, 1.9\,mm at 1\,m; 30\%).
\emph{High} doubles the axial noise ($\sigma_z\times2$, 3.8\,mm at 1\,m), increases the lateral noise by 50\% and removes more measurements (50\% near discontinuities, surfaces inclined by more than $74^\circ$ and 1\% of random pixels).
\Cref{fig:supp_noise} shows the three levels on views from three datasets.

The noise is deterministic for each view and level, so all methods observe the same corrupted images. It affects every component that reads depth (pose estimation, verification and visibility prediction), whereas the object models and the ground truth used for evaluation are unchanged.

\cref{tab:supp_noise} reports the average AR with FoundationPose over all episodes.
Depth noise has a negligible effect on every method: all results stay within about 1.5 points of the clean setting.
\ourmethod remains the best strategy at every level, with a stable margin over the best competitor (+9.7 clean, +9.1 low, +8.8 medium, +8.7 high).
The model covers the random noise, quantisation and missing measurements of structured-light sensors, but not material-dependent dropout, projector shadows or calibration errors.
These effects are present in the real images of the sim-to-real experiment in the main paper (\cref{sec:real_validation}), where \ourmethod also remains the best strategy.
The two experiments are therefore complementary: the real images include all sensor effects on one dataset, whereas the simulated noise covers the whole benchmark at controlled levels.

\begin{table}[t]
\setlength{\tabcolsep}{6pt}
\caption{
Robustness to depth noise. AR (\%) with FoundationPose, averaged over the three camera-travel budgets and all episodes, with clean depth and with \colorbox{light_green}{\protect\vphantom{hard}\protect\smash{low}}, \colorbox{light_yellow}{\protect\vphantom{hard}\protect\smash{medium}}, and \colorbox{light_red}{\protect\vphantom{hard}\protect\smash{high}} structured-light sensor noise (\cref{sec:supp_noise}).
Each method returns its own final pose, as in \cref{tab:quant}. Differences are computed before rounding.
}
\label{tab:supp_noise}

\resizebox{\columnwidth}{!}{%
\begin{tabular}{r l | c | ccc}
    \toprule
    \footnotesize \color{gray} \multirow{2}{*}{\#} & \multirow{2}{*}{Viewpoint selection} & \multirow{2}{*}{Clean} & \multicolumn{3}{c}{Depth noise} \\
    & & & \colorbox{light_green}{Low} & \colorbox{light_yellow}{Medium} & \colorbox{light_red}{High} \\
    \toprule
    \footnotesize \color{gray} 1 & None (i.e. static) & 42.7 & 42.6 & 42.4 & 42.0 \\
    \footnotesize \color{gray} 2 & ActivePose$^\dagger$~\cite{liu2025activepose} & 58.4 & 60.0 & 59.1 & 58.9 \\
    \footnotesize \color{gray} 3 & Sock et al.$^\dagger$~\cite{sock2017multi} & 73.8 & 73.9 & 74.0 & 74.3 \\
    \footnotesize \color{gray} 4 & Random & 73.2 & 73.3 & 73.3 & 73.2 \\
    \footnotesize \color{gray} 5 & Max visibility & 76.2 & 76.7 & 76.6 & 76.8 \\
    \footnotesize \color{gray} 6 & Farthest & 76.1 & 76.2 & 76.2 & 76.1 \\
    \rowcolor{light_azure} \footnotesize \color{gray} 7 & \ourmethod{} (w/o verif.) & 79.1 & 79.2 & 78.8 & 78.7 \\
    \rowcolor{light_azure} \footnotesize \color{gray} 8 & \ourmethod{} (ours) & \textbf{85.9} & \textbf{85.8} & \textbf{85.4} & \textbf{85.5} \\
    \rowcolor{light_azure} \footnotesize \color{gray} 9 & $\Delta$ best competitor & \textcolor{mygreen}{$+$9.7} & \textcolor{mygreen}{$+$9.1} & \textcolor{mygreen}{$+$8.8} & \textcolor{mygreen}{$+$8.7} \\
    \bottomrule
\end{tabular}
}
\end{table}

\section{Additional qualitative results}\label{sec:supp_qual}

\begin{figure*}
    \centering
    \includegraphics[width=1.0\linewidth]{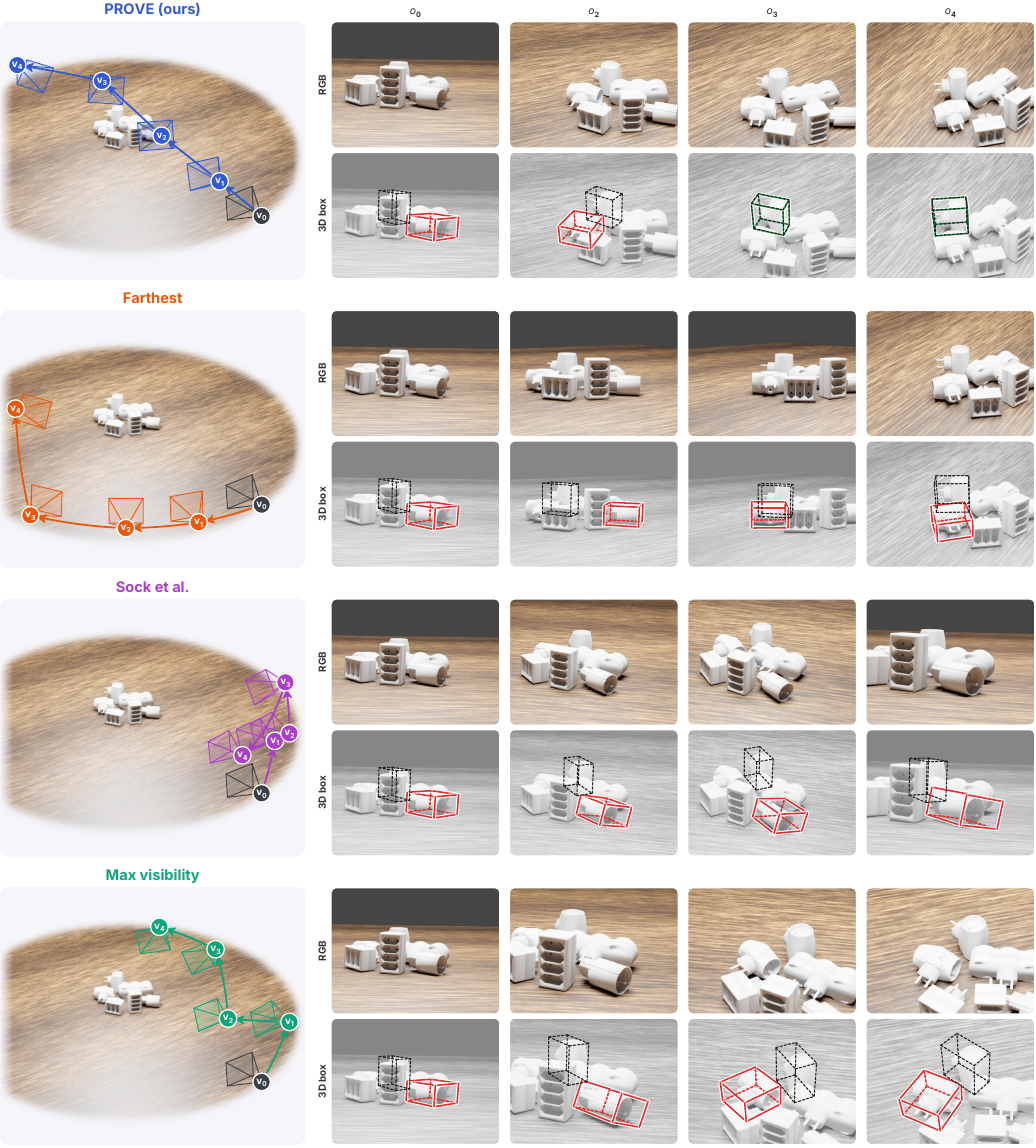}

    \caption{Qualitative comparison on T-LESS scene 10 (100\,cm budget). Left: trajectory of each strategy (start $\mathbf{v}_0$ in grey). Right: observations $o_k$ (top) and the returned estimate at each observation (bottom), shown as the 3D bounding box of the target, green if correct and red if wrong; dashed black: ground truth. All strategies start from an estimate on the wrong object. The overall reliability of \ourmethod, $\bar c_t$, is 0.22, 0.15, 0.57, 0.68 and 0.74 after $o_0,\dots,o_4$: low at the start, it rises along the episode as \ourmethod approaches and recovers the target (from $o_3$).}
    \label{fig:qualitative_supp1}
\end{figure*}

\begin{figure*}
    \centering
    \includegraphics[width=1.0\linewidth]{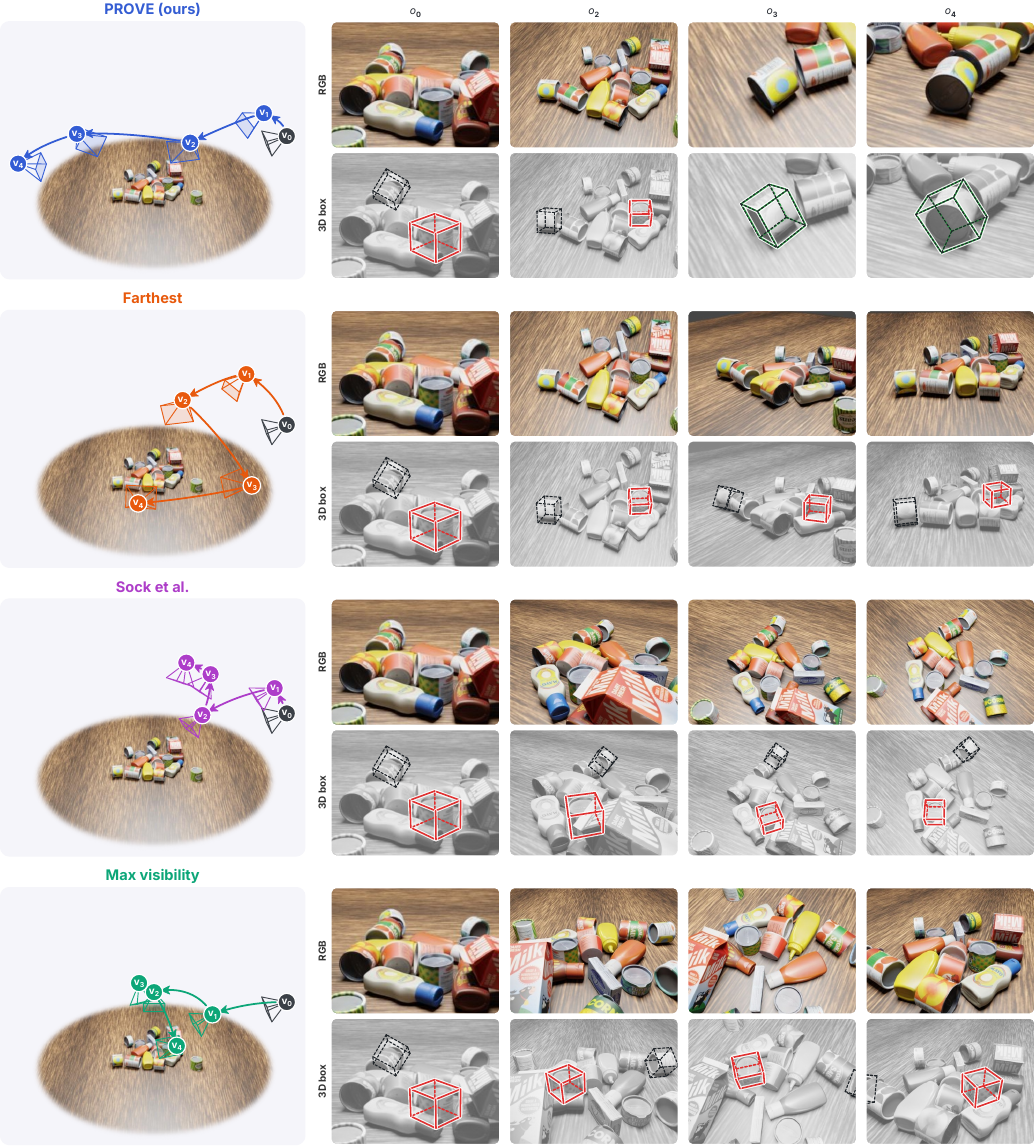}

    \caption{HOPE cluttered scene 4 (200\,cm budget). Layout as in \cref{fig:qualitative_supp1}. The initial estimate lies on a distractor. The competitors stay locked on it, and Max visibility keeps choosing the viewpoints that best show it. \ourmethod explores beyond the distractor and recovers the target from $o_3$. $\bar c_t$ grows from 0.52 to 0.81 as the target is recovered.}
    \label{fig:qualitative_supp2}
\end{figure*}

\begin{figure*}
    \centering
    \includegraphics[width=1.0\linewidth]{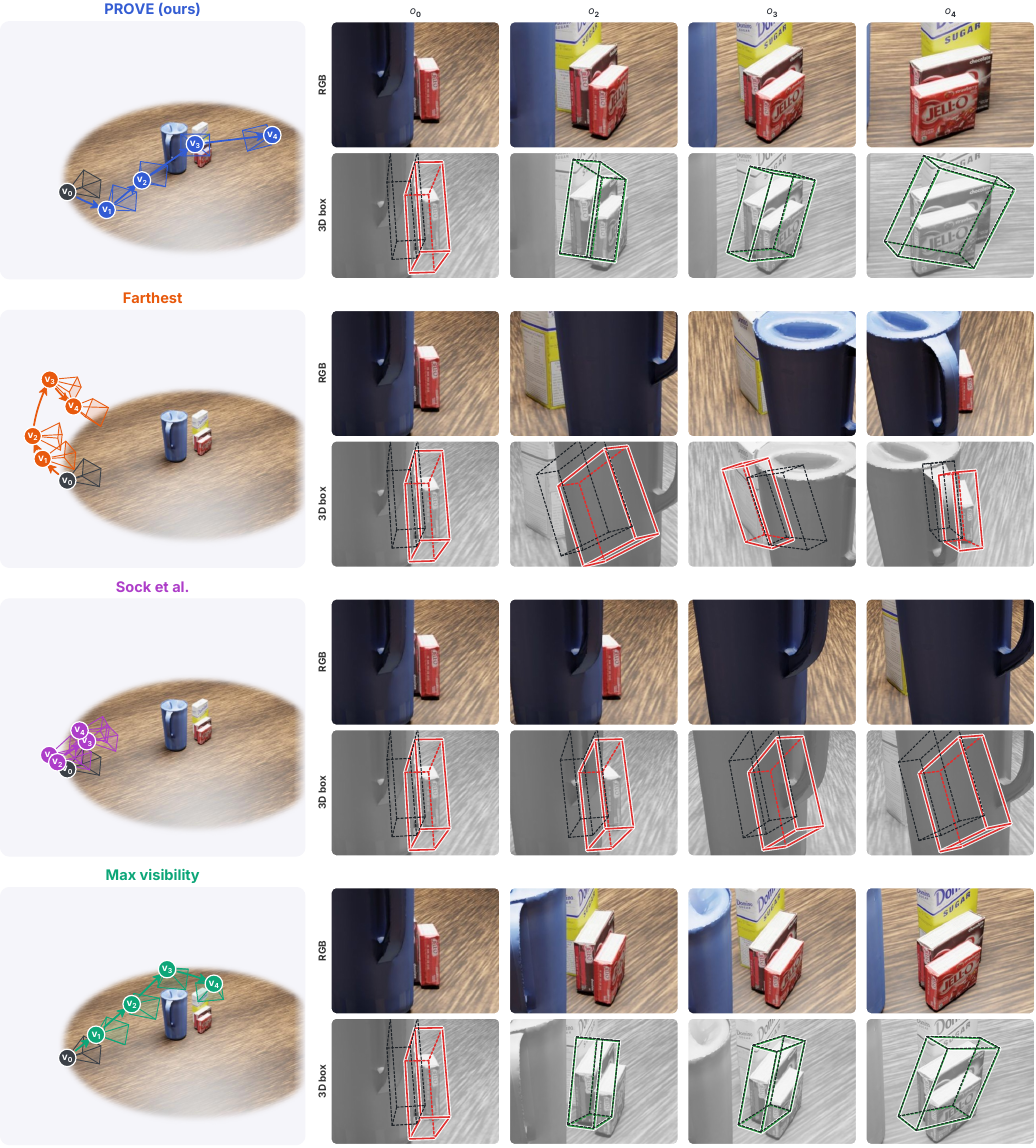}

    \caption{YCB-V scene 58 (100\,cm budget). Layout as in \cref{fig:qualitative_supp1}. The target is partly hidden behind the pitcher. \ourmethod and Max visibility move around the occluder and are correct from the first move. Farthest and Sock et al.\ end up behind the pitcher and never recover. $\bar c_t$ jumps from 0.38 to 0.91 as soon as the first move reveals the target.}
    \label{fig:qualitative_supp3}
\end{figure*}

\begin{figure*}
    \centering
    \includegraphics[width=1.0\linewidth]{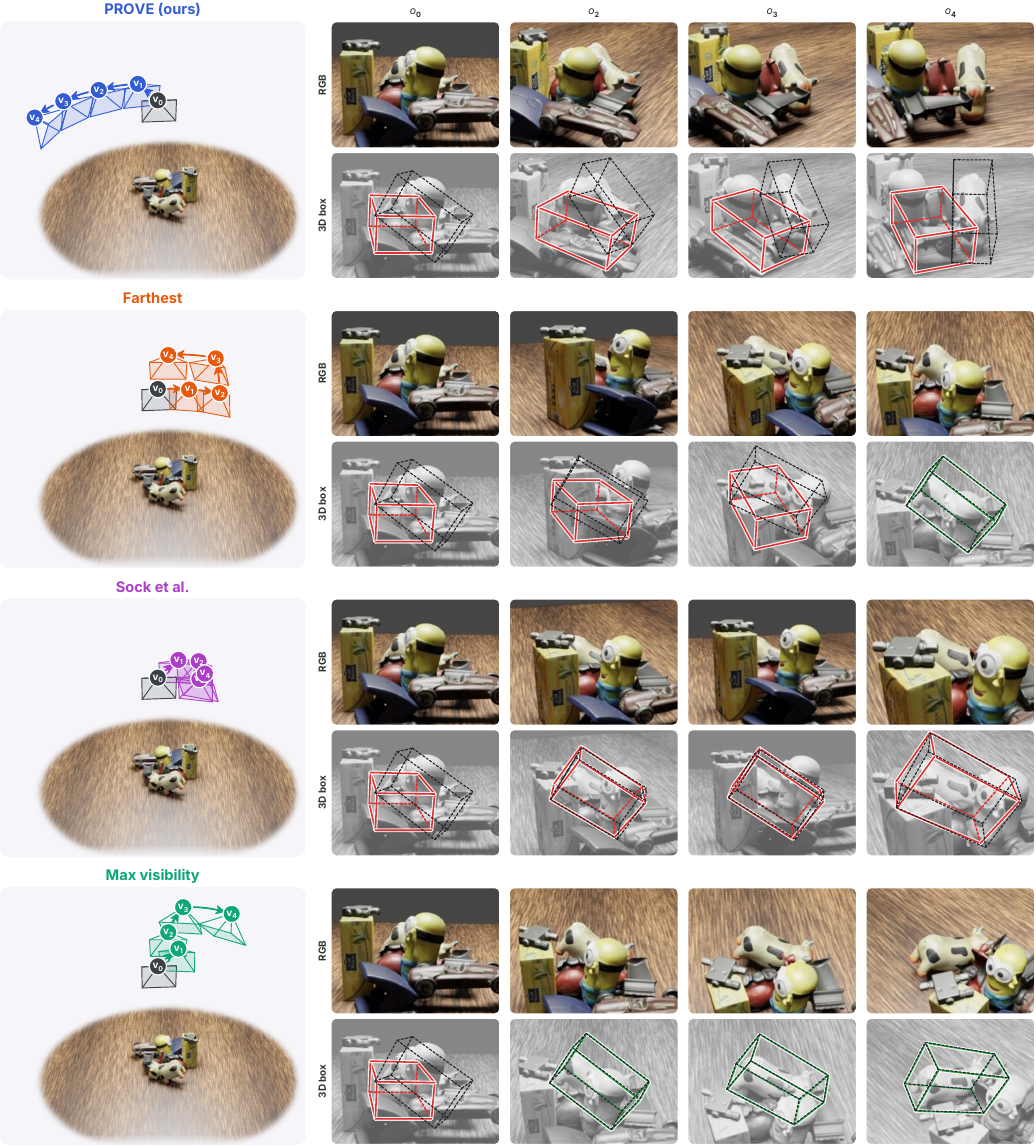}

    \caption{A failure of \ourmethod on HB scene 12 (100\,cm budget). Layout as in \cref{fig:qualitative_supp1}. Its overall reliability stays close to zero ($\bar c_t\le0.012$), so \ourmethod correctly treats all hypotheses as unreliable and explores; within the budget, however, exploration does not reach a viewpoint from which the target is recognised, whereas Max visibility approaches it and recovers from $o_2$.}
    \label{fig:qualitative_supp4}
\end{figure*}

\begin{figure*}
    \centering
    \includegraphics[width=1.0\linewidth]{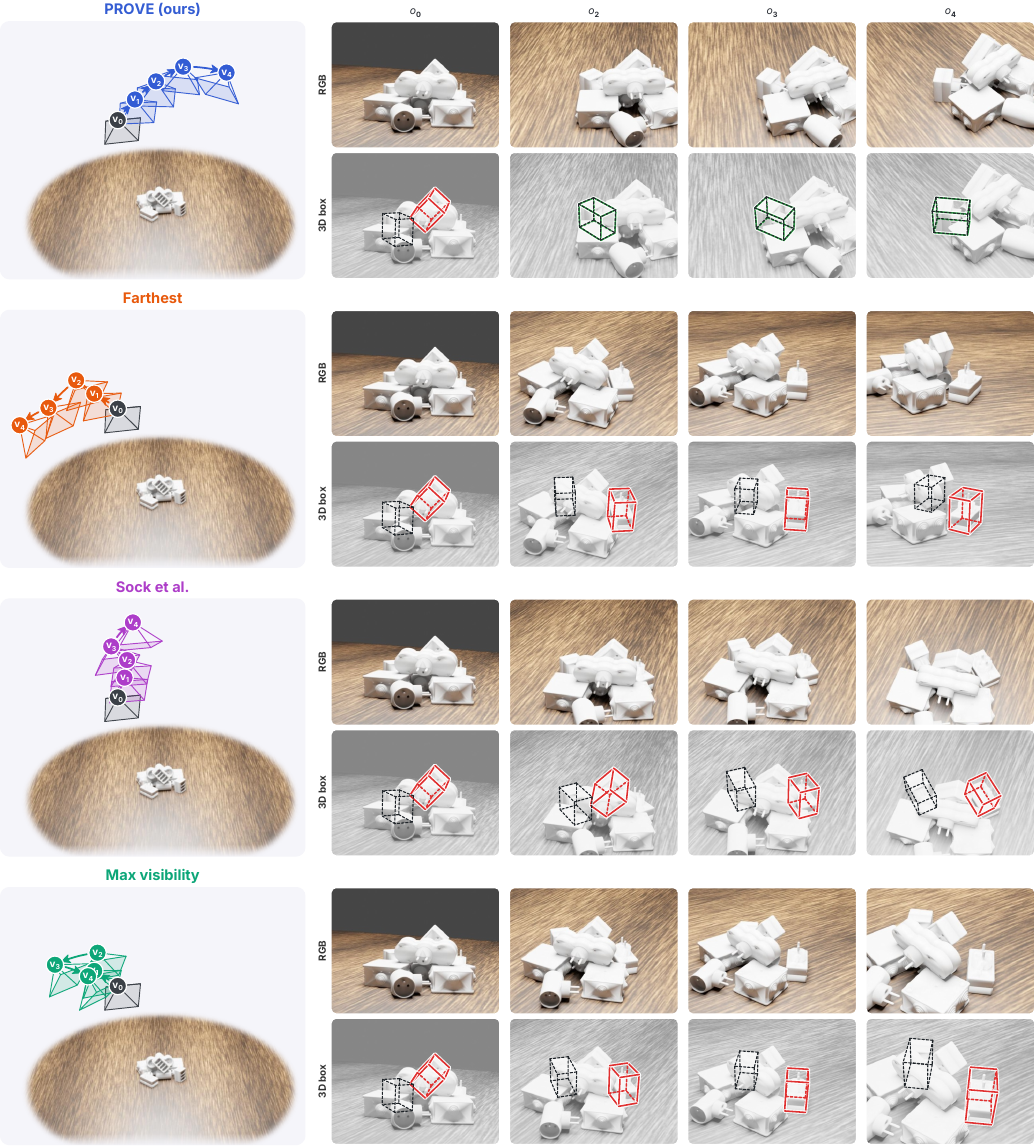}

    \caption{T-LESS scene 13 (100\,cm budget). Layout as in \cref{fig:qualitative_supp1}. \ourmethod raises the camera above the pile and recovers the target from $o_2$. The other strategies follow the wrong object until the end of the episode. $\bar c_t$ rises from 0.17 at $o_0$ to 0.42 at $o_4$ as the target is recovered.}
    \label{fig:qualitative_supp5}
\end{figure*}

\begin{figure*}
    \centering
    \includegraphics[width=1.0\linewidth]{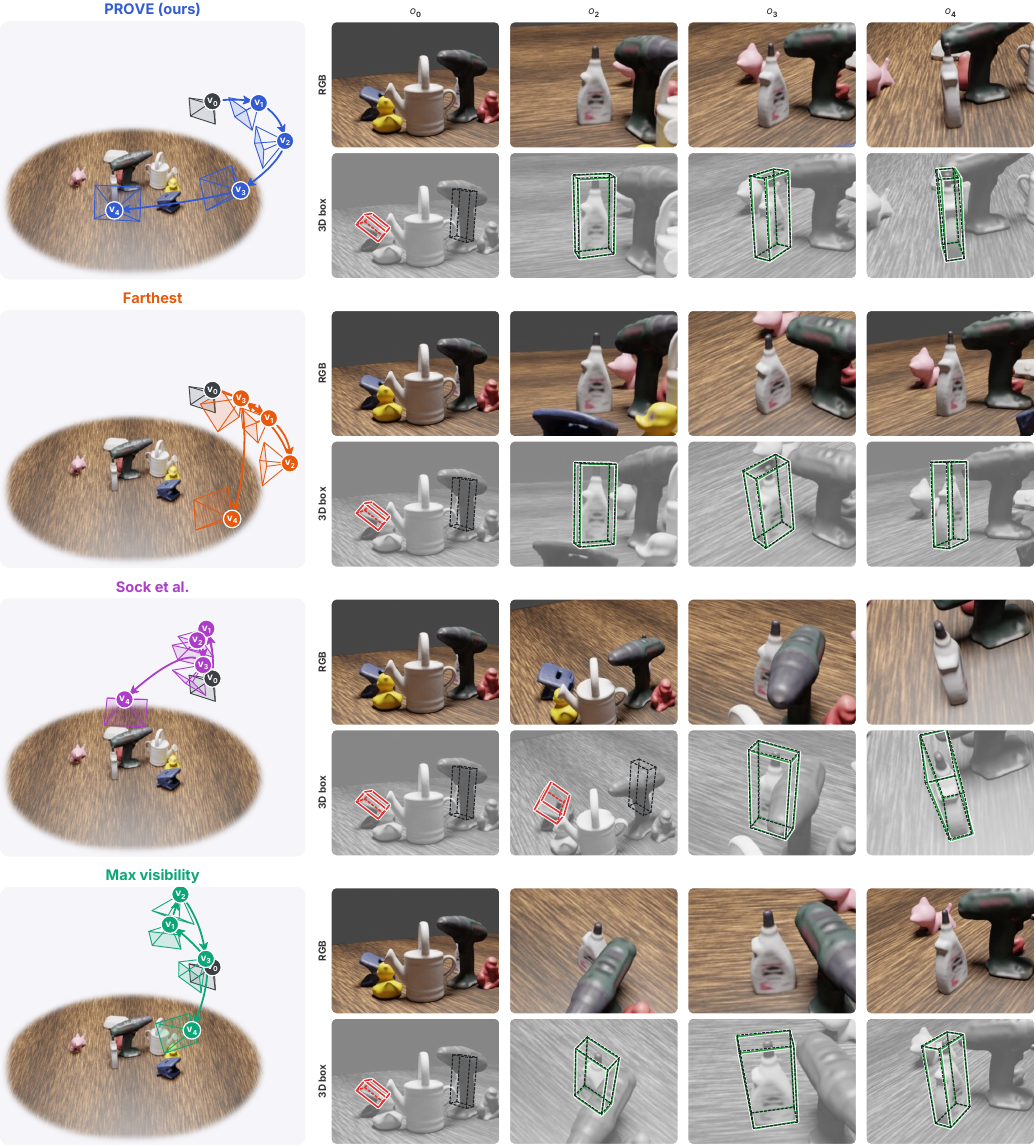}

    \caption{LM-O scene 2 (200\,cm budget). Layout as in \cref{fig:qualitative_supp1}. The target is less than 30\% visible from the initial viewpoint, and all strategies start from a wrong estimate. \ourmethod and Max visibility are correct from $o_1$, Farthest from $o_2$ and Sock et al.\ only from $o_3$. $\bar c_t$ is 0.02, 0.32, 0.63, 0.77 and 0.77 after $o_0,\dots,o_4$: it rises as soon as the most believed hypothesis becomes correct and then settles.}
    \label{fig:qualitative_supp6}
\end{figure*}

\cref{fig:qualitative_supp1,fig:qualitative_supp2,fig:qualitative_supp3,fig:qualitative_supp4,fig:qualitative_supp5,fig:qualitative_supp6} compare \ourmethod with Farthest, Sock et al.\ and Max visibility on six episodes from five datasets. The examples share a common pattern.
When the initial estimate is wrong, the competitors tend to stay on the object they first detected: Farthest and Sock et al.\ move without regard to which hypothesis is plausible, and Max visibility keeps choosing viewpoints that best show the current estimate, which reinforces a distractor rather than correcting it (\cref{fig:qualitative_supp2}).
\ourmethod instead weighs viewpoints by how much they can confirm or refute the current hypotheses, so it moves to where the target is likely to be: above a pile (\cref{fig:qualitative_supp5}), around an occluder (\cref{fig:qualitative_supp3}), or beyond a distractor (\cref{fig:qualitative_supp2}). 

The confidence $\bar c_t$ behaves as intended.
It is low while the most believed hypothesis is wrong and grows as \ourmethod approaches and recovers the target, \eg from $0.22$ to $0.74$ in \cref{fig:qualitative_supp1} and from $0.38$ to $0.91$ in \cref{fig:qualitative_supp3}.
\cref{fig:qualitative_supp6} shows this most clearly: the target is less than 30\% visible from the initial viewpoint, the initial estimate is wrong and $\bar c_t=0.02$; the first move makes the most believed hypothesis correct, and $\bar{c}_t$ then grows to 0.77, after which it settles.
In this episode Max visibility also recovers the pose at the first move, whereas Farthest and Sock et al.\ need two and three moves.

\cref{fig:qualitative_supp4} shows a failure.
No hypothesis is reliable ($\bar c_t\le0.012$ throughout), so \ourmethod correctly keeps exploring, but within the 100\,cm budget it does not reach a viewpoint from which the target is recognised, whereas Max visibility happens to approach the target and recovers.
Low confidence therefore signals that the episode is unresolved, but it does not by itself guarantee that exploration will succeed when the budget is tight.

\begin{figure*}
    \centering
    \includegraphics[width=1.0\linewidth]{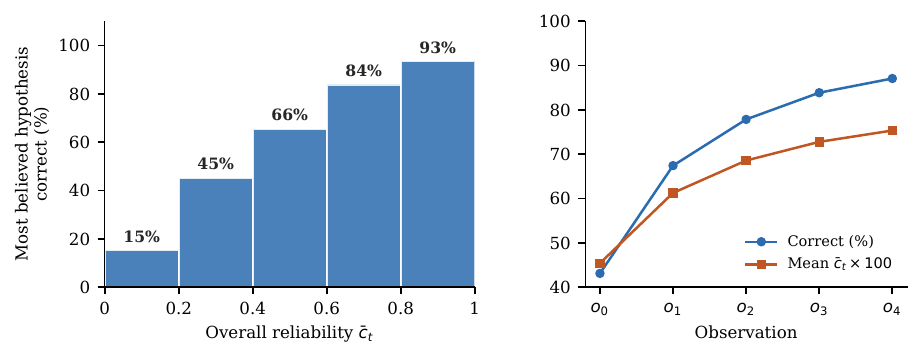}

    \caption{Overall reliability $\bar c_t$ of \ourmethod (\cref{eq:viewpoint_selection}) over the whole benchmark (FoundationPose, all episodes and budgets). Left: steps grouped by $\bar c_t$; each bar is the percentage of steps in which the most believed hypothesis is correct (MSSD below 10\% of the object diameter). Right: mean $\bar c_t$ and percentage of correct most-believed hypotheses after each observation.}
    \label{fig:supp_cbar}
\end{figure*}

\noindent\textbf{Does the overall reliability reflect correctness?}
Beyond these examples, \cref{fig:supp_cbar} checks over the whole benchmark whether $\bar c_t$ indicates how likely the current belief is to be correct.

Over all episodes and budgets, the most believed hypothesis is correct in only 15\% of the steps with $\bar c_t<0.2$, but in 93\% of those with $\bar c_t>0.8$, and the percentage grows steadily in between (\cref{fig:supp_cbar}, left).
Along the episode, both quantities increase together: the percentage of correct beliefs rises from 43\% at $o_0$ to 87\% at $o_4$, and the mean $\bar c_t$ from $0.45$ to $0.75$ (\cref{fig:supp_cbar}, right).
On the T-LESS 3DGS scenes $\bar c_t$ is more conservative (\eg 99\% of the steps with $\bar c_t$ between $0.8$ and $0.9$ are correct), so \ourmethod tends to keep exploring rather than to trust a wrong hypothesis.
A low $\bar c_t$ therefore denotes a belief that is likely wrong, which is what shifts \cref{eq:viewpoint_selection} towards exploration.

\section{Extended ablation study}\label{sec:supp_abl}

In order to verify that \ourmethod does not depend on predefined parameters, we re-run \ourmethod with FoundationPose on \ourbenchmark, shifting $\mu_s$ by $\pm0.05$ and halving or doubling $\sigma_s$, and report the average AR over the three camera-travel budgets in \cref{tab:supp_sensitivity}.

\begin{table}[t]
\centering
\caption{Sensitivity to $\mu_s$ and $\sigma_s$. AR of \ourmethod with FoundationPose on \ourbenchmark, averaged over the three camera-travel budgets. \colorbox{light_azure}{\protect\vphantom{hard}\protect\smash{Highlighted}}: values used in the paper.}
\label{tab:supp_sensitivity}
\vspace{1mm}
\small
\setlength{\tabcolsep}{8pt}
\begin{tabular}{c | ccc}
    \toprule
    & \multicolumn{3}{c}{$\mu_s$} \\
    $\sigma_s$ & 0.44 & 0.49 & 0.54 \\
    \midrule
    $\sigma_s/2$ & 85.7 & 86.0 & 86.2 \\
    $\sigma_s$ & 85.8 & \cellcolor{light_azure}85.9 & 85.7 \\
    $2\sigma_s$ & 85.9 & 86.0 & 86.1 \\
    \bottomrule
\end{tabular}
\end{table}

Across the nine settings the AR varies by less than one point (85.7 to 86.2), well below the margin (+9.9) of \ourmethod over the best competitor in \cref{tab:quant} (+9.7 with FoundationPose, \cref{tab:supp_noise}).
No setting differs from the default by more than 0.3 points.

We further vary, one at a time, the temperature $\tau$, the minimum number of visible patches and the novelty angle $\theta$ (\cref{tab:supp_sensitivity_params}). Each change affects the AR by at most 0.2 points.
This shows that \ourmethod does not rely on a careful choice of these parameters.

\begin{table}[t]
\centering
\caption{Sensitivity of \ourmethod{} to the parameters of the verification and of the novelty term, with FoundationPose on all episodes of \ourbenchmark. One parameter is changed at a time; in parentheses, the change in AR with respect to the default value, averaged over the three camera-travel budgets.}
\label{tab:supp_sensitivity_params}
\small
\setlength{\tabcolsep}{6pt}
\begin{tabular}{l ccc}
    \toprule
    Parameter & Lower & Default & Higher \\
    \midrule
    Temperature $\tau$ & 0.025 \,($0.0$) & 0.05 & 0.1 \,($-0.1$) \\
    Min.\ visible patches & 2 \,($+0.1$) & 4 & 8 \,($0.0$) \\
    Novelty angle $\theta$ & $15^\circ$ \,($0.0$) & $30^\circ$ & $60^\circ$ \,($-0.2$) \\
    \bottomrule
\end{tabular}
\end{table}

\section{Runtime analysis}\label{sec:supp_runtime}

We compare the computational cost of \ourmethod with that of the two active competitors, ActivePose and Sock et al.
At every move, an active strategy processes the new observation and chooses where to move next. We measure this per-move cost as \emph{next view}.
For \ourmethod, it includes the multi-view hypothesis verification of the latest observation, which renders every hypothesis in the memory and compares it with the image using DINOv2 features to update belief and confidence, and the reliability-aware viewpoint selection, which predicts the visibility $\phi_i$ of each hypothesis and the exploration term $U$ for every candidate viewpoint.
At the end of the episode no viewpoint needs to be chosen: the \emph{final answer} only verifies the last observation and returns the hypothesis with the highest belief.
For Sock et al., the next view requires the view entropy of every candidate viewpoint, and the final answer accumulates the hypotheses of all visited views and verifies them against the observed depth.
ActivePose queries a vision-language model (Qwen2.5-VL-32B) on each new view and then selects the next viewpoint from tables precomputed offline from the CAD model; it returns the last estimate, with no additional cost.

\begin{table}[t]
\centering
\caption{Average time per decision on one NVIDIA RTX PRO 6000 Blackwell GPU. \emph{Next view}: cost of each move (update with the new observation and choice of the next viewpoint); \emph{final answer}: cost of returning the pose at the end of the episode. Perception, shared by all strategies, is excluded.}
\label{tab:supp_runtime}
\resizebox{\columnwidth}{!}{%
\begin{tabular}{r l | c | c}
    \toprule
    \footnotesize \color{gray} \# & Viewpoint selection & Next view (ms) & Final answer (ms) \\
    \toprule
    \footnotesize \color{gray} 1 & ActivePose$^\dagger$~\cite{liu2025activepose} & 176 & -- \\
    \footnotesize \color{gray} 2 & Sock et al.$^\dagger$~\cite{sock2017multi} & 434 & 13 \\
    \rowcolor{light_azure} \footnotesize \color{gray} 3 & \ourmethod{} (ours) & 130 & 50 \\
    \bottomrule
\end{tabular}
}
\end{table}

\cref{tab:supp_runtime} shows that \ourmethod chooses the next view in 130\,ms and returns its final answer in 50\,ms.
Sock et al.\ is about three times slower per move (434\,ms), because its view entropy requires, for every candidate viewpoint, rendering the full predicted depth map, estimating its normals and segmenting it into connected regions; \ourmethod instead only counts which sampled points of the hypotheses and of the workspace would be visible.
Its final answer is cheaper (13\,ms), since its depth-based verification involves no rendering of image features.
ActivePose spends almost all of its 176\,ms in the vision-language model, the selection from the precomputed tables taking only a few milliseconds.
All these costs are small compared with perception, which is shared by all strategies: ISM takes 1.6\,s per image and pose estimation 0.6\,s with FoundationPose (30--40\,ms with SAM-6D and WAPR).
With FoundationPose, viewpoint selection with \ourmethod therefore accounts for about 5\% of the time per viewpoint.



\end{document}